\PassOptionsToPackage{table}{xcolor}
\PassOptionsToPackage{hypertexnames=false}{hyperref}
\documentclass[a4paper,fleqn]{cas-dc}
\ifdefined\pdfminorversion\pdfminorversion=7\fi

\usepackage[authoryear,longnamesfirst]{natbib}

\usepackage{mathtools} 
\usepackage{amssymb}

\usepackage{graphicx}
\usepackage{xcolor}
\usepackage{booktabs}
\usepackage{array}
\usepackage{makecell}
\usepackage{multirow}
\usepackage{nicematrix}
\usepackage{adjustbox}

\usepackage{algorithm}
\usepackage{algpseudocode}

\usepackage{microtype}
\usepackage{enumitem}
\usepackage{pifont}
\usepackage{xspace}
\usepackage{hyperref}
\usepackage{placeins}
\usepackage{cuted}
\allowdisplaybreaks


\definecolor{tableHeader}{RGB}{228,239,245}
\newcommand{\datasetseparator}{%
  \arrayrulecolor{black!25}\specialrule{0.25pt}{1.25pt}{1.5pt}\arrayrulecolor{black}%
}

\newcommand{\cmark}{\ding{51}}
\newcommand{\xmark}{\ding{55}}

\DeclareMathOperator*{\argmin}{argmin}

\newcommand{\M}{\mathcal{M}}
\newcommand{\X}{\mathcal{X}}

\newlength{\eqlabw}
\newcommand{\eqlab}[2][0pt]{\;\text{\raisebox{#1}[0pt][0pt]{\makebox[\eqlabw][r]{\footnotesize (#2)}}}}
\ExplSyntaxOn
\box_new:N \l__ua_float_box
\cs_new_protected:Npn \__ua_place:n #1
  {
    \par
    \dim_compare:nNnTF { \pagegoal - \pagetotal } < { \box_ht:N \l__ua_float_box + \box_dp:N \l__ua_float_box + 20pt }
      { \use:c { @float } { #1 } [tp] \box_use:N \l__ua_float_box \use:c { end@float } }
      { \addvspace { 10pt } \noindent \box_use:N \l__ua_float_box \par \addvspace { 10pt } }
  }
\NewDocumentCommand{\InPlaceFloats}{}{
  \RenewDocumentEnvironment{table}{O{}}{
    \__reset_tbl: \dim_set:Nn \l_tbl_width_dim {\linewidth}
    \keys_set:nn {cas/tbl} {##1, abovecap=-1.5pt}
    \cs_set_eq:cN {@makecaption} \__make_tbl_caption:nn
    \hbox_set:Nw \l__ua_float_box \begin{minipage}{\linewidth}
    \cs_set:cpn {@captype} {table}
    \l_tbl_align_tl \sffamily\small
  }{\end{minipage}\hbox_set_end: \__ua_place:n {table}}
  \RenewDocumentEnvironment{figure}{O{}}{
    \__reset_fig: \dim_set:Nn \l_fig_width_dim {\linewidth}
    \keys_set:nn {cas/fig} {##1, align=\centering}
    \cs_set_eq:cN {@makecaption} \__make_fig_caption:nn
    \hbox_set:Nw \l__ua_float_box \begin{minipage}{\linewidth}
    \cs_set:cpn {@captype} {figure}
    \centering \sffamily\small
  }{\end{minipage}\hbox_set_end: \__ua_place:n {figure}}
}
\ExplSyntaxOff

\begin{document}

\shorttitle{uniAtlas}

\shortauthors{B.~Demir et al.}

\title[mode=title]{uniAtlas: \mbox{Training-Free} Universal Multimodal Atlas Building}

\author[1]{Ba\c{s}ar Demir}[orcid=0000-0002-8344-965X]
\cormark[1]
\cortext[1]{Corresponding author}
\ead{bdemir@ucsd.edu}
\credit{Conceptualization, Methodology, Software, Validation, Formal analysis, Investigation, Data Curation, Writing-Original Draft, Writing-Review \& Editing, Visualization}
\author[1]{Wei Teng Kwan}
\credit{Software, Validation, Writing-Review \& Editing}
\author[1]{Soumitri Chattopadhyay}
\credit{Validation, Writing-Review \& Editing}
\author[2]{Thomas Hastings Greer}
\credit{Conceptualization, Validation}
\author[4]{Yinzhu Jin}
\credit{Writing-Review \& Editing, Validation}
\author[3]{Lin Tian}
\credit{Writing-Review \& Editing}
\author[1,4]{Marc Niethammer}
\credit{Conceptualization, Methodology, Writing-Review \& Editing, Supervision, Project administration, Funding acquisition}
\affiliation[1]{organization={Department of Computer Science and Engineering, University of California San Diego}, country={USA}}
\affiliation[2]{organization={Department of Computer Science, University of North Carolina at Chapel Hill}, country={USA}}
\affiliation[3]{organization={Department of Computer Science, Hong Kong Baptist University}, city={Hong Kong}, country={China}}
\affiliation[4]{organization={Department of Neurological Surgery, University of California San Diego}, country={USA}}

\begin{abstract}
Multimodal atlases provide a common coordinate system for analyzing images acquired with different imaging protocols while retaining a separate intensity image for each modality. However, atlas building often requires costly iterative optimization or dataset-specific network training, which limits its scalability across anatomies and modalities. Existing multimodal atlas building typically requires paired acquisitions. We propose uniAtlas, a training-free framework that uses a registration foundation model to build monomodal and multimodal atlases, and the first approach to jointly construct modality-specific atlases from unpaired multimodal datasets. For multimodal data, uniAtlas registers every image to the atlases of all modalities and updates each atlas only from images of its own modality. This procedure enables atlases to share one anatomical coordinate system, while each atlas keeps the appearance of its modality. Optional instance optimization and segmentation guidance further improve anatomical correspondence while keeping the shared registration model fixed. We evaluate uniAtlas on eight monomodal and multimodal datasets covering brain, abdominal, lung, and knee anatomy across CT and multiple MRI sequences. The jointly built multimodal atlases enable direct cross-modality segmentation transfer without atlas-to-atlas registration, achieving $79.1\%$ mean cross-modality Dice compared to $66.3\%$ for ANTs, and rising to $85.0\%$ with instance optimization and segmentation guidance. For monomodal atlas building, uniAtlas outperforms the strongest baseline by $9.4$ Dice points on average. Code is available at \url{https://github.com/ucsdbiag/uniAtlas}.
\end{abstract}


\maketitle
\hypersetup{pdfauthor={Başar Demir, Wei Teng Kwan, Soumitri Chattopadhyay, Thomas Hastings Greer, Yinzhu Jin, Lin Tian, Marc Niethammer}}

\section{Introduction}\label{sec:introduction}

Medical images vary across populations, time points, and pathological states, with large differences in anatomy, intensity distributions, and imaging protocols~\citep{guan2021domain,hofer2017simple}. Atlases address this heterogeneity by defining a representative anatomy and a common coordinate system~\citep{evans2012brain,mazziotta2001probabilistic}. Mapping subjects into this shared space enables population-level analysis and quantification of anatomical variation, including longitudinal changes associated with disease progression~\citep{mcintosh2015contextual,demir2026useful} and human development~\citep{zhang2016consistent,zhang2018longitudinal}. Atlases also support downstream tasks such as image classification~\citep{hong2022combined} and segmentation~\citep{vakalopoulou2018atlasnet,cabezas2011review}.

Clinical and research studies often image the same anatomy with several modalities, such as computed tomography (CT) and magnetic resonance imaging (MRI), or multiple MRI sequences~\citep{adni,van2013wu,lamontagne2019oasis}. Each modality captures different properties of the anatomy, so together they provide complementary information. Such studies map these images into a common atlas space and compare image-derived measurements between subjects and groups, such as regional volumes, local expansion and shrinkage from the deformations, or intensity statistics~\citep{fischl2002whole,hua2008tensor,ashburner2000voxel}. However, comparing measurements across modalities requires the atlases of the modalities to share one coordinate system, so that a location refers to the same anatomy in every atlas.

Atlases are usually built for one modality at a time~\citep{park2003construction,starck2024using,okada2008construction}, which leaves the atlases of different modalities in different coordinate systems. Registering the atlases to each other afterward requires an additional cross-modality registration, and errors in this registration can affect downstream analyses of all subjects mapped through it. Multi-sequence and multivariate atlas building methods avoid this problem, but they need every subject to be scanned with every modality~\citep{fonov2011unbiased,rohlfing2010sri24,AVANTS20112033,AVANTS20102457}. Building aligned atlases from unpaired multimodal datasets would enable studies to combine independently collected images of different modalities in one coordinate system.

\begin{figure}[pos=t]
    \centering
    \includegraphics[width=0.9\linewidth]{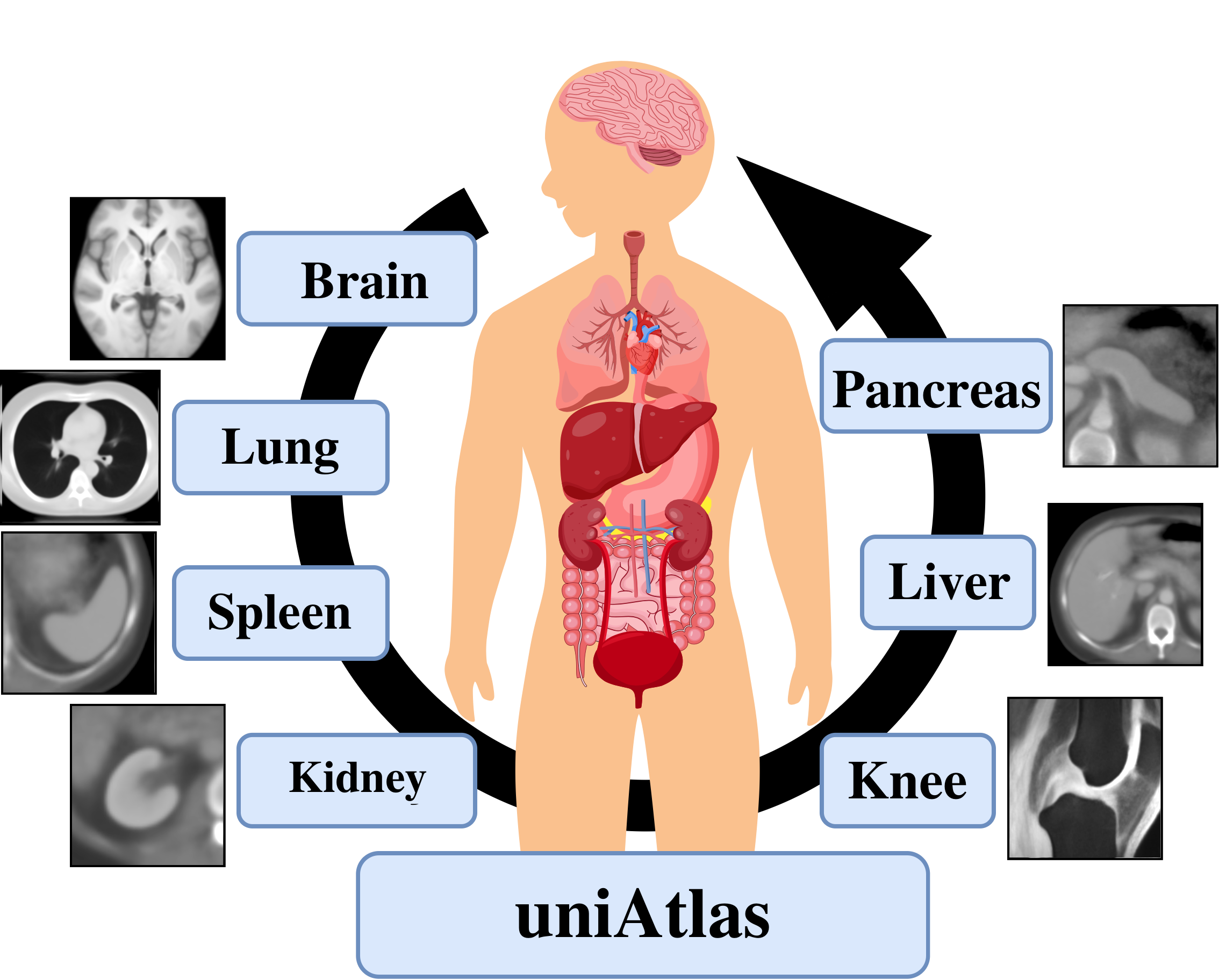}
    \caption{uniAtlas builds atlases of brain, abdomen, lung, and knee anatomy from CT and multiple MRI sequences with one registration foundation model.}
    \label{fig:overview}
    \vspace{-5mm}
\end{figure}

Additionally, whether a study uses one modality or several, atlas building has to be practical for each new dataset. Classical methods alternate between registering all images to the current atlas and updating the atlas until convergence~\citep{JOSHI2004S151,avants2008symmetric}. Although principled, these approaches are computationally expensive, often taking days or weeks for three-dimensional (3D) datasets, and can be difficult to scale to large datasets~\citep{abulnaga2025multimorph}. Learning-based methods reduce this cost by jointly training a registration network and an atlas~\citep{dalca2019learning,rakic2025atlasmorph,Ding_2022_CVPR}. Alternatively, hybrid atlas building~\citep{wu2022hybrid} trains the registration network first and then uses it in the classical iteration. However, extending these methods to new anatomies or modalities requires retraining the registration network, and their performance depends on the size of the training data~\citep{balakrishnan2019voxelmorph}. Collecting enough data is often impractical, since studies of rare diseases or specific patient groups may include only a small number of subjects~\citep{candemir2021training}, and building separate atlases for subgroups, such as age ranges or disease stages, splits the available data further~\citep{fonov2011unbiased,zhang2016consistent,AVANTS20102457}. MultiMorph~\citep{abulnaga2025multimorph} avoids this training with a pretrained model, but its training data are restricted to brain anatomy. As a result, building an atlas for a new anatomy or modality remains a research project rather than a routine step in biomedical studies.

Recent foundation models for image registration have demonstrated strong generalization across anatomies and modalities without task-specific retraining~\citep{tian2024unigradicon,TIAN2026104410,demir2024multigradicon}. Building on these models, we introduce \textbf{uniAtlas}, a training-free approach that builds atlases across anatomies and modalities without hyperparameter tuning. For unpaired multimodal datasets, it builds a separate atlas for each modality and keeps them aligned in one anatomical coordinate system by averaging velocity fields across modalities. Figure~\ref{fig:overview} summarizes the anatomical coverage evaluated in this study, and Table~\ref{tab:method_comparison} compares uniAtlas with existing atlas building methods.

Our contributions are as follows:
\begin{itemize}
    \item We propose \textbf{uniAtlas}, which builds atlases with a pretrained registration foundation model, without training a network or tuning hyperparameters for each dataset.

    \item We introduce an approach for unpaired multimodal atlas building that registers each image to every modality's atlas and averages the resulting velocity fields, while updating each atlas only from images of its own modality. This aligns the atlases in a shared anatomical coordinate system without paired acquisitions.

    \item We evaluate uniAtlas on eight datasets spanning brain, abdomen, lung, and knee anatomy with CT and several MRI sequences, where it outperforms the strongest baseline in mean Dice by $9.4$ points for monomodal atlas building and in mean cross-modality Dice by $12.8$ points for multimodal atlas building.

    \item We release uniAtlas as an easy-to-use open-source tool.
\end{itemize}
\section{Related Work}\label{sec:related_work}

\subsection{Image Registration}\label{sec:related_registration}

Image registration estimates a dense spatial correspondence that aligns a moving image to a fixed image~\citep{modersitzki2004numerical}. Classical methods formulate this task as a per-pair optimization problem, typically as a compromise between similarity and regularity objectives~\citep{thirion1998image, avants2008symmetric, klein2009elastix, sotiras2013deformable}. Learning-based methods train a neural network to predict the transformation in a single forward pass, which greatly reduces computation time at inference~\citep{balakrishnan2019voxelmorph, dalca2019unsupervised, de2019deep, yang2017quicksilver}. However, most learned models are trained for a specific anatomy and modality. Applying them to a new setting usually requires retraining with adjusted hyperparameters~\citep{balakrishnan2019voxelmorph, dalca2019unsupervised, de2019deep}.

A single registration network for diverse datasets must balance regularization against similarity without per-task tuning, handle appearance differences across modalities, and see enough anatomical and contrast variation during training. One line of work handles contrast variation with synthetic training data. SynthMorph~\citep{hoffmann2022synthmorph} trains on synthetic images with randomized contrasts and achieves contrast-invariant brain registration. Anatomix~\citep{dey2024learninggeneralpurposebiomedicalvolume} learns contrast-invariant volumetric features through randomized synthesis, so pairwise registration can match extracted features instead of raw image intensities.

\begin{table}[pos=t]
\centering
\caption{Comparison of atlas building methods. uniAtlas is the only method that builds aligned atlases from unpaired multimodal datasets without training on the target dataset.}
\label{tab:method_comparison}
\fontsize{8}{9.5}\selectfont
\setlength{\tabcolsep}{6pt}
\renewcommand{\arraystretch}{1.12}
\begin{NiceTabular}{@{}lcccc@{}}
\CodeBefore
\rowcolor{tableHeader}{1}
\Body
\toprule
Method &
\makecell[c]{Unpaired\\multimodal} &
\makecell[c]{Training-\\free} &
\makecell[c]{Any\\anatomy} &
\makecell[c]{Seg.\\guidance} \\
\midrule
ANTs           & \xmark & \cmark & \cmark & \cmark \\
Aladdin            & \xmark & \xmark & \cmark & \xmark \\
MultiMorph  & \xmark & \cmark & \xmark & \xmark \\
\midrule
uniAtlas (ours)                           & \cmark & \cmark & \cmark & \cmark \\
\bottomrule
\end{NiceTabular}
\end{table}

Another line of work addresses the regularization challenge by replacing conventional smoothness penalties with inverse-consistency regularization, which penalizes mismatches between the forward and backward transformations rather than the magnitude of the deformation itself~\citep{greer2021icon, tian2023gradicon}. Because these regularizers can be used without anatomy-specific weighting\footnote{Dedicated parameter tuning may improve registration results for specific registration tasks. However, these regularizers are in general less sensitive to parameter settings compared to standard registration regularizers as they do not directly penalize deformation magnitudes.}, uniGradICON~\citep{tian2024unigradicon,TIAN2026104410} trains a single model on a composite dataset spanning multiple anatomies. MultiGradICON~\citep{demir2024multigradicon} extends this approach to multimodal registration by training on same-modality and cross-modality image pairs. These models register unseen datasets without retraining, which makes them a natural backbone for atlas building when dataset-specific training is not possible. When intensity-based similarity alone cannot resolve ambiguities, segmentation-guided losses can further improve alignment~\citep{mmseg_demir, xu2019deepatlas}. We use MultiGradICON as the registration backbone of uniAtlas and optionally add segmentation guidance during atlas building. Because uniAtlas treats registration as a black box, other registration foundation models could replace MultiGradICON.

\subsection{Image Atlases}\label{sec:related_atlases}
Classical atlas building follows an iterative scheme that alternates between registering each subject to the current atlas and updating the atlas by averaging the warped images~\citep{JOSHI2004S151}. A high-quality atlas should be geometrically centered so that no subject is favored, sharp enough to serve as a useful reference, and supported by smooth, invertible transformations. ANTs SyGN~\citep{avants2008symmetric, AVANTS20102457, AVANTS20112033} is one of the most widely used implementations and combines diffeomorphic registration with a geometric centering step that keeps the mean displacement close to zero. Many refinements have been proposed, including enforcing zero-mean deformations by construction~\citep{BhatiaConsistentGroupwise}, robust averaging via the geometric median~\citep{fletcher2009geometric}, keeping the group mean image sharp~\citep{wu2011sharpmean}, and Bayesian estimation of the atlas~\citep{ma2008bayesian} and of regularization parameters~\citep{zhang2013bayesian, wang2021bayesian}. To reduce the runtime of the classical iteration, hybrid atlas building~\citep{wu2022hybrid} replaces its registration step with the predictions of a registration network trained on images from the dataset used for atlas building.

Learning-based methods take a different approach by jointly training a registration network and an atlas~\citep{dalca2019learning, rakic2025atlasmorph, Ding_2022_CVPR}. \citet{dalca2019learning} and AtlasMorph~\citep{rakic2025atlasmorph} can also condition the atlas on subject characteristics, such as age or sex. Aladdin~\citep{Ding_2022_CVPR} introduces pairwise alignment losses through the atlas and applies a bending-energy penalty to the deformation fields, eliminating the need for affine preprocessing. It also proposes an atlas-as-a-bridge evaluation, which ensures that evaluation measures are not biased by atlas variations such as size and shape. In contrast to these per-dataset atlas building methods, MultiMorph~\citep{abulnaga2025multimorph} is trained once and builds an atlas for a new group of images at inference time, in a single forward pass, with layers that share features across the input images and a centrality layer. \citet{dalca2019learning}, AtlasMorph, and Aladdin are fast once trained, but they require retraining and hyperparameter retuning for each new dataset. MultiMorph avoids this retraining, but it is restricted to brain anatomy. Extending any of them to a new anatomy requires enough training images, which a single study may not provide.

Most of the methods above build an atlas for one modality at a time, so their atlases lie in separate coordinate systems. Existing multi-sequence brain atlases, such as the MNI ICBM152~\citep{fonov2011unbiased} and SRI24~\citep{rohlfing2010sri24} atlases, were built from subjects who each had scans of every MRI sequence in the atlas. ANTs multivariate atlas building~\citep{AVANTS20112033, AVANTS20102457} likewise requires every subject to provide each input channel. For unpaired multimodal data, prior work has explored cross-modality segmentation transfer~\citep{ding2020cross} and joint cross-modality registration and segmentation fusion through generative modeling~\citep{iglesias2013unified}. However, both address segmentation transfer rather than atlas building. In addition, \citeauthor{ding2020cross} train registration and patch-similarity networks with segmentations, and \citeauthor{iglesias2013unified} assume an explicit image-formation model. To our knowledge, no existing method builds aligned atlases of several modalities from unpaired datasets without additional training. Table~\ref{tab:method_comparison} summarizes these differences.
\section{Methods}\label{sec:methods}

\begin{figure*}[pos=!tp]
    \centering
    \includegraphics[width=\textwidth]{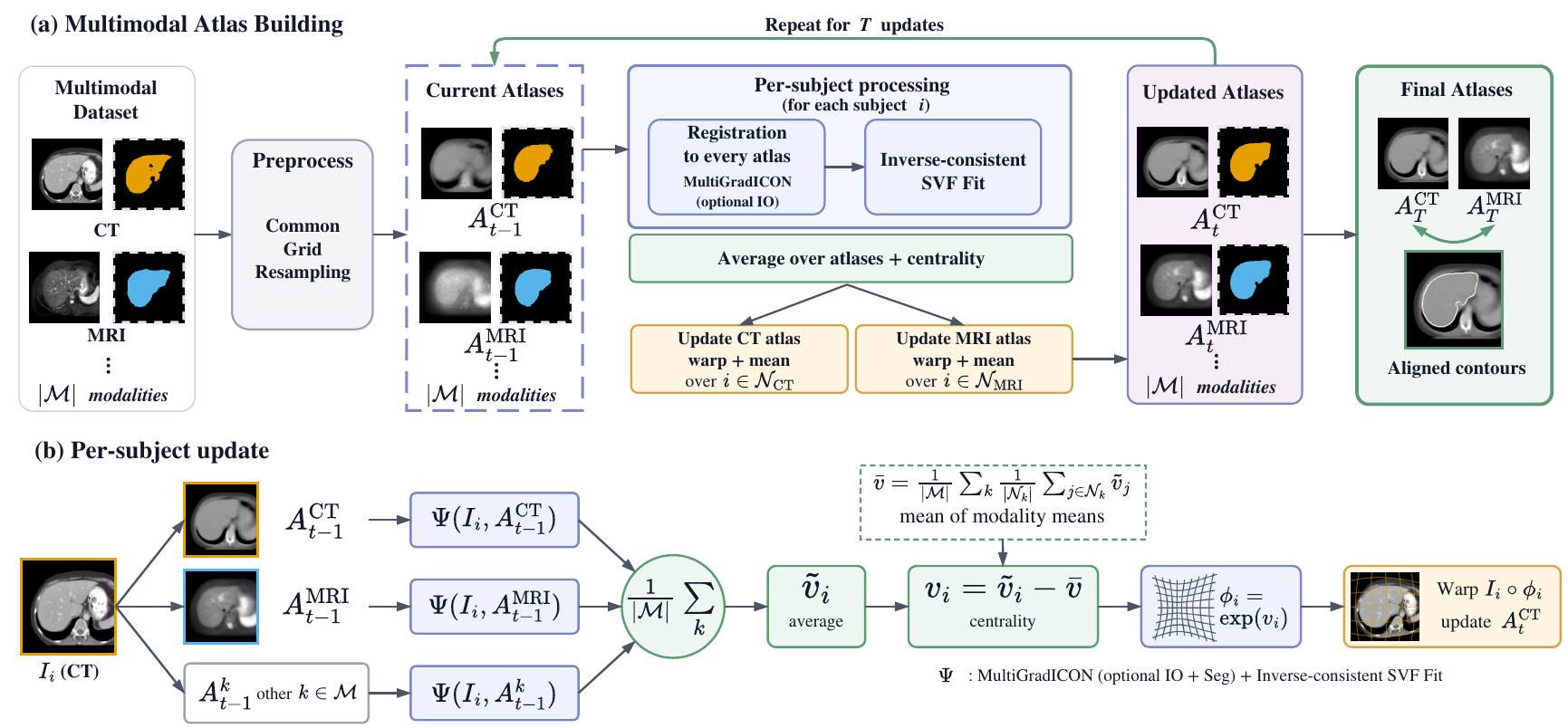}
    \caption{uniAtlas workflow. (a) Every subject is registered to the atlases of all modalities, and each atlas aggregates only the warped images of its own modality. (b) Averaging the velocities over all atlases brings the atlases of all modalities into one coordinate system, and the shared correction centers them.}
    \label{fig:uniatlas_workflow}
\end{figure*}

We introduce uniAtlas, which builds monomodal and multimodal atlases with a pretrained registration model. Figure~\ref{fig:uniatlas_workflow} provides an overview of the approach. In this section, we first introduce the registration backbone, the notation, and an optional instance optimization step~(Sec.~\ref{sec:reg}). We then describe monomodal atlas building~(Sec.~\ref{sec:mono}) and extend it to joint building of the atlases of several modalities~(Sec.~\ref{sec:multi-formulation}).

\subsection{Image Registration and Notation}\label{sec:reg}
We use pretrained MultiGradICON~\citep{demir2024multigradicon} for same-modality and cross-modality registration, without additional network training. We denote the network by $\mathcal{R}_\theta$, where $\theta$ contains its pretrained parameters, and describe an optional pair-specific refinement at the end of this subsection.

The atlas building algorithm treats registration as a black-box operator that maps an image-atlas pair to a stationary velocity field (SVF). We use SVFs instead of displacement fields because the atlas update averages and centers registrations, and SVFs can be averaged and centered linearly while the resulting transformations remain diffeomorphic. We combine $\mathcal{R}_\theta$ with the inverse-consistent SVF post-processing in Appendix~\ref{app:svf} to obtain a pairwise registration operator $\Psi$. Given a moving image $I$ and a fixed image $A$, this operator returns a stationary velocity field $v\in V$, where $V$ is the vector space of stationary velocity fields. The warped image $I\circ\exp(v)$ represents $I$ in the coordinate frame of $A$. In atlas building, the fixed image is the current atlas, but $\Psi$ can also register a general image pair. We define $\Psi$ as
\begin{equation}
\Psi:\bigl(I,A\,;\,[S,S_A]\bigr) \mapsto v \in V\,,
\label{eq:psi}
\end{equation}
where $S$ and $S_A$ are the segmentations of $I$ and $A$, respectively. The square brackets indicate that these segmentations are supplied together when they guide the registration through the instance optimization described below; otherwise, they are omitted. The semicolon separates these optional inputs from the image pair.

We represent images and atlases as vectors of voxel intensities on the common image grid $\X$. The transformation $\exp(v)$ is the unit-time flow of $v$, computed numerically by scaling and squaring~\citep{arsigny2006log}. The rest of the method relies only on the registration operator in Eq.~\eqref{eq:psi}. Any pretrained pairwise registration operator that returns an SVF, or a transformation that can be approximated by an SVF, can be used as $\Psi$.

\noindent\textbf{Instance optimization.}
By default, $\Psi$ registers each pair directly with the frozen pretrained weights $\theta$. Instance optimization (IO) instead starts each image-atlas pair from a copy $\vartheta$ of $\theta$ and refines it with a fixed number of gradient steps on
\begin{equation}
\begin{aligned}
&\mathcal{L}_{\mathrm{IO}}(\vartheta) =
\mathcal{L}_{\mathrm{sim}}(I\circ\phi^{IA}_\vartheta,A)
+\mathcal{L}_{\mathrm{sim}}(A\circ\phi^{AI}_\vartheta,I)\\
&\quad+\lambda_{\mathrm{reg}}\,\mathcal{L}_{\mathrm{GradICON}}(\phi^{IA}_\vartheta,\phi^{AI}_\vartheta)\\
&\quad\bigl[+\lambda_{\mathrm{seg}}\bigl(\mathcal{L}_{\mathrm{Dice}}(S\circ\phi^{IA}_\vartheta,S_A)
+\mathcal{L}_{\mathrm{Dice}}(S_A\circ\phi^{AI}_\vartheta,S)\bigr)\bigr]\,,
\end{aligned}
\label{eq:io}
\end{equation}
where $\phi^{IA}_\vartheta$ warps the subject image $I$ to the atlas $A$ and $\phi^{AI}_\vartheta$ warps $A$ to $I$, $\mathcal{L}_{\mathrm{sim}}$ is the image similarity loss, and $\mathcal{L}_{\mathrm{GradICON}}$ is the gradient inverse-consistency regularizer~\citep{tian2023gradicon}. The segmentation-guided variant adds the bracketed Dice terms between the subject segmentation $S$ and the atlas segmentation $S_A$. Appendix~\ref{app:uniatlas_parameters} gives the implementation details.

\begin{figure}
    \centering
    \includegraphics[width=1\linewidth]{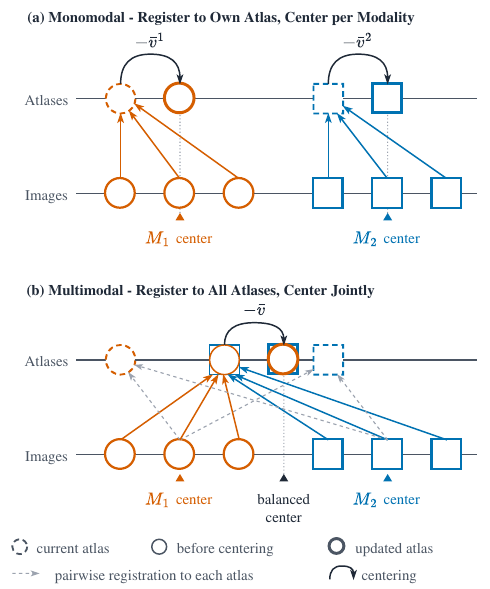}
    \caption{1D toy example for monomodal and multimodal atlas building with two modalities $M_1, M_2 \in \M$. Positions along each line are spatial locations, and the triangles mark the center of mass of each modality's images. (a) Monomodal atlas building (Eq.~\eqref{eq:mono}). Each image registers to its own atlas, and subtracting the mean velocity $\bar v^m$ of each modality moves each atlas to the population center of its modality. (b) Multimodal atlas building (Eq.~\eqref{eq:multi-objective}). Each image registers to all atlases, and the mean of its velocities to all atlases places both atlases at the midpoint of the current atlases. Subtracting the shared correction $\bar v$ then moves both atlases to the balanced center, the average of the $M_1$ and $M_2$ centers, where they coincide. Gray dashed arrows show the pairwise registrations of one image per modality, and solid arrows show the mean of these registrations before centering.}
    \label{fig:1d-example}
\end{figure}

\subsection{Monomodal Atlas Building}\label{sec:mono}
Let $\{I_i\}_{i=1}^{N}$ denote a set of images defined on a common spatial grid $\X$, with index set $\mathcal{N}=\{1,\ldots,N\}$. Classical atlas building methods generally jointly optimize three criteria: 1) image similarity between the warped subjects and the atlas; 2) regularity of the deformations; and 3) centrality (unbiasedness) of the atlas in the deformation space. For a stationary velocity field formulation, atlas building can be written as the following optimization problem
\begin{equation}
\begin{aligned}
\min_{A,\,\{v_i\}_{i\in\mathcal{N}}}\quad & \sum_{i\in\mathcal{N}}\Bigl( \mathcal{D}\bigl(I_i \circ \phi_i,\, A\bigr) + \lambda\,\mathrm{Reg}(v_i)\Bigr) \\
\text{s.t.}\quad & \phi_i=\exp(v_i)\,,
\end{aligned}
\label{eq:classical}
\end{equation}
where $A$ is the atlas, $v_i$ is the SVF parameterizing the diffeomorphism $\phi_i$, $\mathcal{D}$ is a dissimilarity metric (typically the sum of squared differences, SSD), and $\mathrm{Reg}(v_i)$, weighted by $\lambda > 0$, enforces spatial smoothness (e.g., Sobolev norm, diffusion or bending energy) and, depending on the choice, measures a form of deformation distance and hence centrality.

Existing methods solve this optimization problem with different deformation models that predict $v_i$ or $\phi_i$. Classical methods use iterative optimization, often alternating between pairwise registrations and an atlas update. Learning-based methods train a network that predicts deformations for the training images. In contrast, we use a pretrained registration operator $\Psi$. Since $\mathcal{R}_\theta$ is already trained to produce smooth, approximately diffeomorphic transformations~\citep{tian2023gradicon,demir2024multigradicon}, explicit regularization is not necessary during atlas building. However, without a regularizer or a centrality term, nothing in Eq.~\eqref{eq:classical} keeps the atlas central, so we need to add a centrality term. For this, existing SVF-based methods 1) include no explicit centrality term and let the initialization and the regularizer determine the atlas position; 2) penalize the mean displacement through an additional loss term; or 3) enforce centrality explicitly as a hard constraint. In our approach, we adopt the hard-constraint centrality formulation by projecting the predicted velocities onto the zero-mean subspace.

Our formulation thus keeps the dissimilarity term of Eq.~\eqref{eq:classical} with SSD as $\mathcal{D}$, replaces the regularized optimization over the velocities with the predictions of $\Psi$, and enforces centrality with an additional constraint. We formulate our energy minimization problem iteratively since the atlas depends on the velocities through the warped images, and the velocities depend on the atlas through $\Psi$. At iteration $t$, we register the images to the previous atlas $A_{t-1}$, center the velocities, and update the atlas as
\begin{equation}
\hspace*{-\mathindent}\mathrlap{\begin{alignedat}[b]{2}
A_t = \argmin_{A}\;
& \sum_{i\in\mathcal{N}}\|I_i \circ \phi_i-A\|_2^2 && \eqlab{dissimilarity}\\
\text{where}\;
& \tilde v_i = \Psi(I_i,A_{t-1}) && \eqlab{registration}\\
& \{v_i\} = \argmin_{\{u_i\}}\, \sum_{i\in\mathcal{N}}\|u_i-\tilde v_i\|_2^2 && \\
& \phantom{\{v_i\} = {}}\text{s.t.}\; \sum_{i\in\mathcal{N}}u_i=0 && \eqlab{centrality}\\
& \phi_i = \exp(v_i)\,, &&
\end{alignedat}}
\label{eq:mono}
\end{equation}
where $\tilde v_i$ is the raw velocity field predicted for the pair $(I_i,A_{t-1})$, and the inner problem, called centrality, projects these predictions onto the zero-mean subspace. Both the dissimilarity and the centrality problems have closed-form solutions (see Appendix~\ref{app:projection} for the derivations), so Eq.~\eqref{eq:mono} becomes
\begin{equation}
\hspace*{-\mathindent}\mathrlap{\begin{alignedat}[b]{2}
\hphantom{\argmin_{A}\;}A_t ={}
& \frac{1}{N}\sum_{i\in\mathcal{N}} I_i\circ\phi_i && \eqlab{dissimilarity}\\
\text{where}\;
& \tilde v_i = \Psi(I_i,A_{t-1}) && \eqlab{registration}\\
& v_i = \tilde v_i-\frac{1}{N}\sum_{j\in\mathcal{N}}\tilde v_j && \eqlab{centrality}\\
& \mathrlap{\phi_i = \exp(v_i)\,.}\hphantom{\{v_i\} = \argmin_{\{u_i\}}\, \sum_{i\in\mathcal{N}}\|u_i-\tilde v_i\|_2^2} &&
\end{alignedat}}
\label{eq:mono_closed}
\end{equation}
Since the closed-form solution is a mean, we also initialize $A_0$ as the mean of all images without deformation and repeat the update for $T=6$ iterations. When we use IO, we skip it in the first iteration, since $A_0$ is the mean of unaligned images and too blurry for reliable refinement. Segmentation guidance also starts at the second iteration because it is part of IO. Appendix~\ref{app:update_stability} shows that the atlases stabilize within a few iterations. Appendix~\ref{app:centering} shows that they also stay central for held-out test images, and Appendix~\ref{app:runtime} reports the construction time. The same centered transformations also carry subject segmentations to the atlas space. When segmentations $\{S_i\}_{i=1}^N$ are available, we build an atlas segmentation $S_{A,t}$ alongside the intensity atlas,
\begin{equation}
S_{A,t} = \mathrm{Vote}\!\left( \left\{ S_i \circ \phi_i \right\}_{i\in\mathcal{N}} \right),
\label{eq:mono_seg}
\end{equation}
where $\mathrm{Vote}$ computes a voxelwise plurality vote across all subjects. When present, $S_{A,t}$ can also guide subsequent registration steps via the Dice terms in Eq.~\eqref{eq:io}, so for $t\geq 2$ the registration step of Eq.~\eqref{eq:mono} becomes
\begin{equation}
\tilde v_i=\Psi\bigl(I_i,A_{t-1}\,;\,S_i,S_{A,t-1}\bigr)\,,\qquad i\in\mathcal{N}\,.
\label{eq:mono_guided}
\end{equation}

\begin{algorithm}[t]
\caption{uniAtlas multimodal atlas building.}
\label{alg:uniatlas}
\small
\begin{algorithmic}[1]
\Require Images $\{(I_i,m_i)\}_{i=1}^N$, optional segmentations $\{S_i\}_{i=1}^N$
\Require Registration operator $\Psi$, number of iterations $T$
\Ensure Atlases $\{A^m\}_{m\in\M}$
\For{$m\in\M$}
\State $A^m_0 \gets \frac{1}{|\mathcal{N}_m|}\sum_{i\in\mathcal{N}_m} I_i$
\EndFor
\For{$t=1,\ldots,T$}
\For{$i=1,\ldots,N$}
    \If{segmentations are used and $t \ge 2$}
        \State $\tilde v_i \gets \frac{1}{|\M|}\sum_{k\in\M}\Psi(I_i,A^k_{t-1}\,;\,S_i,S^k_{A,t-1})$
    \Else
        \State $\tilde v_i \gets \frac{1}{|\M|}\sum_{k\in\M}\Psi(I_i,A^k_{t-1})$
    \EndIf
\EndFor
\State $\bar v \gets \frac{1}{|\M|}\sum_{k\in\M}\frac{1}{|\mathcal{N}_k|}\sum_{j\in\mathcal{N}_k}\tilde v_j$
\For{$i=1,\ldots,N$}
\State $\phi_i \gets \exp\bigl(\tilde v_i-\bar v\bigr)$
\EndFor
\For{$m\in\M$}
    \State $A^m_t \gets \frac{1}{|\mathcal{N}_m|}\sum_{i\in\mathcal{N}_m} I_i\circ\phi_i$
    \If{segmentations are used}
        \State $S^m_{A,t} \gets \mathrm{Vote}\bigl(\{ S_i\circ\phi_i: i\in\mathcal{N}_m \}\bigr)$
    \EndIf
\EndFor
\EndFor
\end{algorithmic}
\end{algorithm}

\subsection{Multimodal Atlas Building}\label{sec:multi-formulation}
We now extend the formulation to multiple modalities. Let $\M$ denote the set of modalities, $m_i\in\M$ the modality of image $I_i$, and $\mathcal{N}_m=\{i:m_i=m\}$ the set of image indices for modality $m$. We aim to build one atlas $A^m$ per modality in a shared anatomical coordinate frame across the modalities, while retaining the appearance of each modality. This task is harder than monomodal atlas building in two ways. First, images of different modalities have different intensities and cannot be averaged into one atlas. Hence, each atlas must be built from the images of its own modality. Second, the images may not be paired or aligned across modalities, and so subjects do not provide correspondences between modalities. Figure~\ref{fig:1d-example}a illustrates what happens in a 1D example when we apply the monomodal formulation separately to each modality. This preserves the original intensities. However, each atlas settles in its own coordinate frame. We solve this issue by coupling the atlases through the registrations. We register each image to the atlases of all modalities, which pulls each image toward a position between all atlases. This step aligns the atlases with each other, but we still need a centering constraint as in the monomodal formulation. Centering each modality separately would move each atlas to the mean of its own images, so we center all velocities jointly across modalities. Following Eq.~\eqref{eq:mono}, the multimodal atlas building formulation at iteration $t$ can be written as
\begin{equation}
\hspace*{-\mathindent}\mathrlap{\begin{alignedat}[b]{2}
\{A^m_t\} = \argmin_{\{A^m\}}\;
& \sum_{m\in\M}\sum_{i\in\mathcal{N}_m}\|I_i \circ \phi_i-A^m\|_2^2 && \eqlab{dissimilarity}\\
\text{where}\;
& \tilde v_i = \frac{1}{|\M|}\sum_{k\in\M}\Psi(I_i,A^k_{t-1}) && \eqlab{registration}\\
& \mathrlap{\{v_i\} = \argmin_{\{u_i\}}\, \sum_{m\in\M}\tfrac{1}{|\mathcal{N}_m|}\sum_{i\in\mathcal{N}_m}\|u_i-\tilde v_i\|_2^2} && \\
& \quad\text{s.t.}\; \sum_{m\in\M}\tfrac{1}{|\mathcal{N}_m|}\sum_{i\in\mathcal{N}_m}u_i=0 && \eqlab{centrality}\\
& \mathrlap{\phi_i = \exp(v_i)\,,}\hphantom{v_i = \tilde v_i-\tfrac{1}{|\M|}\sum_{k\in\M}\tfrac{1}{|\mathcal{N}_k|}\sum_{j\in\mathcal{N}_k}\tilde v_j} &&
\end{alignedat}}
\label{eq:multi-objective}
\end{equation}
where $\tilde v_i$ is the average of the velocity fields predicted for $I_i$ and each atlas of the previous iteration. The centering weights each image by $1/|\mathcal{N}_m|$, so each modality contributes equally to the shared frame regardless of its number of images. Weighting all images equally is also possible, but it would pull the shared frame toward the modality with the most images. As in the monomodal case, both problems have closed-form solutions (see Appendix~\ref{app:projection} for the derivations), so Eq.~\eqref{eq:multi-objective} becomes
\begin{equation}
\hspace*{-\mathindent}\mathrlap{\begin{alignedat}[b]{2}
\hphantom{\{A^m_t\} = \argmin_{\{A^m\}}\;}\mathllap{A^m_t ={}}
& \frac{1}{|\mathcal{N}_m|}\sum_{i\in\mathcal{N}_m} I_i\circ\phi_i,\ m\in\M && \eqlab{dissimilarity}\\
\text{where}\;
& \tilde v_i = \frac{1}{|\M|}\sum_{k\in\M}\Psi(I_i,A^k_{t-1}) && \eqlab{registration}\\
& v_i = \tilde v_i-\tfrac{1}{|\M|}\sum_{k\in\M}\tfrac{1}{|\mathcal{N}_k|}\sum_{j\in\mathcal{N}_k}\tilde v_j && \eqlab{centrality}\\
& \phi_i = \exp(v_i)\,. &&
\end{alignedat}}
\label{eq:multi_closed}
\end{equation}
For a single modality, the centering subtracts the mean over all $N$ images and $\tilde v_i$ contains one registration, so Eq.~\eqref{eq:multi_closed} reduces to Eq.~\eqref{eq:mono_closed}. Figure~\ref{fig:1d-example}b illustrates how this update aligns the atlases. Since every image registers to all atlases, the averaged velocities pull the atlases of all modalities toward the same position. The centering then moves all of them by the same amount to the balanced center. As in the monomodal case (Sec.~\ref{sec:mono}), we initialize the atlases and build the atlas segmentations separately for each modality. Algorithm~\ref{alg:uniatlas} summarizes the complete atlas building procedure.
\section{Experimental Setting}\label{sec:experiments}

\subsection{Datasets}\label{sec:datasets}
We evaluate uniAtlas on eight datasets covering abdominal, brain, lung, and knee anatomy across CT, MRI, and multi-sequence MRI. Five of these datasets contain multimodal or multi-sequence data. For simplicity, we refer to CT and each MRI sequence as a modality, so cross-modality transfer includes transfer between MRI sequences. 

We randomly divide each dataset by subject into an atlas building set, denoted \textit{Train}, and a held-out evaluation set, denoted \textit{Test}, which is evaluated using the atlas-as-a-bridge protocol of~\citet{Ding_2022_CVPR} extended to multimodal data (Sec.~\ref{sec:protocol}). For all datasets except IXI, we center each image on a selected anatomical region, as Appendix~\ref{app:implementation} describes. Table~\ref{tab:dataset_splits} summarizes the dataset splits.

\noindent\textbf{Kidney, Liver, and Spleen MR-CT.} Three organ-specific abdominal datasets derived from the Learn2Reg abdominal MR-CT data~\citep{hering2022learn2reg}. Each dataset contains unpaired full abdominal CT and MRI scans with organ segmentations. All three use the same 40 unpaired MRI scans and 54 CT scans, which are the CT scans of the eight labeled MR-CT pairs and 46 of the 49 unpaired CT scans. We exclude the other three unpaired CT scans because of poor segmentations. We evaluate one structure per dataset: the right kidney, the liver, and the spleen. We crop the organ regions from the full abdominal scans to focus on the target anatomy rather than the surrounding abdomen. We also note that the Learn2Reg abdominal MR-CT images are part of the MultiGradICON training set~\citep{demir2024multigradicon}, where MultiGradICON learns to register randomly sampled pairs of full abdominal volumes. However, uniAtlas registers each image to an atlas and uses organ crops, which differ from the training data of MultiGradICON.

\noindent\textbf{Duke Liver.} A multi-sequence liver MRI dataset~\citep{macdonald2023duke}. We use its four series with liver segmentations: a pre-contrast fat-suppressed baseline (Pre), the in-phase (IP) and opposed-phase (OP) echoes of a dual-echo acquisition, and a post-contrast portal-venous phase (PV). These series vary in fat suppression, chemical shift phase, and contrast state, so their intensities differ through MR contrast mechanisms rather than through a change in imaging modality. To simulate unpaired multimodal data, we assign each subject to only one sequence, so the alignment between the atlases of the sequences has to come from registration as in the MR-CT datasets. We note that this is not a useful setting in real applications since one would normally use the co-aligned series of each subject directly. We include it as a proof of concept because it adds another multimodal dataset with different MR contrasts.

\noindent\textbf{IXI.} A brain MRI dataset containing T1-, T2-, and PD-weighted images~\citep{IXI}. We derive segmentations of 32 brain structures using SynthSeg~\citep{billot2023synthseg} and use the images affinely aligned to MNI152 space~\citep{fonov2011unbiased, mazziotta2001probabilistic}. We use the 319 subjects scanned at Guy's Hospital on a Philips 1.5 T scanner and assign each subject to a single sequence, so the sequences do not share subjects.

\noindent\textbf{NLST Lung, Pancreas CT, and SKI10 Knee.} NLST Lung is a chest CT dataset from the National Lung Screening Trial~\citep{national2011national,hering2022learn2reg} using the baseline scan of each of its 210 subjects, Pancreas CT is an abdominal CT dataset of 80 cases from The Cancer Imaging Archive~\citep{roth2016data}, and SKI10 Knee is a knee MRI dataset from the SKI10 challenge~\citep{heimann2010segmentation}, of which we use all 100 labeled training cases. These datasets are all monomodal. NLST provides lung segmentations, Pancreas CT provides pancreas segmentations, and SKI10 provides segmentations of the femur, the tibia, and their cartilages.

None of the images in Duke Liver, IXI, NLST, Pancreas CT, and SKI10 are in the MultiGradICON training set~\citep{demir2024multigradicon}, so these five datasets test generalization to unseen data.
\begin{table}[pos=t]
\centering
\caption{Dataset splits for atlas building (Train) and held-out evaluation (Test). Slash-separated counts follow the listed modality order. $^\dagger$For Duke Liver, we use unique (i.e. non-overlapping) subjects for each sequence during atlas building, and evaluate on  all test subjects without intra-subject registration.}
\label{tab:dataset_splits}
\fontsize{8}{9.5}\selectfont
\setlength{\tabcolsep}{4pt}
\renewcommand{\arraystretch}{1.18}
\begin{NiceTabular}{@{}llrr@{}}
\CodeBefore
\rowcolor{tableHeader}{1}
\rowcolor{black!3}{3,5,7,9}
\Body
\toprule
Dataset & Modality & Train & Test \\
\midrule
Kidney MR-CT & CT/MRI & 44/34 & 10/6 \\
Liver MR-CT & CT/MRI & 44/34 & 10/6 \\
Spleen MR-CT & CT/MRI & 44/34 & 10/6 \\
Duke Liver & Pre/IP/OP/PV & 19/19/19/19 & 19$^\dagger$ \\
IXI & PD/T1w/T2w & 85/85/85 & 22/21/21 \\
NLST Lung & CT & 168 & 42 \\
SKI10 Knee & MRI & 80 & 20 \\
Pancreas CT & CT & 64 & 16 \\
\bottomrule
\end{NiceTabular}
\end{table}

\subsection{Comparison Methods}\label{sec:baselines}

We evaluate three uniAtlas variants against ANTs, Aladdin, and MultiMorph. The default uniAtlas uses the pretrained network without instance optimization (IO). The uniAtlas\textsubscript{IO} variant adds 50 IO steps per image-atlas pair from the second iteration on, and uniAtlas\textsubscript{IO,Seg} adds segmentation guidance (Sec.~\ref{sec:reg}). We build two kinds of atlases. A monomodal atlas is built from the images of one modality alone. A multimodal atlas is a set of atlases, one per modality, that uniAtlas builds jointly (Sec.~\ref{sec:multi-formulation}).

\noindent\textbf{ANTs}~\citep{avants2008symmetric, AVANTS20102457} alternates between registering every subject to the current atlas with SyN and updating the atlas from the warped images, and it does not need training but solves a nonparametric registration for every subject at every iteration. The ANTs\textsubscript{Seg} variant adds the training segmentations as one-hot channels in the SyN objective.

\noindent\textbf{Aladdin}~\citep{Ding_2022_CVPR} jointly learns an atlas and a registration network using pairwise alignment losses. Aladdin builds an atlas for one modality at a time and does not use segmentations during training, so we train a separate image-only model for each modality of each dataset.

\noindent\textbf{MultiMorph}~\citep{abulnaga2025multimorph} is the closest comparison method to uniAtlas, since it predicts the atlas of a new dataset without any tuning. Its released model is trained only on brain MRI, so we evaluate it only on brain tasks.

\subsection{Evaluation Protocol}\label{sec:protocol}
Evaluating test images in the atlas space is not comparable across methods because each method builds a different space, and warping atlas segmentations to the images requires segmenting a blurry atlas. Following the atlas-as-a-bridge protocol of Aladdin~\citep{Ding_2022_CVPR}, we register each test image to the atlas, compose two such registrations to map one subject onto another, and score the transferred segmentation in the target image's own space. This score is comparable across atlases and does not need any atlas segmentation. We write $\phi_{a\to b}$ for the map that samples $a$ in the frame of $b$.

\noindent\textbf{Within-modality transfer.} Let $I_i$ and $I_j$ be two test images of the same modality with segmentations $S_i$ and $S_j$, and let $A$ be the atlas of that modality. We register each image to $A$ and compose the two registrations,
\begin{equation}
\phi_{i\to j}
=
\phi_{i\to A}
\circ
\phi_{A\to j}\,.
\label{eq:bridge_mono}
\end{equation}
For each target $I_j$, we warp the segmentations of all other test images of its modality into its frame by nearest-neighbor resampling, assign each voxel the segmentation class with the most votes, and compare the voted segmentation with $S_j$. We report the Dice score as
\begin{equation}
\begin{aligned}
\hat S_j&=\mathrm{Vote}\bigl(\{S_i\circ\phi_{i\to j}\}_{i\neq j}\bigr)\,,\\
\mathrm{Dice}_j&=\frac{1}{K}\sum_{k=1}^{K}\frac{2\,|\hat S_j^k\cap S_j^k|}{|\hat S_j^k|+|S_j^k|}\,,
\end{aligned}
\label{eq:dice}
\end{equation}
where $\mathrm{Vote}$ is the voting step, and $S^k$ denotes the voxels of structure $k$ among the $K$ structures.

\begin{figure}[pos=tbp]
\centering
\includegraphics[width=0.80\linewidth]{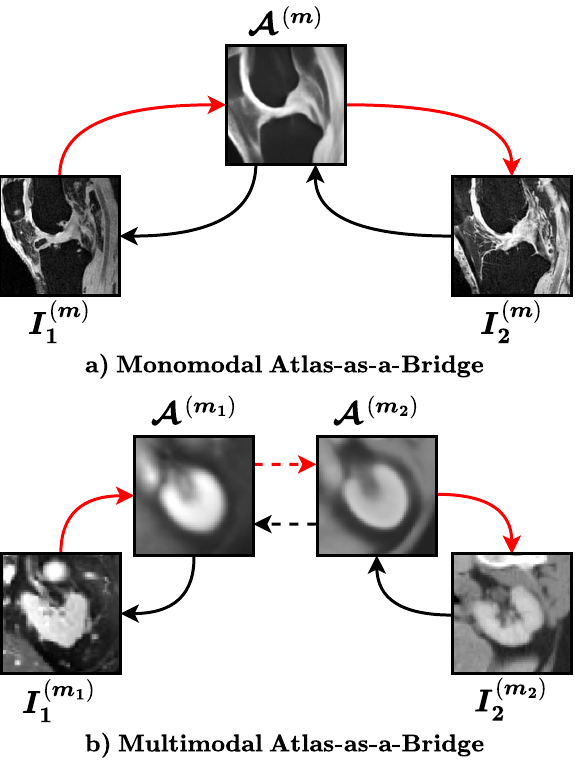}
    \caption{Atlas-as-a-bridge segmentation transfer (a) within and (b) across modalities. Jointly built atlases share one coordinate system, so the dashed link is the identity. Separately built atlases need an extra atlas-to-atlas registration. Red and black arrows show the two transfer directions.}
    \label{fig:atlas_bridge}
    \vspace{-5mm}
\end{figure}

\noindent\textbf{Cross-modality transfer.}
We extend the atlas-as-a-bridge protocol to multimodal atlases, where $I_i$ and $I_j$ come from different modalities $m_i\neq m_j$. The main difference is that the path from $I_i$ to $I_j$ goes through both atlases $A^{m_i}$ and $A^{m_j}$, so this setting tests whether the atlases place the same anatomy at the same location. If the atlases are aligned by construction, as in uniAtlas, we register each image to the atlas of its own modality and compose the two registrations directly,
\begin{equation}
\phi_{i\to j}
=
\phi_{i\to A^{m_i}}
\circ
\phi_{A^{m_j}\to j}\,.
\label{eq:bridge}
\end{equation}
Otherwise, as for atlases built separately for each modality, the transfer needs an additional atlas-to-atlas registration,
\begin{equation}
\phi_{i\to j}
=
\phi_{i\to A^{m_i}}
\circ
\phi_{A^{m_i}\to A^{m_j}}
\circ
\phi_{A^{m_j}\to j}\,.
\label{eq:bridge3}
\end{equation}
This extra step registers two atlases of different modalities, a difficult multimodal registration problem whose error adds to every cross-modality pair. We hypothesize that a shared frame avoids this error. For each target $I_j$ and source modality $m\neq m_j$, we vote over the transferred segmentations of all test images of modality $m$ and report the Dice score as
\begin{equation}
\begin{aligned}
\hat S_j^{m}&=\mathrm{Vote}\bigl(\{S_i\circ\phi_{i\to j}\}_{i\in\mathcal{T}_m}\bigr)\,,\\
\mathrm{Dice}_j^{m}&=\frac{1}{K}\sum_{k=1}^{K}\frac{2\,|\hat S_j^{m,k}\cap S_j^k|}{|\hat S_j^{m,k}|+|S_j^k|}\,,
\end{aligned}
\label{eq:dice_cross}
\end{equation}
where $\mathcal{T}_m$ is the set of test images of modality $m$. Figure~\ref{fig:atlas_bridge} illustrates both within-modality and cross-modality transfer.

\noindent\textbf{Metrics.} For each target test image $I_j$, we compare the voted segmentation $\hat S_j$ (Eq.~\eqref{eq:dice}) or $\hat S_j^m$ (Eq.~\eqref{eq:dice_cross}) with its reference segmentation $S_j$. We report the Dice score and the 95th-percentile Hausdorff distance (HD) in millimeters, both averaged over the $K$ structures and then over all target images. To measure the regularity of the transformations, we report folding as the percentage of voxels with a negative Jacobian determinant, averaged over all composed transformations $\phi_{i\to j}$. To compare two methods, we pair their scores by target and run a two-sided paired $t$-test. We correct the $p$-values for multiple comparisons with the Holm method~\citep{holm1979simple} and consider a difference significant when the corrected $p<0.05$. Mean rows first average the modalities or modality pairs within each dataset and then weight the datasets equally.

\noindent\textbf{Registration at test time.} We evaluate each atlas using the registration method from its own pipeline, without test-time segmentation guidance. Every uniAtlas variant uses MultiGradICON with 50 IO steps, while ANTs and MultiMorph (following its original evaluation) use ANTs. Because Aladdin has no cross-modality model, it uses its own network within a modality and ANTs for the atlas-to-atlas registration. We run every ANTs registration with three random seeds and report the mean. To separate atlas quality from test-time registration, Appendix~\ref{app:controlled_ants} repeats the evaluation for all methods using NiftyReg and ConvexAdam, and Appendix~\ref{app:inference_registration} compares three test-time registration methods on uniAtlas. Registration hyperparameters are listed in Appendix~\ref{app:baseline_settings}.
\begin{table*}[pos=ht]
\centering
    \caption{Within-modality segmentation transfer. Dice is in percent and HD in mm. Bold and underlining indicate the best image-only and segmentation-guided results respectively. $^{*}$ marks a uniAtlas improvement over all comparison methods (patient-paired $t$-tests with Holm correction, $p<0.05$). $J_{<0}$ denotes folding. Mean weights datasets equally. uniAtlas\textsubscript{IO} achieves the highest mean Dice among image-only methods. The default uniAtlas leads the image-only comparison methods on 14 of the 16 modalities.}
\label{tab:within_permod}
\fontsize{8}{9.5}\selectfont
\setlength{\tabcolsep}{2.4pt}
\renewcommand{\arraystretch}{1.10}
\begin{adjustbox}{max width=\textwidth}
\begin{NiceTabular}{@{}l@{\hspace{4pt}}l@{\hspace{4pt}}D{.}{.}{2.1}@{\hspace{2pt}}D{.}{.}{2.1}@{\hspace{2pt}}c@{\hspace{4pt}}D{.}{.}{2.1}@{\hspace{2pt}}D{.}{.}{2.1}@{\hspace{2pt}}c@{\hspace{4pt}}D{.}{.}{2.1}@{\hspace{2pt}}D{.}{.}{2.1}@{\hspace{2pt}}c@{\hspace{4pt}}D{.}{.}{2.1}@{\hspace{2pt}}D{.}{.}{2.1}@{\hspace{2pt}}c@{\hspace{4pt}}D{.}{.}{2.1}@{\hspace{2pt}}D{.}{.}{2.1}@{\hspace{2pt}}c@{\hspace{4pt}}D{.}{.}{2.3}@{\hspace{2pt}}D{.}{.}{2.1}@{\hspace{2pt}}c@{\hspace{4pt}}D{.}{.}{2.1}@{\hspace{2pt}}D{.}{.}{2.1}@{\hspace{2pt}}c@{}}
\CodeBefore
\rowcolor{tableHeader}{1,2,3}
\rowcolor{black!3}{6,7,10,11,12,13,17,19}
\Body
\toprule
\Block{3-1}{Dataset} & \Block{3-1}{Mod.} & \multicolumn{9}{c}{uniAtlas} & \multicolumn{6}{c}{ANTs} & \Block{2-3}{Aladdin} &  &  & \Block{2-3}{MultiMorph} &  &  \\
\cmidrule(lr){3-11}\cmidrule(lr){12-17}
 &  & \multicolumn{3}{c}{Default} & \multicolumn{3}{c}{IO} & \multicolumn{3}{c}{IO,Seg} & \multicolumn{3}{c}{Image-only} & \multicolumn{3}{c}{Seg} &  &  &  &  &  &  \\
\cmidrule(lr){3-5}\cmidrule(lr){6-8}\cmidrule(lr){9-11}\cmidrule(lr){12-14}\cmidrule(lr){15-17}\cmidrule(lr){18-20}\cmidrule(lr){21-23}
 &  & \multicolumn{1}{c}{\makecell{Dice\\(\%)}} & \multicolumn{1}{c}{\makecell{HD\\(mm)}} & \makecell{$J_{<0}$\\(\%)} & \multicolumn{1}{c}{\makecell{Dice\\(\%)}} & \multicolumn{1}{c}{\makecell{HD\\(mm)}} & \makecell{$J_{<0}$\\(\%)} & \multicolumn{1}{c}{\makecell{Dice\\(\%)}} & \multicolumn{1}{c}{\makecell{HD\\(mm)}} & \makecell{$J_{<0}$\\(\%)} & \multicolumn{1}{c}{\makecell{Dice\\(\%)}} & \multicolumn{1}{c}{\makecell{HD\\(mm)}} & \makecell{$J_{<0}$\\(\%)} & \multicolumn{1}{c}{\makecell{Dice\\(\%)}} & \multicolumn{1}{c}{\makecell{HD\\(mm)}} & \makecell{$J_{<0}$\\(\%)} & \multicolumn{1}{c}{\makecell{Dice\\(\%)}} & \multicolumn{1}{c}{\makecell{HD\\(mm)}} & \makecell{$J_{<0}$\\(\%)} & \multicolumn{1}{c}{\makecell{Dice\\(\%)}} & \multicolumn{1}{c}{\makecell{HD\\(mm)}} & \makecell{$J_{<0}$\\(\%)} \\
\midrule
\Block[l]{2-1}{Kidney\\MR-CT} & CT & \mathbf{87}.\mathbf{5}^{*} & \mathbf{5}.\mathbf{7} & 0.19 & 87.4^{*} & 6.0 & 0.07 & \multicolumn{1}{c}{$\underline{87.8}^{*}$} & \multicolumn{1}{c}{$\underline{5.3}$} & 0.19 & 68.6 & 16.4 & 0 & 75.8 & 11.5 & 0 & 72.7 & 10.5 & $<$0.01 &  &  &  \\
 & MRI & \mathbf{89}.\mathbf{3} & \mathbf{5}.\mathbf{1} & 0.19 & \mathbf{89}.\mathbf{3} & 5.3 & 0.21 & \multicolumn{1}{c}{$\underline{89.3}$} & \multicolumn{1}{c}{$\underline{5.3}$} & 0.17 & 86.3 & 7.4 & 0 & 85.7 & 8.2 & 0 & 87.4 & 6.1 & 0.02 &  &  &  \\
\datasetseparator
\Block[l]{2-1}{Liver\\MR-CT} & CT & 87.2^{*} & \mathbf{17}.\mathbf{3}^{*} & 0.53 & \mathbf{87}.\mathbf{8}^{*} & \mathbf{17}.\mathbf{3} & 0.52 & \multicolumn{1}{c}{$\underline{87.5}^{*}$} & \multicolumn{1}{c}{$\underline{19.8}$} & 0.51 & 70.1 & 33.7 & 0 & 72.3 & 32.0 & 0 & 79.6 & 24.4 & 0.27 &  &  &  \\
 & MRI & 88.8 & 29.2 & 0.54 & \mathbf{88}.\mathbf{9} & \mathbf{29}.\mathbf{0} & 0.56 & \multicolumn{1}{c}{$\underline{89.8}$} & \multicolumn{1}{c}{$\underline{28.4}$} & 0.51 & 84.7 & 37.9 & 0 & 85.0 & 37.6 & 0 & 81.4 & 34.2 & 0.58 &  &  &  \\
\datasetseparator
\Block[l]{2-1}{Spleen\\MR-CT} & CT & 85.4^{*} & 10.9 & 0.64 & \mathbf{86}.\mathbf{3}^{*} & \mathbf{10}.\mathbf{2} & 0.64 & \multicolumn{1}{c}{$\underline{86.2}^{*}$} & \multicolumn{1}{c}{$\underline{10.4}$} & 0.70 & 61.4 & 26.3 & 0 & 63.4 & 25.8 & 0 & 70.2 & 18.8 & 0.21 &  &  &  \\
 & MRI & 81.9 & 34.1 & 0.90 & \mathbf{82}.\mathbf{0} & 33.6 & 1.00 & \multicolumn{1}{c}{$\underline{82.8}$} & \multicolumn{1}{c}{$\underline{32.6}$} & 0.82 & 69.7 & 36.1 & 0 & 67.3 & 37.5 & 0 & 78.9 & \mathbf{26}.\mathbf{3} & 0.63 &  &  &  \\
\datasetseparator
\Block[l]{4-1}{Duke\\Liver} & Pre & \mathbf{84}.\mathbf{4}^{*} & \mathbf{23}.\mathbf{2}^{*} & 0.45 & 83.4^{*} & 24.2^{*} & 0.45 & \multicolumn{1}{c}{$\underline{85.4}^{*}$} & \multicolumn{1}{c}{$\underline{22.0}^{*}$} & 0.42 & 71.3 & 33.5 & 0 & 73.6 & 33.1 & 0 & 62.1 & 42.6 & 2.29 &  &  &  \\
 & IP & \mathbf{73}.\mathbf{8}^{*} & 33.6 & 0.14 & 73.7^{*} & \mathbf{33}.\mathbf{0} & 0.12 & \multicolumn{1}{c}{$\underline{76.5}^{*}$} & \multicolumn{1}{c}{$\underline{28.6}^{*}$} & 0.12 & 66.1 & 38.3 & 0 & 66.9 & 37.2 & 0 & 57.4 & 48.5 & 3.47 &  &  &  \\
 & OP & \mathbf{79}.\mathbf{5}^{*} & 28.2^{*} & 0.19 & 79.4^{*} & \mathbf{27}.\mathbf{5}^{*} & 0.20 & \multicolumn{1}{c}{$\underline{81.1}^{*}$} & \multicolumn{1}{c}{$\underline{27.8}^{*}$} & 0.20 & 68.8 & 37.8 & 0 & 67.9 & 38.7 & 0 & 60.7 & 40.2 & 1.72 &  &  &  \\
 & PV & \mathbf{88}.\mathbf{1}^{*} & \mathbf{22}.\mathbf{8}^{*} & 0.36 & \mathbf{88}.\mathbf{1}^{*} & 23.2^{*} & 0.36 & \multicolumn{1}{c}{$\underline{88.7}^{*}$} & \multicolumn{1}{c}{$\underline{23.2}^{*}$} & 0.41 & 75.1 & 37.1 & 0 & 75.0 & 36.7 & 0 & 74.6 & 34.4 & 2.22 &  &  &  \\
\datasetseparator
\Block[l]{3-1}{IXI} & PD & 85.1 & \mathbf{1}.\mathbf{8}^{*} & $<$0.01 & 85.1 & \mathbf{1}.\mathbf{8}^{*} & $<$0.01 & 85.2 & \multicolumn{1}{c}{$\underline{1.8}^{*}$} & $<$0.01 & \mathbf{85}.\mathbf{2} & 1.9 & 0 & \multicolumn{1}{c}{$\underline{85.3}$} & \multicolumn{1}{c}{$\underline{1.8}$} & 0 & 81.3 & 2.2 & 0 & \mathbf{85}.\mathbf{2} & 1.9 & 0 \\
 & T1w & \mathbf{86}.\mathbf{5}^{*} & \mathbf{1}.\mathbf{7} & $<$0.01 & \mathbf{86}.\mathbf{5}^{*} & \mathbf{1}.\mathbf{7} & $<$0.01 & \multicolumn{1}{c}{$\underline{86.6}^{*}$} & \multicolumn{1}{c}{$\underline{1.7}$} & $<$0.01 & 85.2 & 1.8 & 0 & 85.3 & 1.8 & 0 & 84.9 & 1.8 & 0.06 & 85.1 & 1.8 & 0 \\
 & T2w & \mathbf{86}.\mathbf{0}^{*} & \mathbf{1}.\mathbf{8}^{*} & $<$0.01 & \mathbf{86}.\mathbf{0}^{*} & \mathbf{1}.\mathbf{8}^{*} & $<$0.01 & \multicolumn{1}{c}{$\underline{86.0}^{*}$} & \multicolumn{1}{c}{$\underline{1.8}^{*}$} & $<$0.01 & 84.6 & 2.0 & 0 & 84.6 & 2.0 & 0 & 83.1 & 2.2 & $<$0.01 & 84.7 & 2.1 & 0 \\
\datasetseparator
NLST & CT & 97.6 & \mathbf{2}.\mathbf{6} & 0.05 & 97.6 & \mathbf{2}.\mathbf{6} & 0.09 & \multicolumn{1}{c}{$\underline{97.6}$} & \multicolumn{1}{c}{$\underline{2.6}$} & 0.06 & 95.8 & 8.6 & 0 & 95.9 & 8.4 & 0 & \mathbf{98}.\mathbf{3} & \mathbf{2}.\mathbf{6} & 0.36 &  &  &  \\
\datasetseparator
SKI10 & MRI & 79.1^{*} & 3.6^{*} & 0.10 & \mathbf{79}.\mathbf{3}^{*} & \mathbf{3}.\mathbf{3}^{*} & 0.08 & \multicolumn{1}{c}{$\underline{79.9}^{*}$} & \multicolumn{1}{c}{$\underline{3.0}^{*}$} & 0.10 & 72.1 & 6.7 & 0 & 72.3 & 6.4 & 0 & 72.5 & 5.2 & 0.29 &  &  &  \\
\datasetseparator
Pancreas & CT & 63.3^{*} & \mathbf{11}.\mathbf{2}^{*} & 0.09 & \mathbf{63}.\mathbf{4}^{*} & 11.8^{*} & 0.08 & \multicolumn{1}{c}{$\underline{66.1}^{*}$} & \multicolumn{1}{c}{$\underline{11.5}^{*}$} & 0.08 & 32.2 & 20.2 & 0 & 38.3 & 19.5 & 0 & 39.5 & 24.2 & 2.35 &  &  &  \\
\midrule
\multicolumn{2}{l}{Mean} & 83.4 & \mathbf{12}.\mathbf{1} & 0.25 & \mathbf{83}.\mathbf{5} & \mathbf{12}.\mathbf{1} & 0.25 & \multicolumn{1}{c}{$\underline{84.3}$} & \multicolumn{1}{c}{$\underline{11.9}$} & 0.25 & 72.0 & 19.1 & 0 & 73.4 & 18.6 & 0 & 74.0 & 17.0 & 0.79 & \multicolumn{1}{c}{---} & \multicolumn{1}{c}{---} & \multicolumn{1}{c}{---} \\
\bottomrule
\end{NiceTabular}
\end{adjustbox}
\end{table*}

\section{Results}
\label{sec:results}

A good atlas builder should produce atlases that transfer segmentations accurately within each modality and across modalities when several are available. We organize our experiments around four questions. 1) Can uniAtlas build monomodal atlases that transfer segmentations within a modality as accurately as methods that optimize on or train for each dataset (Sec.~\ref{sec:q_mono})? 2) Do multimodal uniAtlas atlases transfer segmentations across modalities more accurately than the comparison methods (Sec.~\ref{sec:q_multi})? 3) When do instance optimization and segmentation guidance during building improve transfer or atlas alignment (Secs.~\ref{sec:q_mono} and~\ref{sec:q_multi})? 4) Does joint multimodal atlas building improve segmentation transfer compared to separately built atlases (Sec.~\ref{sec:q_joint})?

\subsection{Monomodal Atlas Building}\label{sec:q_mono}
We first evaluate the monomodal atlas building performance of uniAtlas and examine the effects of instance optimization and segmentation guidance during building. For every method, we build monomodal atlases using the images from each dataset and modality separately. We evaluate all 16 modalities and sequences with the within-modality atlas-as-a-bridge protocol of Sec.~\ref{sec:protocol}, and Table~\ref{tab:within_permod} reports Dice, HD, and folding results.

\begin{figure*}[pos=ht]
    \centering
    \includegraphics[width=0.92\textwidth]{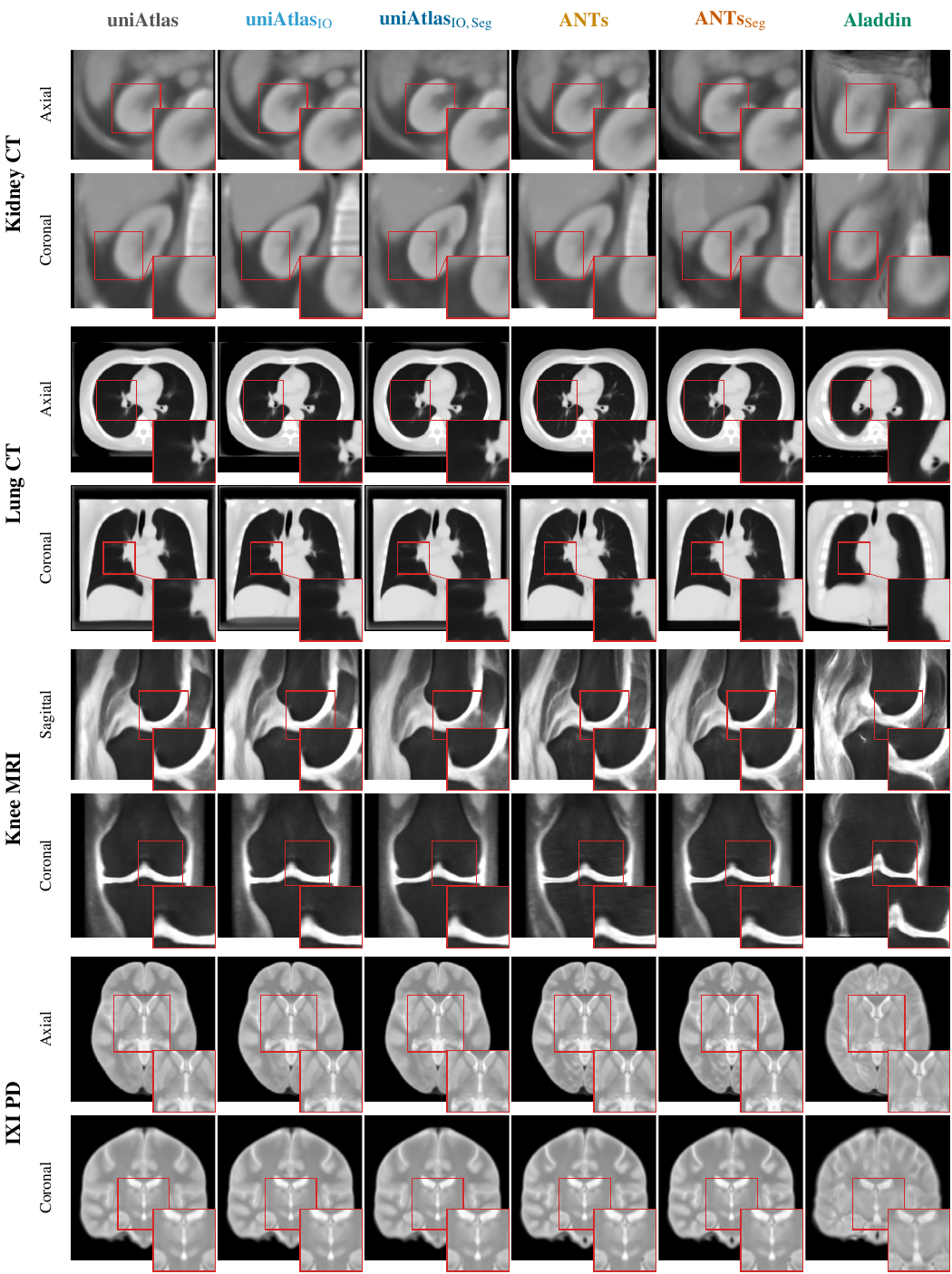}
    \caption{Monomodal atlases built by each method (columns) for one modality of four datasets, shown in two orthogonal views per dataset. Views are cropped to focus on the anatomy. Insets enlarge the regions in the \textcolor{red}{red boxes}. Even the default uniAtlas, which uses neither IO nor segmentations during atlas building and does not require dataset-specific training, produces anatomically plausible atlases with clear organ and bone boundaries.}
    \label{fig:atlas_qualitative}
\end{figure*}

The default uniAtlas, which uses neither instance optimization nor segmentations during atlas building, achieves a mean Dice of $83.4\%$, against $72.0\%$ for ANTs and $74.0\%$ for Aladdin. It outperforms every comparison method, including ANTs\textsubscript{Seg}, on 14 of the 16 modalities and sequences, and the improvement is statistically significant on 11 of them. The performance gains are largest on the abdominal CT and Duke Liver datasets. Over the strongest image-only comparison method, uniAtlas improves Dice by $23.8$ points on Pancreas CT, $15.2$ on Spleen CT, $14.8$ on Kidney CT, $7.6$ on Liver CT, and $7.7$ to $13.1$ across the four Duke Liver sequences, along with $6.6$ points on SKI10 Knee. uniAtlas falls slightly behind only on IXI PD and NLST. On IXI PD, ANTs\textsubscript{Seg} outperforms uniAtlas by $0.2$ Dice points while ANTs and MultiMorph lead by $0.1$ points, and none of these differences is significant. On NLST, Aladdin leads by $0.7$ Dice points with equal HD. These small gaps come mainly from the test-time registration rather than from the atlases. Both ANTs variants and MultiMorph register test images with ANTs, whose SyN registration was developed mainly on brain MRI~\citep{avants2008symmetric}. Aladdin registers them with a network trained on each dataset, while MultiGradICON is a general registration model. In Appendix~\ref{app:controlled_ants}, we additionally evaluate all atlases with common test-time registrations to isolate this effect. Table~\ref{tab:common_registration_monomodal} shows that with NiftyReg, uniAtlas matches the best image-only comparison method on both IXI PD and NLST.

We next test whether instance optimization (IO) and segmentation guidance during atlas building improve within-modality transfer. Instance optimization alone has little effect on performance. uniAtlas\textsubscript{IO} changes Dice by at most $1.0$ point over uniAtlas and raises the mean Dice from $83.4\%$ to $83.5\%$. We hypothesize two reasons. 1) The pretrained network already registers images of the same modality accurately and leaves little for IO to correct. 2) Any remaining errors vary across subjects and largely cancel when the atlas averages many warped images. Segmentation guidance helps more and brings the largest gains on Duke Liver and Pancreas CT. It raises Dice over uniAtlas\textsubscript{IO} by up to $2.8$ points on Duke Liver IP and increases the mean Dice to $84.3\%$. uniAtlas\textsubscript{IO,Seg} also outperforms ANTs\textsubscript{Seg} on 15 of the 16 modalities and sequences (all except IXI PD) and achieves its largest gain of $27.8$ Dice points on Pancreas CT. The transformations of all three uniAtlas variants fold at most $1\%$ of voxels, against $0\%$ for ANTs and up to $3.47\%$ for Aladdin.

Figure~\ref{fig:atlas_qualitative} compares atlases visually, and Appendix~\ref{app:qualitative} provides additional visual results. Appendix~\ref{app:inference_registration} shows that uniAtlas outperforms ANTs and Aladdin on average even without test-time IO. Appendix~\ref{app:sharpening} shows that sharpening the atlases, as ANTs does by default, makes them look crisper but does not improve the atlas-as-a-bridge performance.

\subsection{Multimodal Atlas Building}\label{sec:q_multi}
\begin{table*}[pos=ht]
\centering
\caption{Cross-modality segmentation transfer, averaged over both directions. Dice is in percent and HD in mm. Bold and underlining indicate the best image-only and segmentation-guided results, respectively. $^{*}$ marks a uniAtlas improvement over all comparison methods (patient-paired $t$-tests with Holm correction, $p<0.05$). $J_{<0}$ denotes folding. uniAtlas\textsubscript{IO,Seg} achieves the highest Dice on all 12 pairs. Mean weights datasets equally.}
\label{tab:cross_permod}
\fontsize{8}{9.5}\selectfont
\setlength{\tabcolsep}{2.4pt}
\renewcommand{\arraystretch}{1.10}
\begin{adjustbox}{max width=\textwidth}
\begin{NiceTabular}{@{}l@{\hspace{4pt}}l@{\hspace{4pt}}D{.}{.}{2.1}@{\hspace{2pt}}D{.}{.}{2.1}@{\hspace{2pt}}c@{\hspace{4pt}}D{.}{.}{2.1}@{\hspace{2pt}}D{.}{.}{2.1}@{\hspace{2pt}}c@{\hspace{4pt}}D{.}{.}{2.1}@{\hspace{2pt}}D{.}{.}{2.1}@{\hspace{2pt}}c@{\hspace{4pt}}D{.}{.}{2.1}@{\hspace{2pt}}D{.}{.}{2.1}@{\hspace{2pt}}c@{\hspace{4pt}}D{.}{.}{2.1}@{\hspace{2pt}}D{.}{.}{2.1}@{\hspace{2pt}}c@{\hspace{4pt}}D{.}{.}{2.3}@{\hspace{2pt}}D{.}{.}{2.1}@{\hspace{2pt}}c@{\hspace{4pt}}D{.}{.}{2.1}@{\hspace{2pt}}D{.}{.}{2.1}@{\hspace{2pt}}c@{}}
\CodeBefore
\rowcolor{tableHeader}{1,2,3}
\rowcolor{black!3}{5,7,8,9,10,11,12}
\Body
\toprule
\Block{3-1}{Dataset} & \Block{3-1}{Pair} & \multicolumn{9}{c}{uniAtlas} & \multicolumn{6}{c}{ANTs} & \Block{2-3}{Aladdin} &  &  & \Block{2-3}{MultiMorph} &  &  \\
\cmidrule(lr){3-11}\cmidrule(lr){12-17}
 &  & \multicolumn{3}{c}{Default} & \multicolumn{3}{c}{IO} & \multicolumn{3}{c}{IO,Seg} & \multicolumn{3}{c}{Image-only} & \multicolumn{3}{c}{Seg} &  &  &  &  &  &  \\
\cmidrule(lr){3-5}\cmidrule(lr){6-8}\cmidrule(lr){9-11}\cmidrule(lr){12-14}\cmidrule(lr){15-17}\cmidrule(lr){18-20}\cmidrule(lr){21-23}
 &  & \multicolumn{1}{c}{\makecell{Dice\\(\%)}} & \multicolumn{1}{c}{\makecell{HD\\(mm)}} & \makecell{$J_{<0}$\\(\%)} & \multicolumn{1}{c}{\makecell{Dice\\(\%)}} & \multicolumn{1}{c}{\makecell{HD\\(mm)}} & \makecell{$J_{<0}$\\(\%)} & \multicolumn{1}{c}{\makecell{Dice\\(\%)}} & \multicolumn{1}{c}{\makecell{HD\\(mm)}} & \makecell{$J_{<0}$\\(\%)} & \multicolumn{1}{c}{\makecell{Dice\\(\%)}} & \multicolumn{1}{c}{\makecell{HD\\(mm)}} & \makecell{$J_{<0}$\\(\%)} & \multicolumn{1}{c}{\makecell{Dice\\(\%)}} & \multicolumn{1}{c}{\makecell{HD\\(mm)}} & \makecell{$J_{<0}$\\(\%)} & \multicolumn{1}{c}{\makecell{Dice\\(\%)}} & \multicolumn{1}{c}{\makecell{HD\\(mm)}} & \makecell{$J_{<0}$\\(\%)} & \multicolumn{1}{c}{\makecell{Dice\\(\%)}} & \multicolumn{1}{c}{\makecell{HD\\(mm)}} & \makecell{$J_{<0}$\\(\%)} \\
\midrule
\makecell[l]{Kidney\\MR-CT} & CT$\leftrightarrow$MRI & 83.9^{*} & \mathbf{13}.\mathbf{1}^{*} & 0.96 & \mathbf{85}.\mathbf{5}^{*} & \mathbf{13}.\mathbf{1}^{*} & 0.61 & \multicolumn{1}{c}{$\underline{86.2}^{*}$} & \multicolumn{1}{c}{$\underline{12.6}^{*}$} & 0.52 & 51.7 & 29.1 & 0 & 49.8 & 27.2 & 0 & 61.0 & 23.8 & 5.24 &  &  &  \\
\datasetseparator
\makecell[l]{Liver\\MR-CT} & CT$\leftrightarrow$MRI & 73.8 & 36.2 & 0.78 & \mathbf{75}.\mathbf{5} & \mathbf{34}.\mathbf{8} & 0.76 & \multicolumn{1}{c}{$\underline{86.7}^{*}$} & \multicolumn{1}{c}{$\underline{28.4}^{*}$} & 0.70 & 71.8 & 37.8 & 0 & 71.9 & 37.1 & 0 & 66.3 & 45.2 & 0.68 &  &  &  \\
\datasetseparator
\makecell[l]{Spleen\\MR-CT} & CT$\leftrightarrow$MRI & 77.6^{*} & 23.5^{*} & 1.09 & \mathbf{81}.\mathbf{0}^{*} & \mathbf{21}.\mathbf{1}^{*} & 1.23 & \multicolumn{1}{c}{$\underline{84.8}^{*}$} & \multicolumn{1}{c}{$\underline{20.2}^{*}$} & 1.01 & 58.7 & 33.9 & 0 & 59.4 & 33.3 & 0 & 58.2 & 35.5 & 2.11 &  &  &  \\
\datasetseparator
\Block[l]{6-1}{Duke\\Liver} & Pre$\leftrightarrow$IP & \mathbf{74}.\mathbf{3} & \mathbf{29}.\mathbf{5}^{*} & 0.20 & 72.9 & 30.0^{*} & 0.18 & \multicolumn{1}{c}{$\underline{80.3}^{*}$} & \multicolumn{1}{c}{$\underline{25.3}^{*}$} & 0.24 & 68.1 & 37.0 & 0 & 70.0 & 35.5 & 0 & 54.6 & 51.1 & 5.65 &  &  &  \\
 & Pre$\leftrightarrow$OP & 82.1^{*} & 24.4^{*} & 0.22 & \mathbf{82}.\mathbf{3}^{*} & \mathbf{24}.\mathbf{1}^{*} & 0.21 & \multicolumn{1}{c}{$\underline{83.4}^{*}$} & \multicolumn{1}{c}{$\underline{23.6}^{*}$} & 0.27 & 69.9 & 35.7 & 0 & 70.5 & 35.4 & 0 & 59.2 & 41.8 & 3.15 &  &  &  \\
 & Pre$\leftrightarrow$PV & \mathbf{85}.\mathbf{6}^{*} & \mathbf{22}.\mathbf{3}^{*} & 0.28 & 85.4^{*} & 22.9^{*} & 0.31 & \multicolumn{1}{c}{$\underline{87.2}^{*}$} & \multicolumn{1}{c}{$\underline{21.4}^{*}$} & 0.35 & 73.8 & 34.2 & 0 & 74.6 & 33.6 & 0 & 65.0 & 41.5 & 2.02 &  &  &  \\
 & IP$\leftrightarrow$OP & \mathbf{74}.\mathbf{0} & 29.3^{*} & 0.14 & 73.5 & \mathbf{29}.\mathbf{0}^{*} & 0.13 & \multicolumn{1}{c}{$\underline{78.9}^{*}$} & \multicolumn{1}{c}{$\underline{26.7}^{*}$} & 0.14 & 68.6 & 36.6 & 0 & 67.7 & 37.0 & 0 & 56.2 & 50.1 & 2.59 &  &  &  \\
 & IP$\leftrightarrow$PV & \mathbf{74}.\mathbf{3} & \mathbf{28}.\mathbf{9}^{*} & 0.18 & 72.5 & 29.9^{*} & 0.18 & \multicolumn{1}{c}{$\underline{81.6}^{*}$} & \multicolumn{1}{c}{$\underline{25.1}^{*}$} & 0.19 & 70.2 & 37.3 & 0 & 70.6 & 36.9 & 0 & 58.8 & 45.8 & 4.53 &  &  &  \\
 & OP$\leftrightarrow$PV & \mathbf{82}.\mathbf{7}^{*} & \mathbf{24}.\mathbf{0}^{*} & 0.21 & 82.6^{*} & 24.1^{*} & 0.22 & \multicolumn{1}{c}{$\underline{85.1}^{*}$} & \multicolumn{1}{c}{$\underline{22.8}^{*}$} & 0.22 & 72.0 & 36.3 & 0 & 71.7 & 36.8 & 0 & 63.1 & 37.0 & 2.32 &  &  &  \\
\datasetseparator
\Block[l]{3-1}{IXI} & PD$\leftrightarrow$T1w & \mathbf{80}.\mathbf{3}^{*} & \mathbf{2}.\mathbf{3} & 0.01 & 77.7 & 2.5 & $<$0.01 & \multicolumn{1}{c}{$\underline{84.3}^{*}$} & \multicolumn{1}{c}{$\underline{2.0}^{*}$} & 0.01 & 78.7 & 2.4 & 0 & 78.9 & 2.4 & 0 & 60.4 & 4.3 & $<$0.01 & 78.5 & 2.4 & 0 \\
 & PD$\leftrightarrow$T2w & \mathbf{79}.\mathbf{7} & \mathbf{2}.\mathbf{4} & $<$0.01 & 76.6 & 2.7 & $<$0.01 & \multicolumn{1}{c}{$\underline{83.9}^{*}$} & \multicolumn{1}{c}{$\underline{2.1}^{*}$} & $<$0.01 & 79.1 & 2.5 & 0 & 79.3 & 2.4 & 0 & 70.9 & 3.4 & 0.04 & 79.3 & 2.5 & 0 \\
 & T1w$\leftrightarrow$T2w & \mathbf{83}.\mathbf{9}^{*} & \mathbf{2}.\mathbf{0}^{*} & 0.01 & 81.3^{*} & 2.4 & $<$0.01 & \multicolumn{1}{c}{$\underline{85.3}^{*}$} & \multicolumn{1}{c}{$\underline{1.9}^{*}$} & 0.01 & 78.0 & 2.4 & 0 & 78.0 & 2.4 & 0 & 76.9 & 2.6 & $<$0.01 & 78.0 & 2.4 & 0 \\
\midrule
\multicolumn{2}{l}{Mean} & 79.1 & 20.3 & 0.61 & \mathbf{79}.\mathbf{7} & \mathbf{19}.\mathbf{7} & 0.56 & \multicolumn{1}{c}{$\underline{85.0}$} & \multicolumn{1}{c}{$\underline{17.5}$} & 0.49 & 66.3 & 27.9 & 0 & 66.1 & 27.2 & 0 & 62.9 & 30.5 & 2.29 & \multicolumn{1}{c}{---} & \multicolumn{1}{c}{---} & \multicolumn{1}{c}{---} \\
\bottomrule
\end{NiceTabular}
\end{adjustbox}
\end{table*}

The monomodal results show that uniAtlas can build high-quality atlases for each modality. However, multimodal atlas building also requires the atlases of different modalities to be aligned. In this subsection, we ask whether uniAtlas can jointly build aligned atlases that give higher atlas-as-a-bridge scores than approaches that build each modality's atlas separately. Cross-modality transfer tests this alignment by mapping the segmentation of an image to an image of another modality through the atlases of both modalities. uniAtlas builds these atlases jointly in a shared coordinate system, so the two registrations compose directly as in Eq.~\eqref{eq:bridge}. The comparison methods build the atlas of each modality separately, so their transfer needs an additional atlas-to-atlas registration between the atlases of the two modalities as in Eq.~\eqref{eq:bridge3}. We evaluate the 12 modality pairs of the five multimodal datasets with the cross-modality protocol of Sec.~\ref{sec:protocol}, and Table~\ref{tab:cross_permod} reports Dice, HD, and folding results averaged over both directions.

The default uniAtlas achieves a mean cross-modality Dice of $79.1\%$, against $66.3\%$ for ANTs and $62.9\%$ for Aladdin. It outperforms every comparison method, including ANTs\textsubscript{Seg}, on all 12 pairs, and the improvement is significant on 7 of them. The largest gains are on Kidney and Spleen MR-CT, where uniAtlas improves Dice by $22.9$ and $18.9$ points over the strongest image-only comparison method. It also achieves a lower HD than every image-only comparison method on all 12 pairs, with a mean of $20.3$~mm against $27.9$~mm for ANTs and $30.5$~mm for Aladdin. Appendix~\ref{app:inference_registration} shows that even without test-time instance optimization, uniAtlas outperforms ANTs and Aladdin on average with a mean Dice of $77.8\%$.

Across modalities, instance optimization during atlas building gives mixed results. uniAtlas\textsubscript{IO} raises Dice over uniAtlas by $1.6$ to $3.4$ points on the three MR-CT datasets, lowers it by $2.6$ to $3.1$ points on IXI, and changes it by at most $1.8$ points on Duke Liver, reaching a mean Dice of $79.7\%$. In contrast, segmentation guidance helps on every pair. It raises Dice over uniAtlas\textsubscript{IO} on all 12 pairs by $0.7$ to $11.2$ points, with the largest gain on Liver MR-CT. uniAtlas\textsubscript{IO,Seg} achieves higher Dice than every comparison method, including ANTs\textsubscript{Seg}, on all 12 pairs and reaches a mean Dice of $85.0\%$. All three uniAtlas variants fold at most $1.23\%$ of voxels (Spleen MR-CT), compared to $0\%$ for ANTs and up to $5.65\%$ for Aladdin.

\begin{figure*}[pos=ht]
    \centering
    \includegraphics[width=\linewidth]{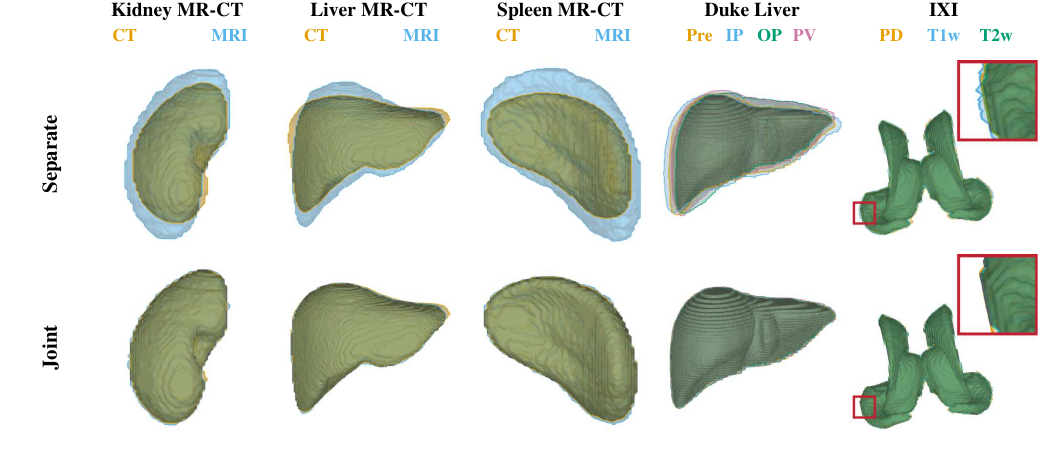}
    \caption{3D atlas segmentations of separately and jointly built uniAtlas\textsubscript{IO,Seg} atlases, without any atlas-to-atlas registration. Colored surfaces show the atlas segmentation of each modality. Views and scales are fixed within each dataset. For IXI, we show the bilateral thalami, caudate nuclei, and hippocampi, and insets enlarge the same region of the left hippocampus. The separately built atlases place the organs at different positions in each modality. With joint building, the surfaces of corresponding structures across modalities almost coincide in these views. On IXI, the separately built atlases already largely agree because the images are aligned to MNI space before atlas building.}
    \label{fig:joint_vs_separate}
    \vspace{-5mm}
\end{figure*}

The differences in atlas alignment are also visible. Figure~\ref{fig:joint_vs_separate} shows that the uniAtlas\textsubscript{IO,Seg} atlases of different modalities are almost fully aligned, while Figure~\ref{fig:joint_vs_separate_all} in Appendix~\ref{app:agreement} shows that atlases built without segmentation guidance remain partly misaligned on Liver MR-CT and Duke Liver. Image-only multimodal building depends on how accurately the registration network aligns anatomy across modalities. MultiGradICON alone does not align some structures accurately enough, such as the liver between CT and MRI, so segmentation guidance is needed to align these atlases closely. We expect that more accurate multimodal registration models will reduce the need for segmentation guidance. The comparison methods differ from uniAtlas in both the registration and the separate atlas building. To isolate the effect of joint building, Sec.~\ref{sec:q_joint} compares jointly and separately built uniAtlas atlases.

\subsection{Joint versus Separate Atlas Building}\label{sec:q_joint}
We now evaluate whether jointly building the atlases of all modalities improves on building them separately with uniAtlas itself. The separately built atlases are the monomodal atlases of Sec.~\ref{sec:q_mono}, so their within-modality scores are the same. Joint building places the atlases of all modalities in a shared coordinate system, so the atlas-to-atlas registration becomes the identity, which should help cross-modality transfer. We compare it with two separate approaches. Both register each test image to the atlas of its own modality. The two-step approach composes these two registrations directly as in Eq.~\eqref{eq:bridge}, which treats the atlas-to-atlas registration as the identity even though the separately built atlases are not aligned. The three-step approach adds an atlas-to-atlas registration between the two atlases as in Eq.~\eqref{eq:bridge3}.

We first evaluate joint building with uniAtlas\textsubscript{IO,Seg}, since segmentation guidance gives the most accurate cross-modality registration and so the best conditions for joint building. Table~\ref{tab:permod_vs_joint_seg} shows that joint building achieves higher Dice than both separate approaches on all 12 pairs, significantly on 9 of them. It raises the mean Dice to $85.0\%$, from $79.2\%$ for the two-step and $81.1\%$ for the three-step approach. The largest gains over the better separate approach are $11.6$ Dice points on IXI PD$\leftrightarrow$T2w, $8.5$ on IXI PD$\leftrightarrow$T1w, and $6.5$ on Duke Liver Pre$\leftrightarrow$IP. We also measure the alignment of the atlases directly with the atlas segmentations produced during building, which should overlap without any atlas-to-atlas registration if the atlases are aligned. Appendix~\ref{app:agreement} shows that the segmentations of the jointly built atlases reach $95.1\%$ to $98.3\%$ Dice across modalities, against $73.9\%$ to $91.5\%$ for the separately built atlases, and Figure~\ref{fig:joint_vs_separate} shows these segmentations in 3D.

\begin{table}[pos=htbp]
\centering
\caption{Cross-modality transfer with uniAtlas\textsubscript{IO,Seg}, using 50 test-time IO steps. Dice is in percent and HD in mm. $\Delta_2$ and $\Delta_3$ are joint minus separate two-step and three-step Dice, respectively, in percentage points. $^{*}$ marks a significant difference for the corresponding comparison (patient-paired $t$-tests with Holm correction, $p<0.05$). Mean weights datasets equally. Joint building achieves higher Dice than both separate approaches.}
\label{tab:permod_vs_joint_seg}
\fontsize{8}{9.5}\selectfont
\setlength{\tabcolsep}{1pt}
\renewcommand{\arraystretch}{1.15}
\begin{adjustbox}{max width=\linewidth}
\begin{NiceTabular*}{\linewidth}{@{\extracolsep{\fill}}l@{\hspace{2pt}}l@{\hspace{3pt}}D{.}{.}{2.1}@{\hspace{1pt}}D{.}{.}{2.1}@{\hspace{3pt}}D{.}{.}{2.1}@{\hspace{1pt}}D{.}{.}{2.1}@{\hspace{3pt}}D{.}{.}{2.1}@{\hspace{1pt}}D{.}{.}{2.1}@{\hspace{3pt}}D{.}{.}{3.2}@{\hspace{3pt}}D{.}{.}{3.2}@{}}
\CodeBefore
\rowcolor{tableHeader}{1,2}
\rowcolor{black!3}{4,6,7,8,9,10,11}
\Body
\toprule
\Block{2-1}{Dataset} & \Block{2-1}{Pair} & \multicolumn{2}{c}{\makecell{Separate\\(two-step)}} & \multicolumn{2}{c}{\makecell{Separate\\(three-step)}} & \multicolumn{2}{c}{\makecell{Joint\\(two-step)}} & \Block{2-1}{$\Delta_2$} & \Block{2-1}{$\Delta_3$} \\
\cmidrule(lr){3-4}\cmidrule(lr){5-6}\cmidrule(lr){7-8}
 & & \multicolumn{1}{c}{Dice} & \multicolumn{1}{c}{HD} & \multicolumn{1}{c}{Dice} & \multicolumn{1}{c}{HD} & \multicolumn{1}{c}{Dice} & \multicolumn{1}{c}{HD} & & \\
\midrule
\Block[l]{1-1}{Kidney\\MR-CT} & CT$\leftrightarrow$MRI & 83.2 & 13.9 & 85.8 & 12.7 & 86.2 & 12.6 & +\phantom{0}3.0 & +\phantom{0}0.4 \\
\datasetseparator
\Block[l]{1-1}{Liver\\MR-CT} & CT$\leftrightarrow$MRI & 77.0 & 33.1 & 80.9 & 30.4 & 86.7 & 28.4 & +\phantom{0}9.7^{*} & +\phantom{0}5.8^{*} \\
\datasetseparator
\Block[l]{1-1}{Spleen\\MR-CT} & CT$\leftrightarrow$MRI & 82.4 & 18.0 & 82.8 & 21.5 & 84.8 & 20.2 & +\phantom{0}2.4 & +\phantom{0}2.0^{*} \\
\datasetseparator
\Block[l]{6-1}{Duke\\Liver} & Pre$\leftrightarrow$IP & 70.3 & 31.8 & 73.8 & 31.3 & 80.3 & 25.3 & +10.0^{*} & +\phantom{0}6.5^{*} \\
 & Pre$\leftrightarrow$OP & 82.1 & 25.1 & 82.3 & 24.5 & 83.4 & 23.6 & +\phantom{0}1.3 & +\phantom{0}1.1 \\
 & Pre$\leftrightarrow$PV & 85.5 & 24.4 & 86.0 & 22.7 & 87.2 & 21.4 & +\phantom{0}1.7^{*} & +\phantom{0}1.2^{*} \\
 & IP$\leftrightarrow$OP & 72.8 & 29.1 & 76.5 & 28.7 & 78.9 & 26.7 & +\phantom{0}6.1^{*} & +\phantom{0}2.4^{*} \\
 & IP$\leftrightarrow$PV & 69.8 & 32.6 & 79.8 & 27.6 & 81.6 & 25.1 & +11.8^{*} & +\phantom{0}1.8^{*} \\
 & OP$\leftrightarrow$PV & 81.4 & 26.9 & 82.4 & 27.2 & 85.1 & 22.8 & +\phantom{0}3.7^{*} & +\phantom{0}2.7^{*} \\
\datasetseparator
\Block[l]{3-1}{IXI} & PD$\leftrightarrow$T1w & 75.8 & 2.8 & 75.5 & 2.8 & 84.3 & 2.0 & +\phantom{0}8.5^{*} & +\phantom{0}8.8^{*} \\
 & PD$\leftrightarrow$T2w & 72.3 & 3.1 & 70.9 & 3.2 & 83.9 & 2.1 & +11.6^{*} & +13.0^{*} \\
 & T1w$\leftrightarrow$T2w & 81.5 & 2.3 & 81.3 & 2.3 & 85.3 & 1.9 & +\phantom{0}3.8^{*} & +\phantom{0}4.0^{*} \\
\midrule
\multicolumn{2}{l}{Mean} & 79.2 & 19.2 & 81.1 & 18.9 & 85.0 & 17.5 & +\phantom{0}5.8 & +\phantom{0}3.9 \\
\bottomrule
\end{NiceTabular*}
\end{adjustbox}
\end{table}

We next check whether the jointly built atlases remain accurate for within-modality transfer. Table~\ref{tab:within_joint_separate} in Appendix~\ref{app:joint_separate_default} shows that joint building keeps the mean within-modality Dice of uniAtlas\textsubscript{IO,Seg} at $86.1\%$ and does not lower Dice significantly on any of the 13 modalities and sequences of the five multimodal datasets. The largest drop is $0.9$ points on Liver CT. Hence, one set of jointly built atlases serves both within-modality and cross-modality transfer.

Appendix~\ref{app:joint_separate_default} repeats this comparison without segmentation guidance. For the default uniAtlas, joint building raises the mean cross-modality Dice over the two-step approach from $78.6\%$ to $79.1\%$ but falls behind the three-step approach at $79.8\%$. The three-step approach leads on the three MR-CT datasets and on Duke Liver IP$\leftrightarrow$PV, most on Liver MR-CT by $6.4$ points. This agrees with the partial misalignment of the image-only Liver MR-CT and Duke Liver atlases in Sec.~\ref{sec:q_multi}.
\section{Limitations}\label{sec:limitations}

Our study has several limitations. Some datasets contain only six to ten test images per modality, so their results are based on small test sets. We also simulate unpaired multimodal data from the two multi-sequence MRI datasets, Duke Liver and IXI, by assigning each patient to a single sequence. In practice, one would use the co-aligned sequences of each patient directly. These sequences differ only in MR contrast and are likely easier to align than different modalities such as CT and MRI. Moreover, not all reference segmentations are manual annotations. The IXI segmentations come from SynthSeg, whose accuracy can differ across sequences and introduce inconsistencies into the evaluation. The abdominal and lung datasets provide only segmentations of the whole organ. Therefore, Dice and HD measure how well the organ boundaries align but not how well the structures inside the organ align. In addition, the test-time registration affects the evaluation because the atlas-as-a-bridge scores reflect both the atlas and the registration, which we examine with common test-time registrations in Appendix~\ref{app:controlled_ants}.

Image-only joint atlas building depends on the accuracy of the cross-modality registration of MultiGradICON. Without segmentation guidance, the jointly built atlases remain partly misaligned on some datasets, such as Liver MR-CT and Duke Liver. However, segmentation guidance yields closely aligned multimodal atlases, which shows that the approach works when registration is accurate. Since uniAtlas treats registration as a black box, a stronger multimodal registration model could replace MultiGradICON and directly improve image-only joint atlas building. A model trained for monomodal registration such as uniGradICON~\citep{tian2024unigradicon,TIAN2026104410} could also replace MultiGradICON when all images share one modality. Lastly, MultiGradICON supports only single-channel inputs. Thus, uniAtlas cannot build atlases from paired multi-sequence scans as ANTs multivariate atlas building does. A simple extension would be to predict a velocity field for each channel and average the resulting fields.
\section{Conclusion}

We introduced uniAtlas, a training-free approach that uses a registration foundation model to build monomodal atlases and jointly build aligned multimodal atlases from unpaired images across diverse anatomies and imaging protocols. Without dataset-specific training or hyperparameter tuning, the default image-only uniAtlas outperforms conventional and learning-based atlas building methods on most monomodal evaluations and all cross-modality pairs. Since uniAtlas is agnostic to the underlying registration backbone, stronger future registration models can replace MultiGradICON and directly improve joint atlas building without changing uniAtlas.

\section*{Declaration of generative AI usage.}
During the preparation of this work the authors used ChatGPT/Claude in order to improve the writing and check the proofs. After using these tools, the authors reviewed and edited the content as needed and take full responsibility for the content of the published article.

\section*{Declaration of competing interest}
The authors declare that they have no competing financial interests or personal relationships that would influence the work reported in this paper.

\section*{Acknowledgments}
This research was, in part, funded by the National Institutes of Health (NIH) under other transactions 1OT2OD038045 and NIAMS 1R01AR082684. The views and conclusions contained in this document are those of the authors and should not be interpreted as representing official policies, either expressed or implied, of the NIH. This research was also supported through GPUs of the NVIDIA Academic Grant Program.

\printcredits

\bibliographystyle{cas-model2-names}

\renewcommand{\bibfont}{\fontsize{8pt}{9.7pt}\selectfont}
\bibliography{main}

\clearpage

\appendix
\InPlaceFloats
\section{Converting Registrations to Stationary Velocity Fields}
\label{app:svf}

This appendix describes how we obtain the stationary velocity fields that the registration operator $\Psi$ returns. uniAtlas combines registrations in two places. In the registration step, it averages the velocity fields of each image to all atlases, and in the centering step, it subtracts their mean across images. Both steps require registrations that we can add and scale. Transformation maps do not allow this, since the average of two diffeomorphisms is in general not a diffeomorphism. Stationary velocity fields (SVFs) do, since they form a vector space. For this reason, the registration operator $\Psi$ in Eq.~\eqref{eq:psi} must return an SVF. However, many registration models, such as MultiGradICON, predict displacement fields. Networks built for SVFs predict the velocity directly and integrate it by scaling and squaring during training. Using only such networks would restrict uniAtlas to models trained this way. Instead, we convert the predicted transformations into an SVF after registration. This conversion only needs the forward and backward transformations of an image pair. Any registration model that provides them can be used without retraining. Below, we describe how we perform this conversion for MultiGradICON.

Given a moving image $I_A$ and a fixed image $I_B$, MultiGradICON predicts a displacement field $u_{AB}=\mathcal{R}_\theta(I_A,I_B)$ corresponding to the transformation map $\phi_{AB}=\mathrm{Id}+u_{AB}$, where $\mathrm{Id}$ denotes the identity map and $I_A\circ\phi_{AB}$ warps $I_A$ into the coordinate frame of $I_B$. Swapping the inputs yields the reverse displacement $u_{BA}=\mathcal{R}_\theta(I_B,I_A)$ and transformation $\phi_{BA}=\mathrm{Id}+u_{BA}$. During training, MultiGradICON minimizes
\begin{equation}
\begin{aligned}
\mathcal{L}(\theta)={}&\mathcal{L}_{\mathrm{sim}}(I_A\circ\phi_{AB},I_B)+\mathcal{L}_{\mathrm{sim}}(I_B\circ\phi_{BA},I_A)\\
&+\lambda_{\mathrm{reg}}\,\bigl\|\nabla(\phi_{AB}\circ\phi_{BA})-\mathrm{I}\bigr\|_{F}^2\,,
\end{aligned}
\label{eq:gradicon_loss}
\end{equation}
where $\mathcal{L}_{\mathrm{sim}}$ measures image similarity in each direction, and the gradient inverse-consistency regularizer~\citep{tian2023gradicon}, weighted by $\lambda_{\mathrm{reg}}>0$, encourages the Jacobian of the composition $\phi_{AB}\circ\phi_{BA}$ to match the identity matrix $\mathrm{I}$. Since the loss only encourages inverse consistency, the predicted transformations are not guaranteed to be inverse-consistent at test time. When IO is used, the pair-specific parameters $\vartheta$ from Eq.~\eqref{eq:io} replace $\theta$ in these predictions.

Recovering a velocity field from a transformation map requires inverting the exponential map, which has no closed-form solution. Hence, we jointly fit a single stationary velocity field $v$ to both transformations such that $\exp(v)\approx\phi_{AB}$ and $\exp(-v)\approx\phi_{BA}$,
\begin{equation}
\min_{v}\; \left\|\exp(v)-\phi_{AB}\right\|_2^2 + \left\|\exp(-v)-\phi_{BA}\right\|_2^2\,.
\label{eq:svf_fit}
\end{equation}
Since $\exp(v)$ and $\exp(-v)$ are inverses of each other, the fitted transformations are inverse-consistent, and we set $\Psi(I_A,I_B)=v$.

We compute $\exp(v)$ by scaling and squaring with $7$ steps~\citep{arsigny2006log}. Following the first-order approximations $\exp(v)\approx\mathrm{Id}+v$ and $\exp(-v)\approx\mathrm{Id}-v$, we initialize the optimization at $v_0=(u_{AB}-u_{BA})/2$ and minimize Eq.~\eqref{eq:svf_fit} with at most $50$ Adam steps and a learning rate of $0.5$, stopping early once the mean squared reconstruction error falls below $10^{-4}$~mm$^2$. We selected the number of Adam steps and the learning rate with a hyperparameter sweep, and we use the same settings for all datasets.

\section{Derivation of the Closed-Form Updates}\label{app:projection}

In this appendix, we derive the closed-form updates in Eqs.~\eqref{eq:mono_closed} and~\eqref{eq:multi_closed}. Each iteration of uniAtlas solves two least-squares problems, one for the centered velocities and one for the atlas. We first show that these two problems can be solved one after the other, then solve them for monomodal atlas building, and finally extend the solution to multiple modalities. We treat images and velocity fields as vectors of voxel values, so the squared norm $\|\cdot\|_2^2$ and the inner product $\langle\cdot,\cdot\rangle$ in the derivation sum over all voxels, and over all vector components for velocity fields. We start from the monomodal problem of Eq.~\eqref{eq:mono},
\begin{equation}
\hspace*{-1em}\begin{alignedat}[b]{2}
A_t = \argmin_{A}\;
& \sum_{i\in\mathcal{N}}\|I_i \circ \phi_i-A\|_2^2 && \eqlab{dissimilarity}\\
\text{where}\;
& \tilde v_i = \Psi(I_i,A_{t-1}) && \eqlab{registration}\\
& \{v_i\} = \argmin_{\{u_i\}}\, \sum_{i\in\mathcal{N}}\|u_i-\tilde v_i\|_2^2 && \\
& \phantom{\{v_i\} = {}}\text{s.t.}\; \sum_{i\in\mathcal{N}}u_i=0 && \eqlab{centrality}\\
& \phi_i = \exp(v_i)\,. &&
\end{alignedat}
\label{eq:app_mono_problem}
\end{equation}

\noindent\textbf{Decoupling the subproblems.} 
The centrality problem uses only the predicted velocities $\tilde v_i=\Psi(I_i,A_{t-1})$. These are computed against the previous atlas $A_{t-1}$ and do not depend on the new atlas $A$. Hence, we can solve the two problems one after the other. We first find the centered velocities $v_i$ and the transformations $\phi_i=\exp(v_i)$. We then find the atlas $A_t$ with $\phi_i$ held fixed. The multimodal problem in Eq.~\eqref{eq:multi-objective} splits in the same way.

Both problems minimize a sum of squared distances. In the centrality problem, these are the distances between the unknown velocities $u_i$ and the predicted velocities $\tilde v_i$. In the atlas update, they are the distances between the unknown atlas $A$ and the warped images $I_i\circ\phi_i$. The multimodal centrality problem additionally weights these distances. Such objectives are strictly convex, and the constraint is linear, so each problem has a unique minimizer. For the atlas update, we find it by setting the gradient to zero. For the constrained centrality problem, we use the Karush--Kuhn--Tucker (KKT) conditions.
\subsection{Monomodal Atlas Building}\label{app:closed_mono}

\noindent\textbf{Centrality.} 
To find the centered velocity fields, we solve the constrained quadratic program
\begin{equation}
\min_{\{u_i\}}\ \sum_{i\in\mathcal{N}}\|u_i-\tilde v_i\|_2^2\quad\text{s.t.}\quad\sum_{i\in\mathcal{N}}u_i=0\,.
\label{eq:app_mono_proj}
\end{equation}
Since the constraint is an equation between velocity fields, we enforce it with a Lagrange multiplier $\lambda\in V$ that is itself a velocity field. For an equality constraint, the KKT conditions require the gradient of the Lagrangian to vanish (stationarity) and the constraint to hold (feasibility). The Lagrangian adds the constraint, weighted by $\lambda$, to the objective,
\begin{equation}
\mathcal{L}(\{u_i\},\lambda)=\sum_{i\in\mathcal{N}}\|u_i-\tilde v_i\|_2^2+\Bigl\langle\lambda,\sum_{i\in\mathcal{N}}u_i\Bigr\rangle\,.
\label{eq:app_mono_lagrangian}
\end{equation}
The stationarity condition gives
\begin{equation}
\nabla_{u_i}\mathcal{L}=2(u_i-\tilde v_i)+\lambda = 0 \quad\Longrightarrow\quad u_i=\tilde v_i-\tfrac12\lambda\,,
\label{eq:app_mono_stationarity}
\end{equation}
so the same term $\tfrac12\lambda$ is subtracted from every velocity field. Substituting Eq.~\eqref{eq:app_mono_stationarity} into the feasibility condition determines the multiplier,
\begin{equation}
\sum_{i\in\mathcal{N}}\bigl(\tilde v_i-\tfrac12\lambda\bigr)=0
\quad\Longrightarrow\quad
\tfrac12\lambda=\frac{1}{N}\sum_{j\in\mathcal{N}}\tilde v_j\,.
\label{eq:app_mono_feasibility}
\end{equation}
Plugging Eq.~\eqref{eq:app_mono_feasibility} back into Eq.~\eqref{eq:app_mono_stationarity} gives the centered velocities
\begin{equation}
v_i=\tilde v_i-\frac{1}{N}\sum_{j\in\mathcal{N}}\tilde v_j\,.
\label{eq:app_mono_v}
\end{equation}

\noindent\textbf{Atlas update.} 
With the transformations $\phi_i=\exp(v_i)$ fixed, the outer objective reduces to an unconstrained least-squares problem in $A$,
\begin{equation}
E(A)=\sum_{i\in\mathcal{N}}\|I_i\circ\phi_i-A\|_2^2\,.
\label{eq:app_mono_E}
\end{equation}
Setting its gradient to zero,
\begin{equation}
\nabla_A E = -2\sum_{i\in\mathcal{N}}(I_i\circ\phi_i-A) = 0\,,
\label{eq:app_mono_gradA}
\end{equation}
yields the unique minimizer
\begin{equation}
A_t=\frac{1}{N}\sum_{i\in\mathcal{N}}I_i\circ\phi_i\,,
\label{eq:app_mono_A}
\end{equation}
which is the voxelwise mean of the warped images.

\subsection{Multimodal Atlas Building}\label{app:closed_multi}

Recall the multimodal optimization problem from Eq.~\eqref{eq:multi-objective},
\begin{equation}
\hspace*{-1em}\mathrlap{\begin{alignedat}[b]{2}
\{A^m_t\} = \argmin_{\{A^m\}}\;
& \sum_{m\in\M}\sum_{i\in\mathcal{N}_m}\|I_i \circ \phi_i-A^m\|_2^2 && \eqlab{dissimilarity}\\
\text{where}\;
& \tilde v_i = \frac{1}{|\M|}\sum_{k\in\M}\Psi(I_i,A^k_{t-1}) && \eqlab{registration}\\
& \mathrlap{\{v_i\} = \argmin_{\{u_i\}}\, \sum_{m\in\M}\tfrac{1}{|\mathcal{N}_m|}\sum_{i\in\mathcal{N}_m}\|u_i-\tilde v_i\|_2^2} && \\
& \quad\text{s.t.}\; \sum_{m\in\M}\tfrac{1}{|\mathcal{N}_m|}\sum_{i\in\mathcal{N}_m}u_i=0 && \eqlab{centrality}\\
& \phi_i = \exp(v_i)\,. &&
\end{alignedat}}
\label{eq:app_multi_problem}
\end{equation}
It has the same structure as Eq.~\eqref{eq:app_mono_problem}, except that the centrality problem weights each image by $1/|\mathcal{N}_m|$ and the atlas update separates by modality. The atlas-averaged velocities $\tilde v_i$ use only the previous atlases, so the two parts decouple as before.

\noindent\textbf{Centrality.} 
We first solve the weighted centrality problem
\begin{equation}
\begin{aligned}
&\min_{\{u_i\}}\ \sum_{m\in\M}\frac{1}{|\mathcal{N}_m|}\sum_{i\in\mathcal{N}_m}\|u_i-\tilde v_i\|_2^2\\
&\ \text{s.t.}\quad\sum_{m\in\M}\frac{1}{|\mathcal{N}_m|}\sum_{i\in\mathcal{N}_m}u_i=0\,.
\end{aligned}
\label{eq:app_multi_proj}
\end{equation}
As before, we introduce a Lagrange multiplier $\lambda\in V$ for the constraint and form the Lagrangian
\begin{equation}
\begin{aligned}
\mathcal{L}(\{u_i\},\lambda)={}&\sum_{m\in\M}\frac{1}{|\mathcal{N}_m|}\sum_{i\in\mathcal{N}_m}\|u_i-\tilde v_i\|_2^2\\
&+\Bigl\langle\lambda,\sum_{m\in\M}\frac{1}{|\mathcal{N}_m|}\sum_{i\in\mathcal{N}_m}u_i\Bigr\rangle\,.
\end{aligned}
\label{eq:app_multi_lagrangian}
\end{equation}
The stationarity condition gives
\begin{equation}
\nabla_{u_i}\mathcal{L}=\tfrac{1}{|\mathcal{N}_{m_i}|}\bigl(2(u_i-\tilde v_i)+\lambda\bigr) = 0
\;\Longrightarrow\; u_i=\tilde v_i-\tfrac12\lambda\,.
\label{eq:app_multi_stationarity}
\end{equation}
The weight cancels, so as in the monomodal case, the same term $\tfrac12\lambda$ is subtracted from every velocity field. Substituting Eq.~\eqref{eq:app_multi_stationarity} into the feasibility condition and using $\sum_{i\in\mathcal{N}_m}1/|\mathcal{N}_m|=1$ for each modality yields
\begin{equation}
\begin{aligned}
&\sum_{m\in\M}\frac{1}{|\mathcal{N}_m|}\sum_{i\in\mathcal{N}_m}\bigl(\tilde v_i-\tfrac12\lambda\bigr)=0\\
&\quad\Longrightarrow\quad
\tfrac12\lambda=\frac{1}{|\M|}\sum_{k\in\M}\frac{1}{|\mathcal{N}_k|}\sum_{j\in\mathcal{N}_k}\tilde v_j\,,
\end{aligned}
\label{eq:app_multi_feasibility}
\end{equation}
which results in the centering update of Eq.~\eqref{eq:multi_closed},
\begin{equation}
v_i=\tilde v_i-\frac{1}{|\M|}\sum_{k\in\M}\frac{1}{|\mathcal{N}_k|}\sum_{j\in\mathcal{N}_k}\tilde v_j\,.
\label{eq:app_multi_v}
\end{equation}
This shared correction relies on using the same weights $1/|\mathcal{N}_m|$ in both the objective and the constraint. If the objective in Eq.~\eqref{eq:app_multi_proj} were unweighted while the constraint kept the weights, the stationarity condition would yield $u_i=\tilde v_i-\lambda/(2|\mathcal{N}_{m_i}|)$, and the correction would then depend on the modality of each image, rather than being shared across all velocity fields.

\noindent\textbf{Atlas update.} 
With $\phi_i$ fixed, the outer objective decomposes into independent sums for each modality $m \in \M$,
\begin{equation}
E(\{A^m\})=\sum_{m\in\M}\sum_{i\in\mathcal{N}_m}\|I_i\circ\phi_i-A^m\|_2^2\,.
\label{eq:app_multi_E}
\end{equation}
Because each atlas $A^m$ only appears in the term for modality $m$, we can optimize each $A^m$ separately. Setting the gradient to zero,
\begin{equation}
\nabla_{A^m}E=-2\sum_{i\in\mathcal{N}_m}(I_i\circ\phi_i-A^m)=0\,,
\label{eq:app_multi_gradA}
\end{equation}
gives the voxelwise mean of the warped images of each modality
\begin{equation}
A^m_t=\frac{1}{|\mathcal{N}_m|}\sum_{i\in\mathcal{N}_m}I_i\circ\phi_i\,.
\label{eq:app_multi_A}
\end{equation}
When $|\M|=1$, we have $\mathcal{N}_m=\mathcal{N}$ and $\tilde v_i=\Psi(I_i,A_{t-1})$, so Eqs.~\eqref{eq:app_multi_v} and~\eqref{eq:app_multi_A} reduce to Eqs.~\eqref{eq:app_mono_v} and~\eqref{eq:app_mono_A}.
\section{Implementation Details}\label{app:implementation}

This appendix describes the dataset preprocessing, the implementation choices of uniAtlas, and the configurations of the comparison methods.

\subsection{Data Preprocessing and Initialization}\label{app:initialization}

We first reorient all images and segmentations to RAS orientation and keep their original intensities (Hounsfield units for CT and the dataset-supplied scale for MRI). All datasets except IXI cover a wide field of view around the target anatomy. For these datasets, we define an organ-focused region of interest (ROI) as the bounding box of the target segmentation. For example, the target is the right kidney for Kidney MR-CT and all segmented structures for SKI10. The ROI keeps the surrounding tissue inside the box. We use the segmentations only to create these organ-focused datasets, and a dataset that already covers only the target anatomy does not need this step. All methods and variants use the same preprocessed data. IXI skips this step because its images are already aligned to MNI space on a common $1$~mm grid, which we use as its atlas grid.

Atlas building requires all training images of a dataset, across modalities, to share one voxel grid. For all datasets except IXI, we translate each training image and its segmentation together so that the center of the ROI bounding box lies at the origin. This removes differences in organ position but keeps the size and shape of each organ. We then resample all training images onto one shared grid per dataset, using linear interpolation for the images and nearest-neighbor interpolation for the segmentations. We set the grid spacing to the median training spacing along each axis, so only datasets with varying spacing, such as Duke Liver and Pancreas CT, change the spacing of their images. Table~\ref{tab:preprocessing_grids} lists the resulting grids. We initialize each atlas as the voxelwise mean of the resampled training images of its modality, without a separate affine alignment. For testing, we do not resample the images and keep their original spacing. For all datasets except IXI, we translate each test image and its segmentation so that the center of its ROI bounding box lies at the origin and crop them to this bounding box expanded by 30~mm on each side. We keep the IXI test images in MNI space. All methods use the same preprocessed training and test images.

\begin{table}[htbp]
\centering
\caption{Atlas building grids shared across modalities within each dataset. Sizes and spacings are listed in $x,y,z$ order.}
\label{tab:preprocessing_grids}
\fontsize{8}{9.5}\selectfont
\setlength{\tabcolsep}{4pt}
\renewcommand{\arraystretch}{1.18}
\begin{NiceTabular*}{\columnwidth}{@{\extracolsep{\fill}}lcc@{}}
\CodeBefore
  \rowcolor{tableHeader}{1}
\Body
\toprule
Dataset & Size (voxels) & Spacing (mm) \\
\midrule
Kidney MR-CT & $80\!\times\!96\!\times\!128$ & $(2,2,2)$ \\
\datasetseparator
Liver MR-CT & $160\!\times\!128\!\times\!160$ & $(2,2,2)$ \\
\datasetseparator
Spleen MR-CT & $80\!\times\!96\!\times\!128$ & $(2,2,2)$ \\
\datasetseparator
Duke Liver & $336\!\times\!368\!\times\!64$ & $(0.8594,0.8594,4)$ \\
\datasetseparator
IXI & $193\!\times\!229\!\times\!193$ & $(1,1,1)$ \\
\datasetseparator
NLST & $240\!\times\!192\!\times\!240$ & $(1.5,1.5,1.5)$ \\
\datasetseparator
SKI10 & $288\!\times\!448\!\times\!128$ & $(0.3906,0.3906,1)$ \\
\datasetseparator
Pancreas CT & $224\!\times\!160\!\times\!144$ & $(0.8594,0.8594,1)$ \\
\bottomrule
\end{NiceTabular*}
\end{table}

\subsection{uniAtlas Implementation}\label{app:uniatlas_parameters}
\noindent\textbf{Network inputs.} Following MultiGradICON~\citep{demir2024multigradicon}, we normalize the network inputs to $[0,1]$ and resize them to $175^3$. For CT, we clip the intensities to $[-1000,1000]$ HU before scaling. For MRI, we clip them between the minimum and the 99th percentile of the non-zero intensities. We apply these steps only to the network inputs and always warp the original images.

\noindent\textbf{Instance optimization.} IO uses the Adam optimizer with a learning rate of $2\times10^{-5}$, squared local normalized cross-correlation (LNCC) with Gaussian scale $\sigma=5$ as $\mathcal{L}_{\mathrm{sim}}$ in Eq.~\eqref{eq:io}, and $\lambda_{\mathrm{reg}}=1.5$. In uniAtlas\textsubscript{IO} and uniAtlas\textsubscript{IO,Seg}, we skip IO in the first iteration because the initial atlas is built from unaligned images and is too blurry for reliable refinement. In each of the remaining five iterations, we perform 50 IO steps per pair. For uniAtlas\textsubscript{IO,Seg}, we set the segmentation guidance weight to $\lambda_{\mathrm{seg}}=10$.

\noindent\textbf{Test time.} Every uniAtlas variant registers the test images to its atlases with MultiGradICON and 50 IO steps with the same IO settings, without segmentation guidance.

\subsection{Comparison Method Configurations}\label{app:baseline_settings}

We run all comparison methods with their public implementations and change only the settings listed below.

\noindent\textbf{ANTs.}
We build atlases with \texttt{antsMultivariate\allowbreak Template\allowbreak Construction2.sh} from ANTs 2.6.0, using four template updates and a shape-update step of $0.25$, with the default registration schedules. Each subject-to-template registration uses rigid and affine stages with Mattes mutual information, followed by SyN with local cross-correlation of radius 4, shrink factors $(6,4,2,1)$, and at most $(100,100,70,20)$ iterations. However, three default settings change the appearance of the atlas substantially, so we change them to make the ANTs atlases visually comparable to those of the other methods, which average the original images without further processing. We average the original images rather than normalized images (\texttt{-a 0}), disable N4 bias-field correction for both CT and MRI (\texttt{-n 0}), and disable the Laplacian sharpening of the template (\texttt{-A 0}). Appendix~\ref{app:sharpening} shows the effect of sharpening for both ANTs and uniAtlas. For ANTs\textsubscript{Seg}, each subject additionally provides one binary map per segmented structure, and SyN estimates a single deformation for the image and all maps. We use cross-correlation with weight $1$ for the image and mean squares with weight $1/C$ for each of the $C$ binary maps.

\begin{figure}[t]
    \centering
    \includegraphics[width=\textwidth]{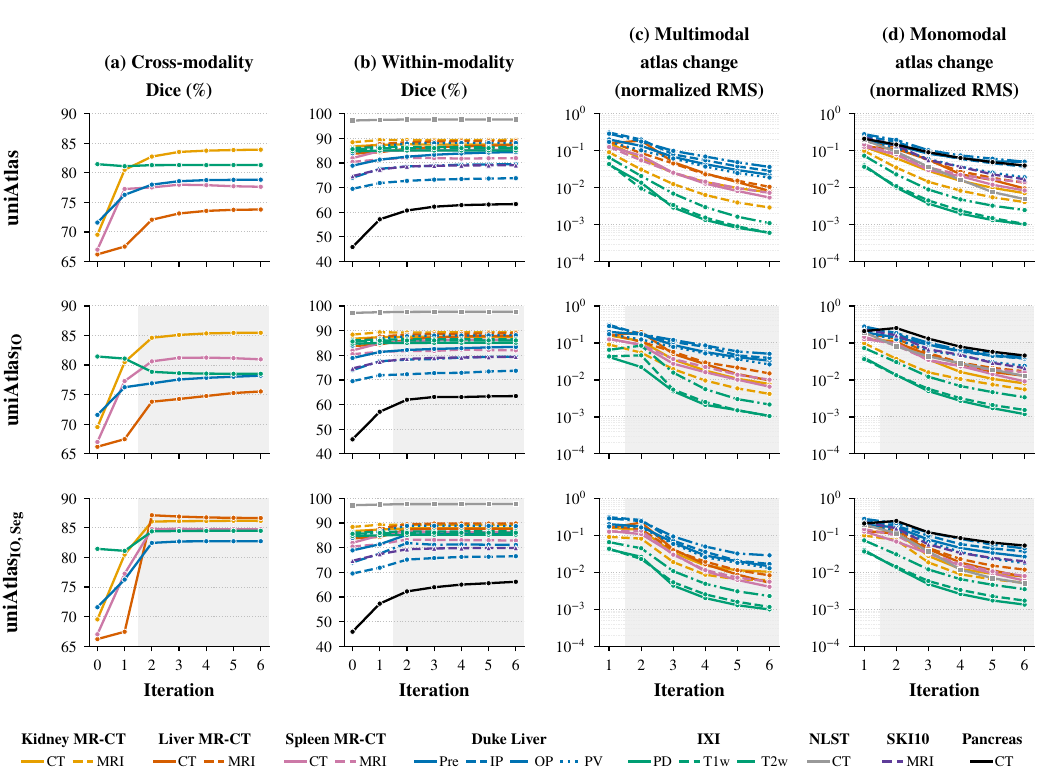}
    \caption{Stability of uniAtlas across six iterations. Rows show uniAtlas, uniAtlas\textsubscript{IO}, and uniAtlas\textsubscript{IO,Seg}. Columns show (a) cross-modality Dice, (b) within-modality Dice, and normalized atlas change (Eq.~\eqref{eq:normalized_rms_change}) for (c) multimodal and (d) monomodal building. All Dice curves use 50 test-time IO steps. For uniAtlas\textsubscript{IO} and uniAtlas\textsubscript{IO,Seg}, gray shading marks construction IO, starting at iteration 2.}
    \label{fig:convergence}
\end{figure}

\noindent\textbf{Aladdin.}
We use the public Aladdin codebase. Its default configuration trains for 500 epochs with Adam, a learning rate of $10^{-4}$, a batch size of 2, an SSD weight of 10, a bending-energy weight of $2\times10^4$, and no pairwise loss. We keep the optimizer, learning rate, batch size, and SSD weight, and add the image-space pairwise loss proposed in the paper. We evaluate three configurations: 1) 500 epochs with a bending-energy weight of $10^3$ and a pairwise weight of 5; 2) 50K updates with the same weights; and 3) 50K updates with a bending-energy weight of $10^4$ and a pairwise weight of 0.2. We report the configuration with the highest test Dice to compare against the best possible Aladdin. At test time, Aladdin registers images with its own network within a modality, and cross-modality transfer combines its image-to-atlas mappings with an ANTs atlas-to-atlas registration.

\noindent\textbf{MultiMorph.}
We run the released pretrained MultiMorph model and code on the MNI-aligned IXI images, which the code pads with zeros to a multiple of 16 voxels. After building, we crop the resulting atlases back to the $193\times229\times193$ grid while keeping their normalized intensities.

\noindent\textbf{ANTs test-time registration.}
Test-time registration with ANTs, which we also use for atlas-to-atlas registration, runs on the original grid of each image. It uses an affine stage with Mattes mutual information, followed by SyN with local cross-correlation of radius 3, shrink factors $(8,4,2,1)$, and at most $(100,100,70,20)$ iterations. For registration between atlases of different modalities, we replace cross-correlation with Mattes mutual information. We repeat each registration with seeds 1, 2, and 3 and average the scores over them.

\noindent\textbf{Common test-time registrations.} Both NiftyReg~\citep{modat2010fast} and ConvexAdam~\citep{siebert2024convexadam,siebert2021fast,heinrich2014non} use affine initialization with \texttt{reg\_aladin}. NiftyReg uses a symmetric SVF model with 10~mm control-point spacing, bending- and linear-energy weights of $0.01$, three pyramid levels, and at most 500 iterations at the final level. Image-to-atlas registration uses LNCC with Gaussian scale 5~mm, and cross-modality atlas bridges use normalized mutual information (NMI) with 64 bins. ConvexAdam uses MIND-SSC with radius 1 and dilation 2, a coarse grid spacing of 6 voxels, a search half-width of 4, a regularization weight of 1.25, inverse consistency in the coarse stage, and 80 Adam updates at a grid spacing of 2 voxels, without additional smoothing or segmentations. We retain the same atlas images, target sets, and source pools across these two registrations.

\section{Stability across Iterations}\label{app:update_stability}

uniAtlas builds atlases iteratively. This appendix examines how many iterations uniAtlas needs before the atlases and their transfer accuracy stabilize. To answer this, we evaluate segmentation transfer Dice and the change of each atlas between consecutive iterations over six iterations.

\noindent\textbf{Measuring the atlas change.}
We measure how much the atlas of modality $m$ changes from iteration $t-1$ to iteration $t$ by
\begin{equation}
\label{eq:normalized_rms_change}
 d_t^m = \frac{\operatorname{RMS}_{\Omega_m}(A_t^m-A_{t-1}^m)}
 {P_{95,\Omega_m}(A_0^m)-P_{5,\Omega_m}(A_0^m)}\,.
\end{equation}

The numerator is the root-mean-square intensity difference between two consecutive atlases within a box $\Omega_m$ around the target anatomy. $\Omega_m$ contains 95\% of the foreground voxels of the training segmentations of modality $m$, so that empty background does not dilute the change. The denominator is the intensity range of the initial atlas within $\Omega_m$, measured between its 5th and 95th percentiles, and puts all modalities on a comparable scale. $\Omega_m$ depends only on the training segmentations, and all three variants start from the same initial atlas, so $\Omega_m$ and the denominator stay fixed across iterations and variants.

\begin{figure*}[pos=t]
\centering
\includegraphics[width=0.98\textwidth]{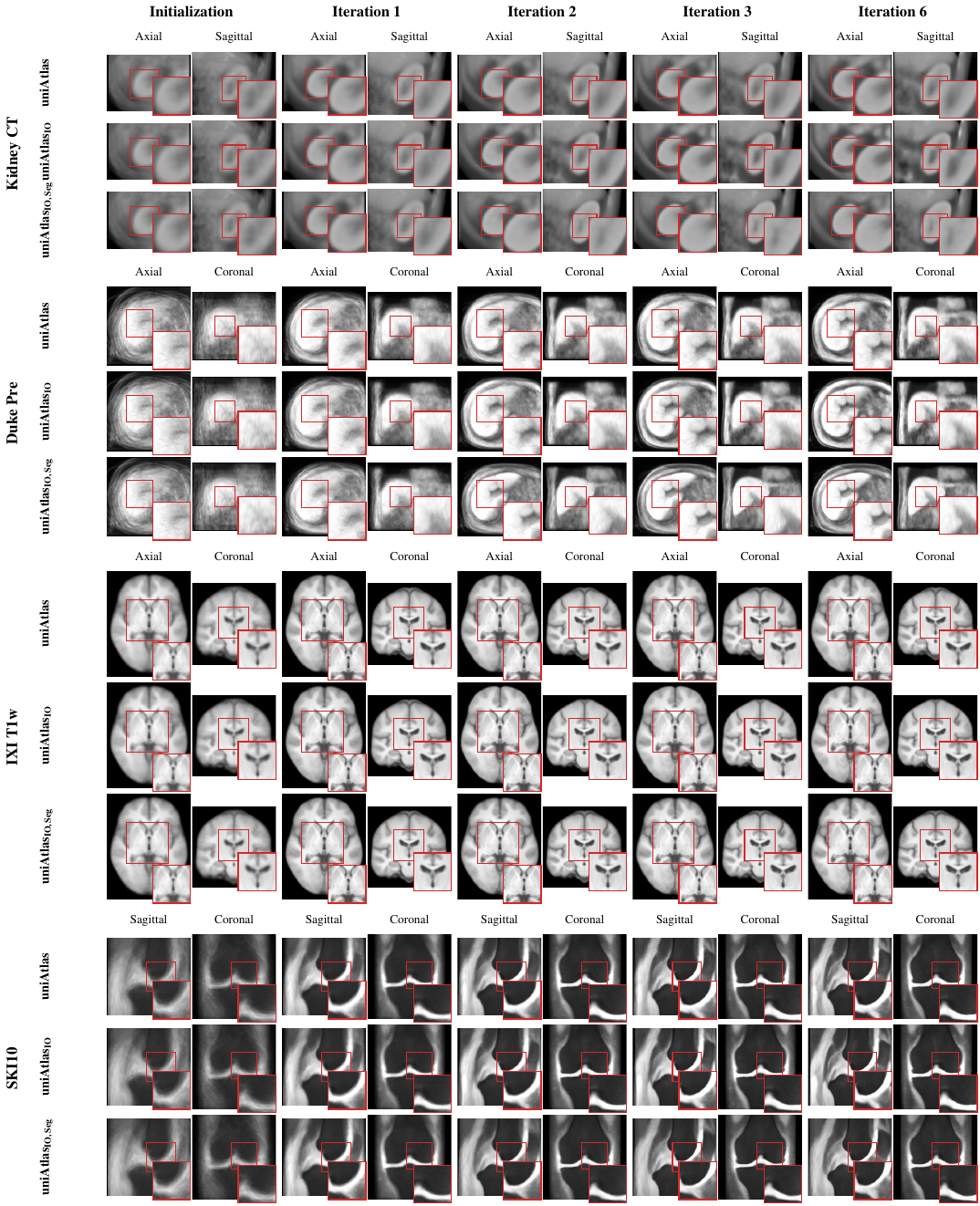}
\caption{uniAtlas, uniAtlas\textsubscript{IO}, and uniAtlas\textsubscript{IO,Seg} at initialization and after iterations 1, 2, 3, and 6, shown on Kidney CT, Duke Liver Pre, IXI T1w, and SKI10. Two orthogonal views are paired at each iteration. Views are cropped to focus on the anatomy and use fixed slices, fields of view, and intensity windows across iterations and variants. Insets enlarge the \textcolor{red}{red boxes}. Most of the visible change happens in the first two iterations.}
\label{fig:iter_gallery}
\end{figure*}

\noindent\textbf{Results.}
Figure~\ref{fig:convergence} shows that the default uniAtlas stabilizes within a few iterations. The first two iterations produce most of the Dice gain, both within and across modalities, and the Dice curves are nearly flat after the third iteration. After the second iteration, the atlas change decreases monotonically for all modalities. Figure~\ref{fig:iter_gallery} shows the same behavior visually, as most of the visible change in the atlases happens in the first two iterations. The lower two rows of Figure~\ref{fig:convergence} show the curves for uniAtlas\textsubscript{IO} and uniAtlas\textsubscript{IO,Seg}. IO and segmentation guidance both start in the second iteration. In that iteration, the atlas change rises on some modalities, and segmentation guidance improves the cross-modality Dice sharply. From the third iteration on, the atlas change of both variants also decreases monotonically for all modalities. Hence, the six iterations we use in all experiments are enough for the atlases and their transfer accuracy to stabilize.

\section{Atlas Centrality}\label{app:centering}\label{app:centrality_methods}

An atlas is central when it represents the average anatomy of its population, so that displacements from the atlas to individual images average near zero. During building, we enforce this by zeroing the mean velocity in Eq.~\eqref{eq:mono_closed} for monomodal building and the modality-balanced mean velocity in Eq.~\eqref{eq:multi_closed} for multimodal building. In this appendix, we test whether this centrality carries over to held-out test images. For this, we register all test images to their atlases with ANTs SyN, using the settings of Appendix~\ref{app:baseline_settings}. We then remove the best-fitting rigid transformation from each registration map, so that differences in the position and orientation of the test images do not affect centrality. Following prior work~\citep{dalca2019learning,abulnaga2025multimorph}, we average the remaining displacement fields over the test images of each modality and define the centrality error as the root-mean-square norm in mm of this mean field, averaged over three random seeds. We first compare uniAtlas with the other methods, then evaluate the jointly built atlases, and finally assess the effect of the centrality constraint.
\begin{table*}[tb]
\centering
\caption{Centrality error in mm on held-out test images. Lower is better. \cmark{} and \xmark{} give the uniAtlas atlases built with and without centering. Bold marks the lowest value of each row, excluding the \xmark{} columns, and $^{*}$ marks separately built uniAtlas values significantly lower than all comparison methods (Holm-corrected $p<0.05$). Mean rows weight datasets equally. The last row gives the centrality error of the modality-balanced mean displacement field, averaged over the five multimodal datasets.}
\label{tab:centrality_methods_nonlinear}
\sffamily\fontsize{8}{9.6}\selectfont
\setlength{\tabcolsep}{2pt}
\renewcommand{\arraystretch}{1.0}
\begin{NiceTabular}{@{}ll*{7}{w{c}{7.3mm}}w{c}{10.6mm}w{c}{9.4mm}w{c}{8.2mm}*{6}{w{c}{7.3mm}}@{}}
\CodeBefore
\rowcolor{tableHeader}{1,2,3}
\Body
\toprule
\Block[l]{2-1}{Dataset} & \Block[l]{2-1}{Mod.} & \multicolumn{10}{c}{Separate building} & \multicolumn{6}{c}{Joint building} \\
\cmidrule(lr){3-12}\cmidrule(lr){13-18}
 & & \multicolumn{2}{c}{uniAtlas} & \multicolumn{2}{c}{uniAtlas\textsubscript{IO}} & \multicolumn{2}{c}{uniAtlas\textsubscript{IO,Seg}} & \Block{2-1}{ANTs} & \Block{2-1}{ANTs\textsubscript{Seg}} & \Block{2-1}{Aladdin} & \Block{2-1}{Multi-\\Morph} & \multicolumn{2}{c}{uniAtlas} & \multicolumn{2}{c}{uniAtlas\textsubscript{IO}} & \multicolumn{2}{c}{uniAtlas\textsubscript{IO,Seg}} \\
\cmidrule(lr){3-4}\cmidrule(lr){5-6}\cmidrule(lr){7-8}\cmidrule(lr){13-14}\cmidrule(lr){15-16}\cmidrule(lr){17-18}
\Block[l]{1-2}{Centering} & & \cmark & \xmark & \cmark & \xmark & \cmark & \xmark & & & & & \cmark & \xmark & \cmark & \xmark & \cmark & \xmark \\
\midrule
\Block[l]{2-1}{Kidney\\MR-CT} & CT & \textbf{6.64} & 7.59 & 7.24 & 6.58 & 7.12 & 5.80 & 8.12 & 8.32 & 7.55 & \multicolumn{1}{c}{---} & 7.85 & 9.53 & 7.54 & 8.43 & 7.91 & 7.67 \\
 & MRI & 3.93 & 5.97 & 4.97 & 4.45 & 5.79 & 6.45 & 5.56 & 5.97 & 12.34 & \multicolumn{1}{c}{---} & 5.41 & 5.91 & \textbf{3.84} & 6.02 & 4.55 & 5.36 \\
\datasetseparator
\Block[l]{2-1}{Liver\\MR-CT} & CT & 3.39 & 5.13 & \textbf{3.21} & 6.16 & 3.63 & 6.41 & 5.63 & 5.09 & 8.62 & \multicolumn{1}{c}{---} & 7.93 & 10.69 & 8.26 & 11.21 & 10.80 & 11.39 \\
 & MRI & 4.11 & 6.69 & \textbf{4.01} & 6.44 & 4.52 & 3.33 & 5.76 & 5.64 & 17.99 & \multicolumn{1}{c}{---} & 8.15 & 5.22 & 9.22 & 5.11 & 7.37 & 5.17 \\
\datasetseparator
\Block[l]{2-1}{Spleen\\MR-CT} & CT & 7.17 & 5.95 & \textbf{6.00} & 6.60 & 6.52 & 6.34 & 6.02 & 6.70 & 10.80 & \multicolumn{1}{c}{---} & 6.48 & 10.76 & 7.85 & 6.26 & 7.16 & 5.75 \\
 & MRI & 4.30 & 7.34 & \textbf{3.87} & 7.19 & 5.34 & 5.46 & 6.31 & 4.67 & 7.20 & \multicolumn{1}{c}{---} & 6.89 & 5.89 & 6.06 & 5.29 & 6.22 & 5.37 \\
\datasetseparator
\Block[l]{4-1}{Duke\\Liver} & Pre & 3.86 & 8.30 & \textbf{2.70} & 6.83 & 2.84 & 7.48 & 3.15 & 3.34 & 12.29 & \multicolumn{1}{c}{---} & 4.26 & 7.28 & 3.82 & 5.89 & 3.46 & 5.41 \\
 & IP & 5.31 & 3.87 & 5.14 & 4.56 & 4.88 & 3.88 & 4.15 & 3.93 & 4.44 & \multicolumn{1}{c}{---} & 4.02 & 6.11 & \textbf{3.71} & 5.06 & 4.66 & 4.18 \\
 & OP & 4.38 & 4.79 & 4.71 & 4.42 & 4.83 & 3.87 & 4.37 & \textbf{3.62} & 5.04 & \multicolumn{1}{c}{---} & 4.32 & 4.26 & 4.33 & 4.16 & 4.98 & 3.23 \\
 & PV & 4.97 & 5.63 & 4.95 & 6.99 & 4.87 & 4.65 & 4.45 & \textbf{4.01} & 9.27 & \multicolumn{1}{c}{---} & 6.11 & 5.91 & 5.51 & 5.49 & 5.46 & 4.47 \\
\datasetseparator
\Block[l]{3-1}{IXI} & PD & 0.58 & 1.59 & 0.55 & 1.11 & 0.55 & 0.90 & 0.53 & \textbf{0.52} & 1.10 & 0.56 & 0.93 & 2.62 & 0.71 & 1.60 & 0.96 & 1.60 \\
 & T1w & 0.51 & 1.34 & \textbf{0.50}\rlap{\textsuperscript{*}} & 1.16 & 0.52 & 0.99 & 0.52 & 0.52 & 1.21 & 0.52 & 0.65 & 1.59 & 0.53 & 1.23 & 0.74 & 0.56 \\
 & T2w & 0.59 & 1.46 & 0.57 & 1.15 & 0.58 & 1.02 & 0.51 & 0.51 & 1.29 & 0.60 & 0.78 & 2.48 & \textbf{0.43} & 1.14 & 0.85 & 1.49 \\
\datasetseparator
\Block[l]{1-1}{NLST} & CT & 2.80 & 5.94 & \textbf{2.01} & 6.47 & 2.95 & 7.40 & 2.72 & 2.66 & 4.12 & \multicolumn{1}{c}{---} & \multicolumn{1}{c}{---} & \multicolumn{1}{c}{---} & \multicolumn{1}{c}{---} & \multicolumn{1}{c}{---} & \multicolumn{1}{c}{---} & \multicolumn{1}{c}{---} \\
\datasetseparator
\Block[l]{1-1}{SKI10} & MRI & \textbf{0.85} & 2.10 & 1.16 & 1.51 & 0.96 & 1.68 & 1.01 & 0.98 & 2.88 & \multicolumn{1}{c}{---} & \multicolumn{1}{c}{---} & \multicolumn{1}{c}{---} & \multicolumn{1}{c}{---} & \multicolumn{1}{c}{---} & \multicolumn{1}{c}{---} & \multicolumn{1}{c}{---} \\
\datasetseparator
\Block[l]{1-1}{Pancreas\\CT} & CT & 3.24 & 3.07 & \textbf{3.08} & 1.93 & 3.49 & 6.95 & 5.53 & 4.97 & 4.85 & \multicolumn{1}{c}{---} & \multicolumn{1}{c}{---} & \multicolumn{1}{c}{---} & \multicolumn{1}{c}{---} & \multicolumn{1}{c}{---} & \multicolumn{1}{c}{---} & \multicolumn{1}{c}{---} \\
\midrule
\Block[l]{1-2}{Mean, 8 datasets} & & 3.36 & 4.69 & \textbf{3.23} & 4.43 & 3.59 & 4.86 & 4.06 & 3.88 & 6.63 & \multicolumn{1}{c}{---} & \multicolumn{1}{c}{---} & \multicolumn{1}{c}{---} & \multicolumn{1}{c}{---} & \multicolumn{1}{c}{---} & \multicolumn{1}{c}{---} & \multicolumn{1}{c}{---} \\
\Block[l]{1-2}{Mean, 5 multimodal} & & 3.99 & 5.29 & \textbf{3.91} & 5.11 & 4.27 & 4.57 & 4.65 & 4.49 & 8.24 & \multicolumn{1}{c}{---} & 5.36 & 6.42 & 5.26 & 5.53 & 5.50 & 5.18 \\
\Block[l]{1-2}{Balanced, 5 datasets} & & \multicolumn{1}{c}{---} & \multicolumn{1}{c}{---} & \multicolumn{1}{c}{---} & \multicolumn{1}{c}{---} & \multicolumn{1}{c}{---} & \multicolumn{1}{c}{---} & \multicolumn{1}{c}{---} & \multicolumn{1}{c}{---} & \multicolumn{1}{c}{---} & \multicolumn{1}{c}{---} & 3.64 & 5.16 & \textbf{3.38} & 4.38 & 4.01 & 3.87 \\
\bottomrule
\end{NiceTabular}
\end{table*}
Table~\ref{tab:centrality_methods_nonlinear} shows that the separately built uniAtlas atlases are more central on average than those of ANTs, ANTs\textsubscript{Seg}, and Aladdin. Over all eight datasets, the three uniAtlas variants average $3.36$, $3.23$, and $3.59$~mm. ANTs, ANTs\textsubscript{Seg}, and Aladdin average $4.06$, $3.88$, and $6.63$~mm. In patient-paired bootstrap tests, neither Aladdin nor MultiMorph is significantly more central than the separately built uniAtlas atlases on any modality, and the differences from ANTs and ANTs\textsubscript{Seg} are significant only on IXI. There, uniAtlas\textsubscript{IO} is significantly more central than all comparison methods on T1w, whereas ANTs and ANTs\textsubscript{Seg} lead on PD and T2w by less than $0.1$~mm. Overall, the centering of uniAtlas carries over to held-out test images, with centrality errors comparable to those of ANTs and well below those of Aladdin.

For joint building, we first measure each atlas against the test images of its own modality. On the five multimodal datasets, this gives $5.26$ to $5.50$~mm against $3.91$ to $4.27$~mm for separate building. This gap is expected, because the joint update constrains the modality-balanced mean velocity and not the mean velocity of each modality. Hence, we also average the mean displacement fields of the modalities of each dataset with equal weight. The last row of Table~\ref{tab:centrality_methods_nonlinear} shows that the centrality error of this balanced field is $3.38$ to $4.01$~mm.

Finally, we assess the effect of the centrality constraint by building the uniAtlas atlases without it. Without centering (\xmark{} columns in Table~\ref{tab:centrality_methods_nonlinear}), the separately built atlases average $4.43$ to $4.86$~mm over all eight datasets, compared with $3.23$ to $3.59$~mm with centering. For joint building, centering lowers the balanced centrality error from $5.16$ to $3.64$~mm for uniAtlas and from $4.38$ to $3.38$~mm for uniAtlas\textsubscript{IO}. The only exception is uniAtlas\textsubscript{IO,Seg}, where the error changes little, from $3.87$~mm without centering to $4.01$~mm with centering. These results show that the centrality constraint lowers the mean centrality error on held-out test images for all other variants.

\section{Runtime Analysis}\label{app:runtime}

\begin{figure*}[pos=tp]
\centering
\includegraphics[width=\textwidth]{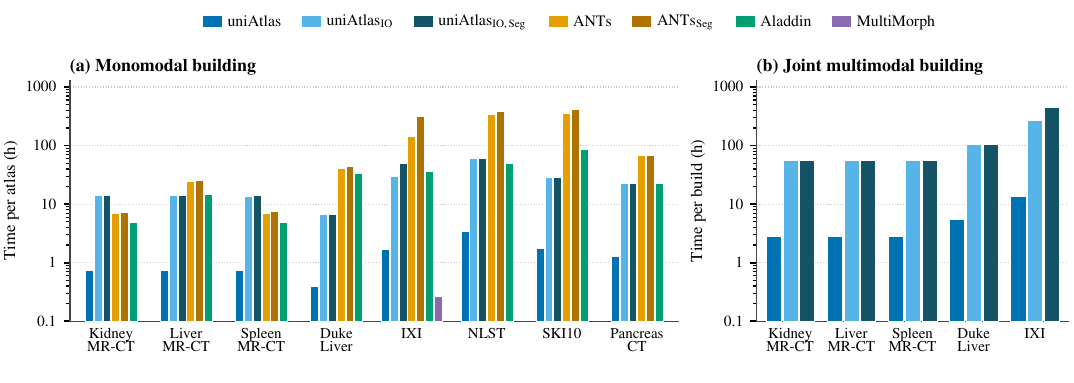}
\caption{Atlas construction time (log scale) on a single GPU or four CPU cores. (a) Average time to build one monomodal atlas. (b) Time of one joint multimodal uniAtlas build. The default uniAtlas builds monomodal atlases faster than ANTs, ANTs\textsubscript{Seg}, and Aladdin on all eight datasets.}
\label{fig:runtime}
\end{figure*}

Since uniAtlas does not train or tune a model for each dataset, the cost of a new atlas is only its construction time. Figure~\ref{fig:runtime} compares this time across methods, and this appendix shows how it scales with the number of images and modalities and with construction IO.

\noindent\textbf{Construction time.}
The construction time of uniAtlas follows directly from the number of registrations. The network always registers inputs of size $175^3$, IO runs a fixed number of steps, and the SVF fit runs at most 50 steps, so each registration within an iteration takes a nearly fixed time. We can thus approximate the construction time as
\begin{equation}
\tau=\tau_{\mathrm{init}}+\sum_{t=1}^{T}\bigl(|\M|\,N\,\tau_{\mathrm{reg},t}+\tau_{\mathrm{upd}}\bigr)\,,
\label{eq:runtime}
\end{equation}
where $T$ is the number of iterations, $|\M|$ is the number of modalities, $N$ is the number of training images, $\tau_{\mathrm{init}}$ is the initialization time, $\tau_{\mathrm{reg},t}$ is the time of one registration in iteration $t$, and $\tau_{\mathrm{upd}}$ is the time of the centering and atlas update. A monomodal build has $|\M|=1$. When IO is used, $\tau_{\mathrm{reg},t}$ grows from the second iteration on. Within an iteration, uniAtlas registers every image to the atlases independently, so it can split these registrations across all available GPUs and reduce its construction time roughly in proportion to the number of GPUs.

\noindent\textbf{Hardware.}
We run uniAtlas and Aladdin on one NVIDIA V100-SXM2-16GB GPU with four Xeon Gold 6148 CPU cores. We run ANTs and MultiMorph on four EPYC 9684X CPU cores, with ANTs registering one subject at a time. MultiMorph runs on the CPU by default in its public implementation.

\noindent\textbf{Results.}
The default uniAtlas takes $0.4$ to $3.4$~h per monomodal atlas. ANTs takes $7.0$ to $352.0$~h, ANTs\textsubscript{Seg} takes $7.4$ to $422.8$~h, and Aladdin takes $4.9$ to $85.3$~h with its 50,000-update configuration. The default uniAtlas is thus faster than all three on all eight datasets. With construction IO, uniAtlas\textsubscript{IO} and uniAtlas\textsubscript{IO,Seg} take $6.7$ to $60.5$~h per monomodal atlas and remain faster than ANTs and ANTs\textsubscript{Seg} on six of the eight datasets. Only MultiMorph is faster than the default uniAtlas, with $0.2$ to $0.3$~h per IXI atlas. However, MultiMorph processes all training images in a single forward pass and needs $329.6$~GiB of RAM to build one IXI atlas from 85 subjects, while uniAtlas registers one image at a time and runs on a single 16~GB GPU. A joint multimodal build takes $2.8$ to $13.9$~h for the default uniAtlas and $55.3$ to $445.4$~h with IO. As Eq.~\eqref{eq:runtime} predicts, this takes about $|\M|$ times as long as building all $|\M|$ atlases separately.
\section{Results with Common Test-Time Registration}\label{app:controlled_ants}

Tables~\ref{tab:within_permod} and~\ref{tab:cross_permod} evaluate each atlas with the registration method of its own pipeline, as Sec.~\ref{sec:protocol} describes. These scores reflect both the quality of the atlas and the accuracy of the test-time registration. To separate the two, we evaluate all atlases with the same two registration methods, NiftyReg and ConvexAdam, and keep the atlas images unchanged. Appendix~\ref{app:baseline_settings} gives the settings of both methods.

\noindent\textbf{Monomodal atlas building.}
Table~\ref{tab:common_registration_monomodal} shows that no single method leads within modalities under both registration methods. With NiftyReg, ANTs\textsubscript{Seg} reaches the highest mean Dice of $84.8\%$, and uniAtlas\textsubscript{IO} is the best image-only method with $83.9\%$, against $83.1\%$ for ANTs. On IXI PD and NLST, where the default uniAtlas falls slightly behind in Sec.~\ref{sec:q_mono}, it matches the best image-only comparison method with NiftyReg, at $85.5\%$ and $98.4\%$ Dice. With ConvexAdam, uniAtlas\textsubscript{IO} reaches the highest mean Dice of $80.7\%$, against $79.4\%$ for ANTs and $80.2\%$ for ANTs\textsubscript{Seg}. Hence, with the same registration method, the image-only uniAtlas atlases are at least as accurate as the ANTs atlases within modalities, and the small gaps on IXI PD and NLST in Sec.~\ref{sec:q_mono} come from the test-time registration rather than from the atlases. Aladdin reaches only $77.3\%$ with NiftyReg and $70.8\%$ with ConvexAdam and falls well behind both ANTs and uniAtlas.

\begin{table*}[pos=!t]
\centering
\caption{Within-modality transfer with NiftyReg SVF and ConvexAdam test-time registration. Dice is in percent and HD in mm. Mean weights datasets equally. Atlas images are fixed across these two evaluations. Within each test-time registration, bold marks the best image-only scores and underlining the best segmentation-guided scores.}
\label{tab:common_registration_monomodal}
\sffamily\fontsize{8}{9.6}\selectfont
\setlength{\tabcolsep}{1pt}
\renewcommand{\arraystretch}{1.2}
\begin{NiceTabular*}{\textwidth}{@{}l@{\hspace{5pt}\extracolsep{0pt}}l@{\hspace{5pt}}l@{\hspace{6pt}\extracolsep{\fill}}w{r}{19pt}@{\hspace{3pt}\extracolsep{0pt}}w{r}{19pt}@{\hspace{4pt}\extracolsep{\fill}}w{r}{19pt}@{\hspace{3pt}\extracolsep{0pt}}w{r}{19pt}@{\hspace{4pt}\extracolsep{\fill}}w{r}{19pt}@{\hspace{3pt}\extracolsep{0pt}}w{r}{19pt}@{\hspace{4pt}\extracolsep{\fill}}w{r}{19pt}@{\hspace{3pt}\extracolsep{0pt}}w{r}{19pt}@{\hspace{4pt}\extracolsep{\fill}}w{r}{19pt}@{\hspace{3pt}\extracolsep{0pt}}w{r}{19pt}@{\hspace{4pt}\extracolsep{\fill}}w{r}{19pt}@{\hspace{3pt}\extracolsep{0pt}}w{r}{19pt}@{\hspace{4pt}\extracolsep{\fill}}w{r}{23pt}@{\hspace{3pt}\extracolsep{0pt}}w{r}{23pt}@{}}
\CodeBefore
\rowcolor{tableHeader}{1,2,3}
\rowcolor{black!3}{5,7,9,11,13,15,17,19,21,23,25,27,29,31,33,35,37}
\Body
\toprule
\Block[l]{3-1}{Dataset} & \Block[l]{3-1}{Mod.} & \Block[l]{3-1}{Test-time\\registration} & \multicolumn{6}{c}{uniAtlas} & \multicolumn{4}{c}{ANTs} & \Block{2-2}{Aladdin} & & \Block{2-2}{MultiMorph} & \\
\cmidrule(lr){4-9}\cmidrule(lr){10-13}
 & & & \multicolumn{2}{c}{Default} & \multicolumn{2}{c}{IO} & \multicolumn{2}{c}{IO,Seg} & \multicolumn{2}{c}{Image-only} & \multicolumn{2}{c}{Seg} & & & & \\
\cmidrule(lr){4-5}\cmidrule(lr){6-7}\cmidrule(lr){8-9}\cmidrule(lr){10-11}\cmidrule(lr){12-13}\cmidrule(lr){14-15}\cmidrule(lr){16-17}
 & & & Dice & HD & Dice & HD & Dice & HD & Dice & HD & Dice & HD & Dice & HD & Dice & HD \\
\midrule
\Block[l]{4-1}{Kidney\\MR-CT} & \Block[l]{2-1}{CT} & NiftyReg & \textbf{89.0} & \textbf{5.7} & \textbf{89.0} & \textbf{5.7} & \underline{89.8} & \underline{4.1} & 84.0 & 8.4 & 89.3 & 5.2 & 56.3 & 20.6 &  &  \\
 &  & ConvexAdam & 85.5 & 6.9 & \textbf{85.9} & \textbf{6.8} & 86.6 & 6.3 & 82.4 & 9.2 & \underline{86.9} & \underline{5.7} & 53.4 & 23.2 &  &  \\
\addlinespace[1.5pt]
 & \Block[l]{2-1}{MRI} & NiftyReg & 89.4 & 5.3 & 89.0 & 5.2 & 89.4 & 5.5 & 88.4 & 8.0 & \underline{89.5} & \underline{5.3} & \textbf{89.7} & \textbf{4.9} &  &  \\
 &  & ConvexAdam & 88.9 & 6.3 & \textbf{89.4} & \textbf{5.8} & 88.2 & 7.1 & 88.8 & 6.6 & \underline{89.3} & \underline{5.9} & 88.3 & 7.7 &  &  \\
\datasetseparator
\Block[l]{4-1}{Liver\\MR-CT} & \Block[l]{2-1}{CT} & NiftyReg & 86.7 & 19.2 & \textbf{89.1} & \textbf{18.4} & 84.8 & 22.2 & 87.4 & 19.6 & \underline{89.5} & \underline{17.4} & 83.1 & 24.7 &  &  \\
 &  & ConvexAdam & 78.4 & 28.6 & 78.8 & \textbf{27.2} & \underline{77.9} & 27.9 & \textbf{78.9} & 27.5 & 77.2 & \underline{27.6} & 76.3 & 30.0 &  &  \\
\addlinespace[1.5pt]
 & \Block[l]{2-1}{MRI} & NiftyReg & 89.9 & \textbf{28.0} & 88.9 & 29.1 & 90.0 & 27.7 & \textbf{90.1} & 28.5 & \underline{90.1} & \underline{27.3} & 87.5 & 31.8 &  &  \\
 &  & ConvexAdam & \textbf{86.8} & \textbf{32.7} & 86.4 & 33.5 & 86.6 & 34.0 & 86.5 & 34.0 & \underline{87.5} & \underline{33.0} & 84.7 & 36.3 &  &  \\
\datasetseparator
\Block[l]{4-1}{Spleen\\MR-CT} & \Block[l]{2-1}{CT} & NiftyReg & 81.7 & 16.3 & 85.6 & 11.7 & 76.9 & 18.7 & \textbf{86.1} & \textbf{9.9} & \underline{85.9} & \underline{11.1} & 76.9 & 16.8 &  &  \\
 &  & ConvexAdam & 73.6 & \textbf{19.9} & 72.6 & 21.0 & 64.0 & 25.4 & \textbf{73.7} & 20.1 & \underline{67.5} & \underline{23.7} & 60.1 & 27.2 &  &  \\
\addlinespace[1.5pt]
 & \Block[l]{2-1}{MRI} & NiftyReg & 85.7 & 23.9 & 85.7 & \textbf{22.5} & \underline{86.9} & 26.8 & 86.1 & 25.7 & 86.6 & \underline{24.8} & \textbf{86.9} & 26.1 &  &  \\
 &  & ConvexAdam & 84.4 & 24.4 & \textbf{86.6} & \textbf{22.0} & \underline{84.6} & 26.9 & 79.6 & 27.6 & 83.6 & \underline{24.8} & 81.1 & 27.2 &  &  \\
\datasetseparator
\Block[l]{8-1}{Duke\\Liver} & \Block[l]{2-1}{Pre} & NiftyReg & 81.6 & 28.1 & 82.0 & 28.1 & 84.3 & 27.7 & \textbf{83.8} & \textbf{26.9} & \underline{86.4} & \underline{25.2} & 69.4 & 38.9 &  &  \\
 &  & ConvexAdam & 77.7 & \textbf{29.3} & 76.7 & 31.3 & 76.2 & \underline{31.0} & \textbf{78.0} & 30.8 & \underline{78.0} & 31.4 & 63.7 & 41.4 &  &  \\
\addlinespace[1.5pt]
 & \Block[l]{2-1}{IP} & NiftyReg & 71.2 & 35.8 & \textbf{73.7} & \textbf{34.5} & 73.4 & 34.9 & 71.5 & 38.0 & \underline{75.6} & \underline{33.1} & 60.9 & 44.8 &  &  \\
 &  & ConvexAdam & 71.1 & 35.5 & \textbf{72.8} & \textbf{33.3} & 73.5 & 35.7 & 71.9 & 34.5 & \underline{75.2} & \underline{31.9} & 59.9 & 45.3 &  &  \\
\addlinespace[1.5pt]
 & \Block[l]{2-1}{OP} & NiftyReg & 71.4 & 36.3 & 71.8 & 37.6 & \underline{78.9} & \underline{33.1} & \textbf{73.2} & \textbf{35.1} & 77.6 & 34.4 & 72.4 & 35.7 &  &  \\
 &  & ConvexAdam & 70.7 & \textbf{35.1} & \textbf{71.3} & 36.6 & 72.7 & \underline{36.2} & 70.2 & 36.3 & \underline{73.4} & 37.9 & 66.2 & 36.1 &  &  \\
\addlinespace[1.5pt]
 & \Block[l]{2-1}{PV} & NiftyReg & 86.2 & \textbf{27.2} & 86.1 & 28.5 & 87.6 & 28.7 & \textbf{87.9} & 28.8 & \underline{88.2} & \underline{28.2} & 83.4 & 31.3 &  &  \\
 &  & ConvexAdam & 78.8 & \textbf{33.1} & 79.6 & 33.2 & 78.4 & 36.7 & \textbf{80.2} & 33.6 & \underline{80.1} & \underline{34.9} & 70.9 & 37.5 &  &  \\
\datasetseparator
\Block[l]{6-1}{IXI} & \Block[l]{2-1}{PD} & NiftyReg & \textbf{85.5} & \textbf{1.9} & \textbf{85.5} & \textbf{1.9} & \underline{85.8} & \underline{1.9} & \textbf{85.5} & \textbf{1.9} & 85.7 & \underline{1.9} & 85.1 & \textbf{1.9} & 85.4 & \textbf{1.9} \\
 &  & ConvexAdam & 86.8 & \textbf{1.8} & 86.9 & \textbf{1.8} & 87.1 & \underline{1.8} & \textbf{87.0} & \textbf{1.8} & \underline{87.2} & \underline{1.8} & 85.3 & 1.9 & 86.8 & \textbf{1.8} \\
\addlinespace[1.5pt]
 & \Block[l]{2-1}{T1w} & NiftyReg & 85.7 & \textbf{1.9} & 85.7 & \textbf{1.9} & \underline{85.9} & 1.9 & 85.8 & \textbf{1.9} & \underline{85.9} & \underline{1.8} & 85.8 & \textbf{1.9} & \textbf{85.9} & \textbf{1.9} \\
 &  & ConvexAdam & 86.9 & 1.8 & 87.0 & 1.8 & 87.1 & 1.8 & \textbf{87.3} & \textbf{1.7} & \underline{87.3} & \underline{1.7} & 87.0 & \textbf{1.7} & 87.2 & 1.8 \\
\addlinespace[1.5pt]
 & \Block[l]{2-1}{T2w} & NiftyReg & \textbf{85.2} & \textbf{2.0} & \textbf{85.2} & \textbf{2.0} & \underline{85.3} & \underline{2.0} & \textbf{85.2} & \textbf{2.0} & 85.2 & \underline{2.0} & \textbf{85.2} & \textbf{2.0} & \textbf{85.2} & \textbf{2.0} \\
 &  & ConvexAdam & 86.4 & \textbf{1.9} & 86.6 & \textbf{1.9} & 86.6 & \underline{1.9} & \textbf{86.8} & \textbf{1.9} & \underline{86.9} & \underline{1.9} & 86.6 & \textbf{1.9} & 86.6 & 2.0 \\
\datasetseparator
\Block[l]{2-1}{NLST} & \Block[l]{2-1}{CT} & NiftyReg & \textbf{98.4} & \textbf{2.7} & \textbf{98.4} & 2.9 & \underline{98.5} & \underline{2.6} & \textbf{98.4} & 3.0 & \underline{98.5} & 2.7 & 98.3 & 3.2 &  &  \\
 &  & ConvexAdam & 96.3 & \textbf{8.3} & 95.9 & 10.2 & \underline{96.5} & \underline{8.1} & \textbf{96.4} & 8.5 & 96.4 & 8.2 & 95.7 & 10.4 &  &  \\
\datasetseparator
\Block[l]{2-1}{SKI10} & \Block[l]{2-1}{MRI} & NiftyReg & 78.9 & \textbf{3.4} & 78.9 & 3.5 & \underline{80.0} & \underline{3.0} & \textbf{79.2} & 3.6 & 79.9 & 3.1 & 78.2 & 3.9 &  &  \\
 &  & ConvexAdam & 77.3 & 4.7 & 77.6 & \textbf{4.5} & 78.3 & 4.2 & \textbf{77.7} & \textbf{4.5} & \underline{78.6} & \underline{4.0} & 74.4 & 6.4 &  &  \\
\datasetseparator
\Block[l]{2-1}{Pancreas\\CT} & \Block[l]{2-1}{CT} & NiftyReg & 65.6 & \textbf{10.5} & \textbf{66.1} & 10.6 & \underline{67.9} & \underline{10.1} & 61.4 & 12.0 & 67.3 & 10.6 & 45.1 & 21.4 &  &  \\
 &  & ConvexAdam & 51.7 & 15.3 & \textbf{60.3} & \textbf{14.6} & 54.0 & 16.1 & 54.0 & 14.7 & \underline{56.6} & \underline{15.1} & 23.1 & 23.7 &  &  \\
\midrule
\Block[l]{2-2}{Mean} &  & NiftyReg & 83.4 & 12.5 & \textbf{83.9} & \textbf{12.2} & 84.0 & 12.7 & 83.1 & 12.9 & \underline{84.8} & \underline{11.8} & 77.3 & 16.3 &  &  \\
 &  & ConvexAdam & 79.4 & \textbf{15.3} & \textbf{80.7} & 15.4 & 79.3 & 16.1 & 79.4 & 15.7 & \underline{80.2} & \underline{15.4} & 70.8 & 19.8 &  &  \\
\bottomrule
\end{NiceTabular*}
\end{table*}

\noindent\textbf{Multimodal atlas building.}
Table~\ref{tab:common_registration_multimodal} shows that uniAtlas\textsubscript{IO,Seg} achieves the highest mean cross-modality Dice under both registration methods, reaching $85.6\%$ against $82.0\%$ for ANTs\textsubscript{Seg} with NiftyReg and $80.3\%$ against $79.8\%$ with ConvexAdam. Without segmentation guidance, both image-only uniAtlas variants fall behind ANTs. The stronger one, uniAtlas\textsubscript{IO}, reaches $79.4\%$ against $79.7\%$ for ANTs with NiftyReg and $78.2\%$ against $78.9\%$ with ConvexAdam. With NiftyReg, this gap comes from Liver and Spleen MR-CT, where the image-only uniAtlas atlases remain partly misaligned (Appendix~\ref{app:agreement}), while ANTs adds an explicit atlas-to-atlas registration between its separately built atlases.

A common registration method removes differences between registration tools, but each tool can still work better for some atlases and anatomies than for others. Overall, uniAtlas\textsubscript{IO} achieves the highest image-only mean Dice within modalities under both registration methods, and uniAtlas\textsubscript{IO,Seg} achieves the highest mean cross-modality Dice under both.

\begin{table*}[pos=!t]
\centering
\caption{Cross-modality transfer, averaged over both directions, with NiftyReg SVF and ConvexAdam test-time registration. Dice is in percent and HD in mm. Mean weights datasets equally. Atlas images are fixed across these two evaluations. Within each test-time registration, bold marks the best image-only scores and underlining the best segmentation-guided scores. $^{*}$ marks uniAtlas improvement over all comparison methods using the same test-time registration (patient-paired $t$-tests, Holm-corrected $p<0.05$).}
\label{tab:common_registration_multimodal}
\sffamily\fontsize{8}{9.6}\selectfont
\setlength{\tabcolsep}{1pt}
\renewcommand{\arraystretch}{1.10}
\begin{NiceTabular*}{\textwidth}{@{}l@{\hspace{5pt}\extracolsep{0pt}}l@{\hspace{5pt}}l@{\hspace{6pt}\extracolsep{\fill}}w{r}{19pt}@{\hspace{3pt}\extracolsep{0pt}}w{r}{19pt}@{\hspace{4pt}\extracolsep{\fill}}w{r}{19pt}@{\hspace{3pt}\extracolsep{0pt}}w{r}{19pt}@{\hspace{4pt}\extracolsep{\fill}}w{r}{19pt}@{\hspace{3pt}\extracolsep{0pt}}w{r}{19pt}@{\hspace{4pt}\extracolsep{\fill}}w{r}{19pt}@{\hspace{3pt}\extracolsep{0pt}}w{r}{19pt}@{\hspace{4pt}\extracolsep{\fill}}w{r}{19pt}@{\hspace{3pt}\extracolsep{0pt}}w{r}{19pt}@{\hspace{4pt}\extracolsep{\fill}}w{r}{19pt}@{\hspace{3pt}\extracolsep{0pt}}w{r}{19pt}@{\hspace{4pt}\extracolsep{\fill}}w{r}{23pt}@{\hspace{3pt}\extracolsep{0pt}}w{r}{23pt}@{}}
\CodeBefore
\rowcolor{tableHeader}{1,2,3}
\rowcolor{black!3}{5,7,9,11,13,15,17,19,21,23,25,27,29}
\Body
\toprule
\Block[l]{3-1}{Dataset} & \Block[l]{3-1}{Pair} & \Block[l]{3-1}{Test-time\\registration} & \multicolumn{6}{c}{uniAtlas} & \multicolumn{4}{c}{ANTs} & \Block{2-2}{Aladdin} & & \Block{2-2}{MultiMorph} & \\
\cmidrule(lr){4-9}\cmidrule(lr){10-13}
 & & & \multicolumn{2}{c}{Default} & \multicolumn{2}{c}{IO} & \multicolumn{2}{c}{IO,Seg} & \multicolumn{2}{c}{Image-only} & \multicolumn{2}{c}{Seg} & & & & \\
\cmidrule(lr){4-5}\cmidrule(lr){6-7}\cmidrule(lr){8-9}\cmidrule(lr){10-11}\cmidrule(lr){12-13}\cmidrule(lr){14-15}\cmidrule(lr){16-17}
 & & & Dice & HD & Dice & HD & Dice & HD & Dice & HD & Dice & HD & Dice & HD & Dice & HD \\
\midrule
\Block[l]{2-1}{Kidney\\MR-CT} & \Block[l]{2-1}{CT$\leftrightarrow$MRI} & NiftyReg & \textbf{83.4} & \textbf{13.9} & 81.7 & 15.6 & \underline{87.1} & \underline{12.1} & 79.1 & 19.1 & 85.7 & 12.7 & 68.4 & 19.9 &  &  \\
 &  & ConvexAdam & 80.0 & 15.3 & 80.2 & 15.8 & 83.1 & \underline{14.0} & \textbf{82.5} & \textbf{14.4} & \underline{84.0} & \underline{14.0} & 64.4 & 21.6 &  &  \\
\datasetseparator
\Block[l]{2-1}{Liver\\MR-CT} & \Block[l]{2-1}{CT$\leftrightarrow$MRI} & NiftyReg & 78.3 & 31.6 & 80.4 & 29.6 & \underline{89.4}\rlap{\textsuperscript{*}} & \underline{23.0} & \textbf{81.9} & \textbf{28.1} & 81.8 & 26.7 & 73.9 & 37.8 &  &  \\
 &  & ConvexAdam & 78.5 & 31.6 & 79.7 & 30.9 & \underline{82.0} & 32.1 & \textbf{81.0} & \textbf{30.0} & 80.3 & \underline{30.1} & 72.7 & 38.8 &  &  \\
\datasetseparator
\Block[l]{2-1}{Spleen\\MR-CT} & \Block[l]{2-1}{CT$\leftrightarrow$MRI} & NiftyReg & 71.2 & 28.0 & 77.5 & 23.7 & \underline{85.3} & 21.3 & \textbf{80.8} & \textbf{20.5} & 81.9 & \underline{19.5} & 69.2 & 23.6 &  &  \\
 &  & ConvexAdam & 69.3 & 28.9 & \textbf{75.5} & 26.4 & \underline{74.8} & 25.0 & 73.3 & \textbf{25.1} & 73.9 & \underline{24.3} & 69.0 & 25.8 &  &  \\
\datasetseparator
\Block[l]{12-1}{Duke\\Liver} & \Block[l]{2-1}{Pre$\leftrightarrow$IP} & NiftyReg & \textbf{74.5} & \textbf{31.4} & 73.5 & 31.5 & \underline{80.5}\rlap{\textsuperscript{*}} & \underline{29.1} & 72.7 & 34.7 & 78.3 & 30.6 & 61.2 & 45.5 &  &  \\
 &  & ConvexAdam & \textbf{74.4} & 32.2 & 74.0 & 32.9 & 75.7 & 32.3 & 72.5 & \textbf{31.9} & \underline{75.9} & \underline{31.9} & 60.7 & 43.7 &  &  \\
\addlinespace[1.5pt]
 & \Block[l]{2-1}{Pre$\leftrightarrow$OP} & NiftyReg & \textbf{77.9} & 29.3 & 77.3 & \textbf{29.1} & 81.6 & \underline{29.2} & 75.4 & 33.0 & \underline{81.7} & 29.3 & 56.2 & 54.2 &  &  \\
 &  & ConvexAdam & 74.9 & 32.8 & \textbf{75.0} & 32.2 & 74.9 & 34.4 & 74.1 & \textbf{31.9} & \underline{76.2} & \underline{32.7} & 60.0 & 41.4 &  &  \\
\addlinespace[1.5pt]
 & \Block[l]{2-1}{Pre$\leftrightarrow$PV} & NiftyReg & \textbf{84.8} & 25.7 & 84.2 & \textbf{25.6} & \underline{87.2} & \underline{25.2} & 84.4 & 27.4 & 86.9 & 26.1 & 67.7 & 41.3 &  &  \\
 &  & ConvexAdam & 77.8 & 32.5 & 77.9 & 31.9 & 78.0 & 32.0 & \textbf{78.9} & \textbf{30.2} & \underline{79.2} & \underline{31.4} & 65.2 & 38.3 &  &  \\
\addlinespace[1.5pt]
 & \Block[l]{2-1}{IP$\leftrightarrow$OP} & NiftyReg & \textbf{73.2} & \textbf{32.3} & 72.5 & 32.5 & \underline{76.9} & \underline{31.3} & 70.2 & 37.1 & 74.8 & 33.5 & 60.1 & 46.9 &  &  \\
 &  & ConvexAdam & \textbf{73.1} & \textbf{31.7} & 73.0 & 32.3 & \underline{74.6} & 34.2 & 68.9 & 35.3 & 74.1 & \underline{33.6} & 61.0 & 42.7 &  &  \\
\addlinespace[1.5pt]
 & \Block[l]{2-1}{IP$\leftrightarrow$PV} & NiftyReg & 74.9 & \textbf{31.9} & 74.0 & 32.1 & \underline{81.5}\rlap{\textsuperscript{*}} & \underline{29.2} & \textbf{76.0} & 32.5 & 77.9 & 31.9 & 67.8 & 42.3 &  &  \\
 &  & ConvexAdam & 73.3 & 33.6 & \textbf{74.0} & 33.7 & \underline{77.0} & 33.5 & 72.4 & \textbf{33.4} & 76.5 & \underline{32.7} & 63.0 & 41.2 &  &  \\
\addlinespace[1.5pt]
 & \Block[l]{2-1}{OP$\leftrightarrow$PV} & NiftyReg & 78.8 & \textbf{29.4} & 77.6 & 30.1 & \underline{82.6} & \underline{28.5} & \textbf{79.0} & 30.7 & 82.3 & 30.4 & 74.5 & 34.7 &  &  \\
 &  & ConvexAdam & 74.3 & 33.9 & \textbf{75.4} & \textbf{32.8} & 76.0 & 36.7 & 75.1 & 33.5 & \underline{76.7} & \underline{34.7} & 66.1 & 35.2 &  &  \\
\datasetseparator
\Block[l]{6-1}{IXI} & \Block[l]{2-1}{PD$\leftrightarrow$T1w} & NiftyReg & \textbf{81.0}\rlap{\textsuperscript{*}} & \textbf{2.3}\rlap{\textsuperscript{*}} & 79.9 & 2.4 & \underline{84.4}\rlap{\textsuperscript{*}} & \underline{2.1}\rlap{\textsuperscript{*}} & 79.8 & 2.4 & 79.7 & 2.4 & 78.5 & 2.6 & 79.9 & 2.4 \\
 &  & ConvexAdam & 81.5 & 2.3 & 80.0 & 2.5 & \underline{85.3}\rlap{\textsuperscript{*}} & \underline{2.0}\rlap{\textsuperscript{*}} & \textbf{84.2} & \textbf{2.1} & 84.4 & 2.1 & 82.7 & 2.2 & 84.0 & \textbf{2.1} \\
\addlinespace[1.5pt]
 & \Block[l]{2-1}{PD$\leftrightarrow$T2w} & NiftyReg & \textbf{81.5} & \textbf{2.4} & 80.2 & 2.5 & \underline{84.0}\rlap{\textsuperscript{*}} & \underline{2.2}\rlap{\textsuperscript{*}} & 81.2 & \textbf{2.4} & 81.5 & 2.4 & 69.3 & 3.5 & 81.1 & \textbf{2.4} \\
 &  & ConvexAdam & 81.3 & 2.4 & 79.4 & 2.6 & \underline{85.0}\rlap{\textsuperscript{*}} & \underline{2.1}\rlap{\textsuperscript{*}} & \textbf{83.1} & \textbf{2.2} & 83.4 & 2.2 & 75.6 & 3.1 & 82.9 & 2.3 \\
\addlinespace[1.5pt]
 & \Block[l]{2-1}{T1w$\leftrightarrow$T2w} & NiftyReg & \textbf{83.3}\rlap{\textsuperscript{*}} & \textbf{2.1}\rlap{\textsuperscript{*}} & 82.0\rlap{\textsuperscript{*}} & 2.4 & \underline{84.7}\rlap{\textsuperscript{*}} & \underline{2.0}\rlap{\textsuperscript{*}} & 79.5 & 2.4 & 79.4 & 2.4 & 78.9 & 2.4 & 79.7 & 2.4 \\
 &  & ConvexAdam & 84.3 & 2.1 & 83.3 & 2.3 & \underline{85.8}\rlap{\textsuperscript{*}} & \underline{2.0}\rlap{\textsuperscript{*}} & \textbf{84.9} & \textbf{2.0} & 85.1 & \underline{2.0} & 84.6 & \textbf{2.0} & 84.8 & \textbf{2.0} \\
\midrule
\Block[l]{2-2}{Mean} &  & NiftyReg & 78.4 & 21.1 & 79.4 & \textbf{20.3} & \underline{85.6} & \underline{17.4} & \textbf{79.7} & 20.5 & 82.0 & 18.3 & 70.3 & 25.7 &  &  \\
 &  & ConvexAdam & 77.0 & 22.2 & 78.2 & 21.6 & \underline{80.3} & 21.4 & \textbf{78.9} & \textbf{20.9} & 79.8 & \underline{20.7} & 69.9 & 25.8 &  &  \\
\bottomrule
\end{NiceTabular*}
\end{table*}

\section{Effect of Test-Time Instance Optimization and Registration}\label{app:inference_registration}

In Appendix~\ref{app:controlled_ants}, we fix the test-time registration and change the atlas to measure atlas quality. Here, we do the opposite. We keep the uniAtlas atlases fixed and evaluate them with three test-time registration methods. IO$=$0 uses MultiGradICON without IO, IO$=$50 uses MultiGradICON with 50 IO steps as in the main results, and ANTs uses the settings of Appendix~\ref{app:baseline_settings}. Tables~\ref{tab:inference_within} and~\ref{tab:inference_cross} report the results for all three uniAtlas variants.

\noindent\textbf{Monomodal atlas building.}
IO$=$50 gives the most accurate within-modality transfer on most datasets. For the default uniAtlas, it raises the mean Dice from $80.0\%$ with IO$=$0 to $83.4\%$. The largest gains over IO$=$0 are on Pancreas CT, Liver CT, and Spleen CT, by $13.9$, $8.5$, and $6.2$ points. Even with IO$=$0, the mean Dice of uniAtlas exceeds the $72.0\%$ of ANTs and the $74.0\%$ of Aladdin in Table~\ref{tab:within_permod}. On IXI, IO$=$50 raises Dice over IO$=$0 by $0.9$ to $1.3$ points, and ANTs test-time registration gives the best Dice only on PD, by $0.3$ points. Everywhere else, ANTs test-time registration lowers Dice by up to $19.9$ points compared with IO$=$50. uniAtlas\textsubscript{IO} and uniAtlas\textsubscript{IO,Seg} show the same pattern, reaching mean Dice scores of $83.5\%$ and $84.3\%$ with IO$=$50.

\noindent\textbf{Multimodal atlas building.}
Across modalities, IO$=$50 also gives the most accurate transfer on most pairs, but its gain over IO$=$0 is smaller. For the default uniAtlas, it raises the mean Dice from $77.8\%$ to $79.1\%$. The largest gains are on Spleen and Liver MR-CT, by $2.6$ and $2.4$ points. Even with IO$=$0, the mean Dice of uniAtlas exceeds the $66.3\%$ of ANTs and the $62.9\%$ of Aladdin in Table~\ref{tab:cross_permod}. Except on IXI PD$\leftrightarrow$T1w and PD$\leftrightarrow$T2w, ANTs test-time registration lowers Dice by up to $16.0$ points compared with IO$=$50. For uniAtlas\textsubscript{IO,Seg}, IO$=$50 raises the mean Dice more, from $82.2\%$ with IO$=$0 to $85.0\%$. IO$=$50 is significantly better than both other registration methods on 10 of the 12 pairs and gains $7.2$ points over IO$=$0 on Liver MR-CT.

The choice of test-time registration method changes the scores of the same atlases by up to $19.9$ Dice points. Test-time instance optimization improves transfer on most datasets, especially within modalities, but uniAtlas outperforms the comparison methods on average even without it.

\begin{table*}[pos=ht]
\centering
\caption{Within-modality transfer through the uniAtlas atlases using ANTs, IO$=$0, or IO$=$50 at test time. Dice is in percent and HD in mm. Bold marks the best test-time registration within each construction variant. $^{*}$ marks superiority over both other test-time registrations (patient-paired $t$-tests, Holm-corrected $p<0.05$). IO$=$50 gives the highest mean Dice for all three construction variants.}
\label{tab:inference_within}
\fontsize{8}{9.5}\selectfont
\setlength{\tabcolsep}{1.8pt}
\renewcommand{\arraystretch}{1.25}
\begin{NiceTabular*}{\textwidth}{@{\extracolsep{\fill}}l@{\hspace{3pt}}l@{\hspace{5pt}}D{.}{.}{2.2}@{\hspace{1pt}}D{.}{.}{2.2}@{\hspace{3pt}}D{.}{.}{2.2}@{\hspace{1pt}}D{.}{.}{2.2}@{\hspace{3pt}}D{.}{.}{2.2}@{\hspace{1pt}}D{.}{.}{2.2}@{\hspace{6pt}}D{.}{.}{2.2}@{\hspace{1pt}}D{.}{.}{2.2}@{\hspace{3pt}}D{.}{.}{2.2}@{\hspace{1pt}}D{.}{.}{2.2}@{\hspace{3pt}}D{.}{.}{2.2}@{\hspace{1pt}}D{.}{.}{2.2}@{\hspace{6pt}}D{.}{.}{2.2}@{\hspace{1pt}}D{.}{.}{2.2}@{\hspace{3pt}}D{.}{.}{2.2}@{\hspace{1pt}}D{.}{.}{2.2}@{\hspace{3pt}}D{.}{.}{2.2}@{\hspace{1pt}}D{.}{.}{2.2}@{}}
\CodeBefore
\rowcolor{tableHeader}{1,2,3}
\rowcolor{black!3}{6,7,10,11,12,13,17,19}
\Body
\toprule
\Block{3-1}{Dataset} & \Block{3-1}{Mod.} & \multicolumn{6}{c}{uniAtlas} & \multicolumn{6}{c}{uniAtlas\textsubscript{IO}} & \multicolumn{6}{c}{uniAtlas\textsubscript{IO,Seg}} \\
\cmidrule(lr){3-8}\cmidrule(lr){9-14}\cmidrule(lr){15-20}
 & & \multicolumn{2}{c}{ANTs} & \multicolumn{2}{c}{IO$=$0} & \multicolumn{2}{c}{IO$=$50} & \multicolumn{2}{c}{ANTs} & \multicolumn{2}{c}{IO$=$0} & \multicolumn{2}{c}{IO$=$50} & \multicolumn{2}{c}{ANTs} & \multicolumn{2}{c}{IO$=$0} & \multicolumn{2}{c}{IO$=$50} \\
\cmidrule(lr){3-4}\cmidrule(lr){5-6}\cmidrule(lr){7-8}\cmidrule(lr){9-10}\cmidrule(lr){11-12}\cmidrule(lr){13-14}\cmidrule(lr){15-16}\cmidrule(lr){17-18}\cmidrule(lr){19-20}
 & & \multicolumn{1}{c}{Dice} & \multicolumn{1}{c}{HD} & \multicolumn{1}{c}{Dice} & \multicolumn{1}{c}{HD} & \multicolumn{1}{c}{Dice} & \multicolumn{1}{c}{HD} & \multicolumn{1}{c}{Dice} & \multicolumn{1}{c}{HD} & \multicolumn{1}{c}{Dice} & \multicolumn{1}{c}{HD} & \multicolumn{1}{c}{Dice} & \multicolumn{1}{c}{HD} & \multicolumn{1}{c}{Dice} & \multicolumn{1}{c}{HD} & \multicolumn{1}{c}{Dice} & \multicolumn{1}{c}{HD} & \multicolumn{1}{c}{Dice} & \multicolumn{1}{c}{HD} \\
\midrule
\Block[l]{2-1}{Kidney\\MR-CT} & CT & 78.2 & 10.5 & 86.9 & 5.9 & \mathbf{87}.\mathbf{5} & \mathbf{5}.\mathbf{7} & 78.0 & 10.6 & 86.9 & \mathbf{6}.\mathbf{0} & \mathbf{87}.\mathbf{4} & \mathbf{6}.\mathbf{0} & 78.2 & 11.1 & 87.3 & 5.7 & \mathbf{87}.\mathbf{8} & \mathbf{5}.\mathbf{3} \\
 & MRI & 86.4 & 7.3 & \mathbf{89}.\mathbf{4} & \mathbf{5}.\mathbf{1} & 89.3 & \mathbf{5}.\mathbf{1} & 86.7 & 6.9 & \mathbf{89}.\mathbf{4} & \mathbf{5}.\mathbf{2} & 89.3 & 5.3 & 87.0 & 6.9 & \mathbf{89}.\mathbf{5} & \mathbf{5}.\mathbf{3} & 89.3 & \mathbf{5}.\mathbf{3} \\
\datasetseparator
\Block[l]{2-1}{Liver\\MR-CT} & CT & 70.8 & 33.8 & 78.7 & 25.0 & \mathbf{87}.\mathbf{2}^{*} & \mathbf{17}.\mathbf{3}^{*} & 71.5 & 33.2 & 79.9 & 23.4 & \mathbf{87}.\mathbf{8}^{*} & \mathbf{17}.\mathbf{3} & 72.2 & 32.9 & 80.3 & 23.7 & \mathbf{87}.\mathbf{5}^{*} & \mathbf{19}.\mathbf{8} \\
 & MRI & 84.8 & 39.1 & 88.0 & 30.2 & \mathbf{88}.\mathbf{8} & \mathbf{29}.\mathbf{2} & 84.8 & 38.9 & 88.1 & 29.6 & \mathbf{88}.\mathbf{9} & \mathbf{29}.\mathbf{0} & 84.7 & 38.9 & 88.7 & 30.0 & \mathbf{89}.\mathbf{8} & \mathbf{28}.\mathbf{4} \\
\datasetseparator
\Block[l]{2-1}{Spleen\\MR-CT} & CT & 65.5 & 22.7 & 79.2 & 15.5 & \mathbf{85}.\mathbf{4}^{*} & \mathbf{10}.\mathbf{9} & 64.3 & 24.4 & 79.8 & 15.0 & \mathbf{86}.\mathbf{3}^{*} & \mathbf{10}.\mathbf{2} & 67.4 & 21.8 & 80.0 & 14.8 & \mathbf{86}.\mathbf{2}^{*} & \mathbf{10}.\mathbf{4} \\
 & MRI & 65.8 & 37.6 & 80.0 & \mathbf{33}.\mathbf{3} & \mathbf{81}.\mathbf{9} & 34.1 & 65.8 & 38.5 & 80.4 & \mathbf{32}.\mathbf{8} & \mathbf{82}.\mathbf{0} & 33.6 & 68.7 & 35.8 & 81.0 & \mathbf{31}.\mathbf{8} & \mathbf{82}.\mathbf{8} & 32.6 \\
\datasetseparator
\Block[l]{4-1}{Duke\\Liver} & Pre & 71.6 & 34.2 & 82.7 & 24.8 & \mathbf{84}.\mathbf{4}^{*} & \mathbf{23}.\mathbf{2} & 71.1 & 33.5 & 82.2 & 25.3 & \mathbf{83}.\mathbf{4}^{*} & \mathbf{24}.\mathbf{2} & 73.7 & 32.6 & 83.7 & 24.1 & \mathbf{85}.\mathbf{4}^{*} & \mathbf{22}.\mathbf{0}^{*} \\
 & IP & 64.8 & 42.1 & 71.2 & 35.8 & \mathbf{73}.\mathbf{8}^{*} & \mathbf{33}.\mathbf{6} & 64.6 & 41.3 & 71.3 & 36.2 & \mathbf{73}.\mathbf{7}^{*} & \mathbf{33}.\mathbf{0}^{*} & 65.7 & 40.2 & 72.6 & 33.7 & \mathbf{76}.\mathbf{5}^{*} & \mathbf{28}.\mathbf{6}^{*} \\
 & OP & 66.9 & 40.6 & 77.1 & 30.7 & \mathbf{79}.\mathbf{5}^{*} & \mathbf{28}.\mathbf{2}^{*} & 67.2 & 39.6 & 77.1 & 30.2 & \mathbf{79}.\mathbf{4}^{*} & \mathbf{27}.\mathbf{5}^{*} & 69.4 & 38.0 & 78.2 & 29.2 & \mathbf{81}.\mathbf{1}^{*} & \mathbf{27}.\mathbf{8} \\
 & PV & 74.8 & 37.4 & 86.2 & 27.6 & \mathbf{88}.\mathbf{1}^{*} & \mathbf{22}.\mathbf{8}^{*} & 74.6 & 37.2 & 86.4 & 28.8 & \mathbf{88}.\mathbf{1}^{*} & \mathbf{23}.\mathbf{2}^{*} & 75.0 & 37.1 & 86.8 & 26.8 & \mathbf{88}.\mathbf{7}^{*} & \mathbf{23}.\mathbf{2}^{*} \\
\datasetseparator
\Block[l]{3-1}{IXI} & PD & \mathbf{85}.\mathbf{4} & 1.9 & 83.8 & 1.9 & 85.1 & \mathbf{1}.\mathbf{8}^{*} & \mathbf{85}.\mathbf{3} & 1.9 & 83.8 & 1.9 & 85.1 & \mathbf{1}.\mathbf{8}^{*} & \mathbf{85}.\mathbf{5}^{*} & \mathbf{1}.\mathbf{8} & 84.0 & 1.9 & 85.2 & \mathbf{1}.\mathbf{8}^{*} \\
 & T1w & 85.2 & 1.9 & 85.3 & 1.8 & \mathbf{86}.\mathbf{5}^{*} & \mathbf{1}.\mathbf{7}^{*} & 85.2 & 1.8 & 85.3 & 1.8 & \mathbf{86}.\mathbf{5}^{*} & \mathbf{1}.\mathbf{7}^{*} & 85.2 & 1.8 & 85.4 & \mathbf{1}.\mathbf{7} & \mathbf{86}.\mathbf{6}^{*} & \mathbf{1}.\mathbf{7}^{*} \\
 & T2w & 84.6 & 2.1 & 85.1 & 1.9 & \mathbf{86}.\mathbf{0}^{*} & \mathbf{1}.\mathbf{8}^{*} & 84.5 & 2.1 & 85.2 & 1.9 & \mathbf{86}.\mathbf{0}^{*} & \mathbf{1}.\mathbf{8}^{*} & 84.6 & 2.1 & 85.2 & 1.9 & \mathbf{86}.\mathbf{0}^{*} & \mathbf{1}.\mathbf{8}^{*} \\
\datasetseparator
\Block[l]{1-1}{NLST} & CT & 96.0 & 8.0 & \mathbf{97}.\mathbf{6} & 3.0 & \mathbf{97}.\mathbf{6} & \mathbf{2}.\mathbf{6} & 96.0 & 7.9 & \mathbf{97}.\mathbf{6} & 3.0 & \mathbf{97}.\mathbf{6} & \mathbf{2}.\mathbf{6} & 96.1 & 8.1 & \mathbf{97}.\mathbf{6} & 3.0 & \mathbf{97}.\mathbf{6} & \mathbf{2}.\mathbf{6} \\
\datasetseparator
\Block[l]{1-1}{SKI10} & MRI & 71.6 & 6.7 & 78.1 & 4.0 & \mathbf{79}.\mathbf{1}^{*} & \mathbf{3}.\mathbf{6}^{*} & 70.9 & 6.8 & 78.3 & 3.8 & \mathbf{79}.\mathbf{3}^{*} & \mathbf{3}.\mathbf{3}^{*} & 72.3 & 6.3 & 78.5 & 3.6 & \mathbf{79}.\mathbf{9}^{*} & \mathbf{3}.\mathbf{0}^{*} \\
\datasetseparator
\Block[l]{1-1}{Pancreas\\CT} & CT & 47.2 & 14.8 & 49.4 & 14.1 & \mathbf{63}.\mathbf{3}^{*} & \mathbf{11}.\mathbf{2} & 49.2 & 15.8 & 51.3 & 14.3 & \mathbf{63}.\mathbf{4}^{*} & \mathbf{11}.\mathbf{8} & 50.1 & 16.2 & 50.9 & 14.5 & \mathbf{66}.\mathbf{1}^{*} & \mathbf{11}.\mathbf{5} \\
\midrule
\multicolumn{2}{l}{Mean} & 74.4 & 18.2 & 80.0 & 13.8 & \mathbf{83}.\mathbf{4} & \mathbf{12}.\mathbf{1} & 74.5 & 18.3 & 80.4 & 13.6 & \mathbf{83}.\mathbf{5} & \mathbf{12}.\mathbf{1} & 75.5 & 17.9 & 80.7 & 13.4 & \mathbf{84}.\mathbf{3} & \mathbf{11}.\mathbf{9} \\
\bottomrule
\end{NiceTabular*}
\end{table*}

\begin{table*}[pos=ht]
\centering
\caption{Cross-modality transfer through the uniAtlas atlases using ANTs, IO$=$0, or IO$=$50 at test time, averaged over both directions. Dice is in percent and HD in mm. Notation follows Table~\ref{tab:inference_within}. IO$=$50 gives the highest mean Dice for all three construction variants.}
\label{tab:inference_cross}
\fontsize{8}{9.5}\selectfont
\setlength{\tabcolsep}{1.8pt}
\renewcommand{\arraystretch}{1.25}
\begin{NiceTabular*}{\textwidth}{@{\extracolsep{\fill}}l@{\hspace{3pt}}l@{\hspace{5pt}}D{.}{.}{2.2}@{\hspace{1pt}}D{.}{.}{2.2}@{\hspace{3pt}}D{.}{.}{2.2}@{\hspace{1pt}}D{.}{.}{2.2}@{\hspace{3pt}}D{.}{.}{2.2}@{\hspace{1pt}}D{.}{.}{2.2}@{\hspace{6pt}}D{.}{.}{2.2}@{\hspace{1pt}}D{.}{.}{2.2}@{\hspace{3pt}}D{.}{.}{2.2}@{\hspace{1pt}}D{.}{.}{2.2}@{\hspace{3pt}}D{.}{.}{2.2}@{\hspace{1pt}}D{.}{.}{2.2}@{\hspace{6pt}}D{.}{.}{2.2}@{\hspace{1pt}}D{.}{.}{2.2}@{\hspace{3pt}}D{.}{.}{2.2}@{\hspace{1pt}}D{.}{.}{2.2}@{\hspace{3pt}}D{.}{.}{2.2}@{\hspace{1pt}}D{.}{.}{2.2}@{}}
\CodeBefore
\rowcolor{tableHeader}{1,2,3}
\rowcolor{black!3}{5,7,8,9,10,11,12}
\Body
\toprule
\Block{3-1}{Dataset} & \Block{3-1}{Pair} & \multicolumn{6}{c}{uniAtlas} & \multicolumn{6}{c}{uniAtlas\textsubscript{IO}} & \multicolumn{6}{c}{uniAtlas\textsubscript{IO,Seg}} \\
\cmidrule(lr){3-8}\cmidrule(lr){9-14}\cmidrule(lr){15-20}
 & & \multicolumn{2}{c}{ANTs} & \multicolumn{2}{c}{IO$=$0} & \multicolumn{2}{c}{IO$=$50} & \multicolumn{2}{c}{ANTs} & \multicolumn{2}{c}{IO$=$0} & \multicolumn{2}{c}{IO$=$50} & \multicolumn{2}{c}{ANTs} & \multicolumn{2}{c}{IO$=$0} & \multicolumn{2}{c}{IO$=$50} \\
\cmidrule(lr){3-4}\cmidrule(lr){5-6}\cmidrule(lr){7-8}\cmidrule(lr){9-10}\cmidrule(lr){11-12}\cmidrule(lr){13-14}\cmidrule(lr){15-16}\cmidrule(lr){17-18}\cmidrule(lr){19-20}
 & & \multicolumn{1}{c}{Dice} & \multicolumn{1}{c}{HD} & \multicolumn{1}{c}{Dice} & \multicolumn{1}{c}{HD} & \multicolumn{1}{c}{Dice} & \multicolumn{1}{c}{HD} & \multicolumn{1}{c}{Dice} & \multicolumn{1}{c}{HD} & \multicolumn{1}{c}{Dice} & \multicolumn{1}{c}{HD} & \multicolumn{1}{c}{Dice} & \multicolumn{1}{c}{HD} & \multicolumn{1}{c}{Dice} & \multicolumn{1}{c}{HD} & \multicolumn{1}{c}{Dice} & \multicolumn{1}{c}{HD} & \multicolumn{1}{c}{Dice} & \multicolumn{1}{c}{HD} \\
\midrule
\Block[l]{1-1}{Kidney\\MR-CT} & CT$\leftrightarrow$MRI & 74.8 & 16.9 & 83.3 & \mathbf{12}.\mathbf{9} & \mathbf{83}.\mathbf{9} & 13.1 & 78.7 & 15.2 & 85.4 & \mathbf{12}.\mathbf{8} & \mathbf{85}.\mathbf{5} & 13.1 & 78.8 & 15.0 & \mathbf{86}.\mathbf{3} & \mathbf{12}.\mathbf{1} & 86.2 & 12.6 \\
\datasetseparator
\Block[l]{1-1}{Liver\\MR-CT} & CT$\leftrightarrow$MRI & 73.5 & 36.6 & 71.4 & 38.4 & \mathbf{73}.\mathbf{8} & \mathbf{36}.\mathbf{2} & 74.9 & 35.4 & 73.1 & 36.4 & \mathbf{75}.\mathbf{5} & \mathbf{34}.\mathbf{8} & 78.3 & 35.5 & 79.5 & 35.2 & \mathbf{86}.\mathbf{7}^{*} & \mathbf{28}.\mathbf{4}^{*} \\
\datasetseparator
\Block[l]{1-1}{Spleen\\MR-CT} & CT$\leftrightarrow$MRI & 61.6 & 31.7 & 75.0 & \mathbf{22}.\mathbf{5} & \mathbf{77}.\mathbf{6}^{*} & 23.5 & 61.1 & 31.2 & 78.1 & \mathbf{21}.\mathbf{1} & \mathbf{81}.\mathbf{0}^{*} & \mathbf{21}.\mathbf{1} & 68.3 & 27.9 & 81.2 & 20.4 & \mathbf{84}.\mathbf{8}^{*} & \mathbf{20}.\mathbf{2} \\
\datasetseparator
\Block[l]{6-1}{Duke\\Liver} & Pre$\leftrightarrow$IP & 68.4 & 38.0 & 73.9 & 31.2 & \mathbf{74}.\mathbf{3} & \mathbf{29}.\mathbf{5} & 67.3 & 38.5 & \mathbf{73}.\mathbf{2} & 31.6 & 72.9 & \mathbf{30}.\mathbf{0} & 70.8 & 36.0 & 77.3 & 29.0 & \mathbf{80}.\mathbf{3}^{*} & \mathbf{25}.\mathbf{3}^{*} \\
 & Pre$\leftrightarrow$OP & 68.8 & 38.2 & 80.2 & 26.7 & \mathbf{82}.\mathbf{1} & \mathbf{24}.\mathbf{4}^{*} & 68.7 & 37.3 & 80.5 & 26.6 & \mathbf{82}.\mathbf{3} & \mathbf{24}.\mathbf{1}^{*} & 72.3 & 34.7 & 81.4 & 26.1 & \mathbf{83}.\mathbf{4}^{*} & \mathbf{23}.\mathbf{6}^{*} \\
 & Pre$\leftrightarrow$PV & 73.2 & 35.5 & 84.0 & 25.3 & \mathbf{85}.\mathbf{6}^{*} & \mathbf{22}.\mathbf{3}^{*} & 73.1 & 35.3 & 84.1 & 25.2 & \mathbf{85}.\mathbf{4}^{*} & \mathbf{22}.\mathbf{9}^{*} & 75.2 & 33.2 & 85.4 & 24.4 & \mathbf{87}.\mathbf{2}^{*} & \mathbf{21}.\mathbf{4}^{*} \\
 & IP$\leftrightarrow$OP & 67.3 & 38.5 & 73.5 & 30.6 & \mathbf{74}.\mathbf{0} & \mathbf{29}.\mathbf{3} & 66.4 & 39.1 & 73.2 & 31.0 & \mathbf{73}.\mathbf{5} & \mathbf{29}.\mathbf{0} & 69.5 & 37.2 & 75.4 & 30.0 & \mathbf{78}.\mathbf{9}^{*} & \mathbf{26}.\mathbf{7}^{*} \\
 & IP$\leftrightarrow$PV & 69.5 & 38.0 & 74.2 & 31.5 & \mathbf{74}.\mathbf{3} & \mathbf{28}.\mathbf{9}^{*} & 68.0 & 38.7 & \mathbf{73}.\mathbf{0} & 32.6 & 72.5 & \mathbf{29}.\mathbf{9}^{*} & 71.8 & 36.9 & 78.4 & 29.6 & \mathbf{81}.\mathbf{6}^{*} & \mathbf{25}.\mathbf{1}^{*} \\
 & OP$\leftrightarrow$PV & 70.1 & 38.3 & 81.2 & 26.7 & \mathbf{82}.\mathbf{7} & \mathbf{24}.\mathbf{0}^{*} & 69.7 & 37.5 & 81.0 & 26.9 & \mathbf{82}.\mathbf{6} & \mathbf{24}.\mathbf{1}^{*} & 73.4 & 35.8 & 82.8 & 26.3 & \mathbf{85}.\mathbf{1}^{*} & \mathbf{22}.\mathbf{8}^{*} \\
\datasetseparator
\Block[l]{3-1}{IXI} & PD$\leftrightarrow$T1w & \mathbf{80}.\mathbf{6} & \mathbf{2}.\mathbf{3} & 80.4 & \mathbf{2}.\mathbf{3} & 80.3 & \mathbf{2}.\mathbf{3} & \mathbf{79}.\mathbf{4}^{*} & \mathbf{2}.\mathbf{4}^{*} & 78.7 & 2.5 & 77.7 & 2.5 & 83.7 & 2.1 & 83.3 & \mathbf{2}.\mathbf{0} & \mathbf{84}.\mathbf{3}^{*} & \mathbf{2}.\mathbf{0}^{*} \\
 & PD$\leftrightarrow$T2w & \mathbf{81}.\mathbf{3}^{*} & \mathbf{2}.\mathbf{4}^{*} & 80.0 & \mathbf{2}.\mathbf{4} & 79.7 & \mathbf{2}.\mathbf{4} & \mathbf{79}.\mathbf{9}^{*} & \mathbf{2}.\mathbf{5}^{*} & 78.3 & 2.6 & 76.6 & 2.7 & 83.6 & 2.2 & 83.1 & \mathbf{2}.\mathbf{1} & \mathbf{83}.\mathbf{9} & \mathbf{2}.\mathbf{1}^{*} \\
 & T1w$\leftrightarrow$T2w & 82.7 & 2.1 & 83.4 & \mathbf{2}.\mathbf{0} & \mathbf{83}.\mathbf{9}^{*} & \mathbf{2}.\mathbf{0}^{*} & \mathbf{82}.\mathbf{0} & \mathbf{2}.\mathbf{2}^{*} & 81.7 & 2.3 & 81.3 & 2.4 & 84.0 & 2.1 & 84.5 & 2.0 & \mathbf{85}.\mathbf{3}^{*} & \mathbf{1}.\mathbf{9}^{*} \\
\midrule
\multicolumn{2}{l}{Mean} & 72.2 & 25.0 & 77.8 & 20.9 & \mathbf{79}.\mathbf{1} & \mathbf{20}.\mathbf{3} & 72.8 & 24.4 & 78.7 & 20.4 & \mathbf{79}.\mathbf{7} & \mathbf{19}.\mathbf{7} & 76.3 & 23.2 & 82.2 & 19.5 & \mathbf{85}.\mathbf{0} & \mathbf{17}.\mathbf{5} \\
\bottomrule
\end{NiceTabular*}
\end{table*}

\section{Joint versus Separate Atlas Building}\label{app:joint_separate}

Section~\ref{sec:q_joint} compares jointly and separately built atlases for uniAtlas\textsubscript{IO,Seg}. This appendix extends the comparison to all three uniAtlas variants and answers three questions. 1) Does joint building make the atlas of each modality worse for within-modality transfer? 2) Does it improve transfer across modalities? 3) Are the jointly built atlases of different modalities actually aligned?

\subsection{Transfer through Joint and Separate Atlases}\label{app:joint_separate_default}

\begin{table*}[pos=!t]
\centering
\caption{Within-modality transfer through separately and jointly built atlases, using 50 test-time IO steps. Dice is in percent and HD in mm. $\Delta$Dice is joint minus separate in percentage points. $^{\ast}$ marks a significant difference (two-sided patient-paired $t$-tests with Holm correction, $p<0.05$). Joint building lowers the mean Dice by at most 0.6 points.}
\label{tab:within_joint_separate}
\fontsize{8}{9.5}\selectfont
\setlength{\tabcolsep}{9pt}
\renewcommand{\arraystretch}{1.12}
\begin{adjustbox}{max width=\textwidth}
\begin{NiceTabular}{@{}l@{\hspace{4pt}}l@{\hspace{8pt}}cccc@{\hspace{4pt}}c@{\hspace{8pt}}cccc@{\hspace{4pt}}c@{\hspace{8pt}}cccc@{\hspace{4pt}}c@{}}
\CodeBefore
\rowcolor{tableHeader}{1,2,3}
\rowcolor{black!3}{6,7,10,11,12,13}
\Body
\toprule
\Block{3-1}{Dataset} & \Block{3-1}{Mod.} & \multicolumn{5}{c}{uniAtlas} & \multicolumn{5}{c}{uniAtlas\textsubscript{IO}} & \multicolumn{5}{c}{uniAtlas\textsubscript{IO,Seg}} \\
\cmidrule(lr){3-7}\cmidrule(lr){8-12}\cmidrule(lr){13-17}
 &  & \multicolumn{2}{c}{Separate} & \multicolumn{2}{c}{Joint} & \Block{2-1}{$\Delta$Dice} & \multicolumn{2}{c}{Separate} & \multicolumn{2}{c}{Joint} & \Block{2-1}{$\Delta$Dice} & \multicolumn{2}{c}{Separate} & \multicolumn{2}{c}{Joint} & \Block{2-1}{$\Delta$Dice} \\
\cmidrule(lr){3-4}\cmidrule(lr){5-6}\cmidrule(lr){8-9}\cmidrule(lr){10-11}\cmidrule(lr){13-14}\cmidrule(lr){15-16}
 &  & Dice & HD & Dice & HD &  & Dice & HD & Dice & HD &  & Dice & HD & Dice & HD &  \\
\midrule
\Block[l]{2-1}{Kidney\\MR-CT} & CT & 87.5 & 5.7 & 87.1 & 6.4 & $-$0.4 & 87.4 & 6.0 & 87.0 & 6.9 & $-$0.4 & 87.8 & 5.3 & 87.1 & 6.8 & $-$0.7 \\
  & MRI & 89.3 & 5.1 & 89.0 & 7.5 & $-$0.3 & 89.3 & 5.3 & 89.2 & 5.4 & $-$0.1 & 89.3 & 5.3 & 89.4 & 5.2 & $+$0.1 \\
\datasetseparator
\Block[l]{2-1}{Liver\\MR-CT} & CT & 87.2 & 17.3 & 85.4 & 20.4 & $-$1.8$^{\ast}$ & 87.8 & 17.3 & 86.0 & 20.4 & $-$1.8 & 87.5 & 19.8 & 86.6 & 21.7 & $-$0.9 \\
  & MRI & 88.8 & 29.2 & 88.0 & 31.1 & $-$0.8 & 88.9 & 29.0 & 88.8 & 29.6 & $-$0.1 & 89.8 & 28.4 & 89.3 & 29.3 & $-$0.5 \\
\datasetseparator
\Block[l]{2-1}{Spleen\\MR-CT} & CT & 85.4 & 10.9 & 85.3 & 11.0 & $-$0.1 & 86.3 & 10.2 & 86.4 & 9.8 & $+$0.1 & 86.2 & 10.4 & 86.4 & 10.7 & $+$0.2 \\
  & MRI & 81.9 & 34.1 & 81.0 & 34.3 & $-$0.9 & 82.0 & 33.6 & 83.3 & 32.0 & $+$1.3 & 82.8 & 32.6 & 84.4 & 31.2 & $+$1.6 \\
\datasetseparator
\Block[l]{4-1}{Duke\\Liver} & Pre & 84.4 & 23.2 & 85.0 & 23.7 & $+$0.6 & 83.4 & 24.2 & 84.6 & 24.1 & $+$1.2 & 85.4 & 22.0 & 85.7 & 22.7 & $+$0.3 \\
  & IP & 73.8 & 33.6 & 71.5 & 33.0 & $-$2.3 & 73.7 & 33.0 & 71.4 & 32.9 & $-$2.3 & 76.5 & 28.6 & 75.8 & 28.7 & $-$0.7 \\
  & OP & 79.5 & 28.2 & 80.0 & 26.3 & $+$0.5 & 79.4 & 27.5 & 80.4 & 25.9 & $+$1.0 & 81.1 & 27.8 & 82.5 & 25.9 & $+$1.4 \\
  & PV & 88.1 & 22.8 & 87.1 & 22.7 & $-$1.0$^{\ast}$ & 88.1 & 23.2 & 86.8 & 23.6 & $-$1.3$^{\ast}$ & 88.7 & 23.2 & 88.7 & 21.4 & 0.0 \\
\datasetseparator
\Block[l]{3-1}{IXI} & PD & 85.1 & 1.8 & 84.9 & 1.8 & $-$0.2$^{\ast}$ & 85.1 & 1.8 & 84.8 & 1.8 & $-$0.3$^{\ast}$ & 85.2 & 1.8 & 85.2 & 1.8 & 0.0 \\
  & T1w & 86.5 & 1.7 & 86.4 & 1.7 & $-$0.1$^{\ast}$ & 86.5 & 1.7 & 86.3 & 1.7 & $-$0.2$^{\ast}$ & 86.6 & 1.7 & 86.6 & 1.7 & 0.0 \\
  & T2w & 86.0 & 1.8 & 86.0 & 1.8 & 0.0 & 86.0 & 1.8 & 86.0 & 1.8 & 0.0 & 86.0 & 1.8 & 86.1 & 1.8 & $+$0.1 \\
\midrule
{Mean} &  & 85.5 & 16.0 & 84.9 & 16.7 & $-$0.6 & 85.6 & 15.9 & 85.4 & 16.1 & $-$0.2 & 86.1 & 15.6 & 86.1 & 15.8 & 0.0 \\
\bottomrule
\end{NiceTabular}
\end{adjustbox}
\end{table*}

\noindent\textbf{Within-modality transfer.}
In joint building, each image is registered to the atlases of all modalities, and its velocity field averages these registrations. The cross-modality registrations are typically less accurate than the registration to the atlas of its own modality, which could blur each atlas and lower its within-modality transfer. Table~\ref{tab:within_joint_separate} shows that this effect is small. Joint building lowers the mean Dice by $0.6$ points for uniAtlas and $0.2$ points for uniAtlas\textsubscript{IO}, and it does not change the mean Dice of uniAtlas\textsubscript{IO,Seg}. The largest drop is $2.3$ points, on Duke Liver IP for both image-only variants. For uniAtlas\textsubscript{IO,Seg}, the largest drop is $0.9$ points on Liver CT. None of the drops of uniAtlas\textsubscript{IO,Seg} is significant. Thus, a single set of jointly built atlases can serve both within-modality and cross-modality segmentation transfer.

\noindent\textbf{Cross-modality transfer.}
Table~\ref{tab:joint_separate_cross} shows that, with segmentation guidance, joint building raises the mean Dice over the three-step separate approach by $3.9$ points. Without segmentation guidance, it falls behind the three-step approach on average, by $0.7$ points for uniAtlas and $0.4$ points for uniAtlas\textsubscript{IO}, although it still outperforms both separate approaches on most Duke Liver and IXI pairs. However, the three-step approach matches or exceeds joint building on the three MR-CT datasets, with the largest gap on Liver MR-CT, by $6.4$ points for uniAtlas and $5.2$ points for uniAtlas\textsubscript{IO}. This shows that, without segmentation guidance, MultiGradICON does not align the liver across CT and MRI accurately enough for joint building, so the extra atlas-to-atlas registration of the three-step approach still helps there. With segmentation guidance, joint building achieves higher Dice than both separate approaches on all 12 pairs, significantly on 9 of them. Joint building thus pays off most when registration aligns structures accurately across modalities, which is why segmentation guidance matters for multimodal atlas building.

\begin{table*}[pos=!t]
\centering
\caption{Cross-modality Dice (\%) through separately and jointly built atlases, using 50 test-time IO steps and averaging both directions. $\Delta_2$ and $\Delta_3$ are joint minus separate two-step and three-step Dice, respectively, in percentage points. $^{\ast}$ marks a significant difference for the corresponding comparison (two-sided patient-paired $t$-tests with Holm correction, $p<0.05$).}
\label{tab:joint_separate_cross}
\fontsize{8}{9.5}\selectfont
\setlength{\tabcolsep}{2.6pt}
\renewcommand{\arraystretch}{1.12}
\begin{adjustbox}{max width=\textwidth}
\begin{NiceTabular}{@{}l@{\hspace{4pt}}l@{\hspace{8pt}}ccc@{\hspace{4pt}}cc@{\hspace{8pt}}ccc@{\hspace{4pt}}cc@{\hspace{8pt}}ccc@{\hspace{4pt}}cc@{}}
\CodeBefore
\rowcolor{tableHeader}{1,2}
\rowcolor{black!3}{4,6,7,8,9,10,11}
\Body
\toprule
\Block{2-1}{Dataset} & \Block{2-1}{Pair} & \multicolumn{5}{c}{uniAtlas} & \multicolumn{5}{c}{uniAtlas\textsubscript{IO}} & \multicolumn{5}{c}{uniAtlas\textsubscript{IO,Seg}} \\
\cmidrule(lr){3-7}\cmidrule(lr){8-12}\cmidrule(lr){13-17}
 & & \makecell{Separate\\two-step} & \makecell{Separate\\three-step} & Joint & $\Delta_2$ & $\Delta_3$ & \makecell{Separate\\two-step} & \makecell{Separate\\three-step} & Joint & $\Delta_2$ & $\Delta_3$ & \makecell{Separate\\two-step} & \makecell{Separate\\three-step} & Joint & $\Delta_2$ & $\Delta_3$ \\
\midrule
\makecell[l]{Kidney\\MR-CT} & CT$\leftrightarrow$MRI & 83.4 & 85.2 & 83.9 & $+$0.5 & $-$1.3$^{\ast}$ & 83.1 & 85.5 & 85.5 & $+$2.4 & 0.0 & 83.2 & 85.8 & 86.2 & $+$3.0 & $+$0.4 \\
\datasetseparator
\makecell[l]{Liver\\MR-CT} & CT$\leftrightarrow$MRI & 76.9 & 80.2 & 73.8 & $-$3.1$^{\ast}$ & $-$6.4$^{\ast}$ & 76.9 & 80.7 & 75.5 & $-$1.4 & $-$5.2$^{\ast}$ & 77.0 & 80.9 & 86.7 & $+$9.7$^{\ast}$ & $+$5.8$^{\ast}$ \\
\datasetseparator
\makecell[l]{Spleen\\MR-CT} & CT$\leftrightarrow$MRI & 80.5 & 81.0 & 77.6 & $-$2.9 & $-$3.4 & 81.4 & 81.9 & 81.0 & $-$0.4 & $-$0.9 & 82.4 & 82.8 & 84.8 & $+$2.4 & $+$2.0$^{\ast}$ \\
\datasetseparator
\Block[l]{6-1}{Duke\\Liver} & Pre$\leftrightarrow$IP & 69.7 & 70.6 & 74.3 & $+$4.6$^{\ast}$ & $+$3.7$^{\ast}$ & 69.3 & 69.9 & 72.9 & $+$3.6$^{\ast}$ & $+$3.0$^{\ast}$ & 70.3 & 73.8 & 80.3 & $+$10.0$^{\ast}$ & $+$6.5$^{\ast}$ \\
 & Pre$\leftrightarrow$OP & 80.2 & 79.3 & 82.1 & $+$1.9$^{\ast}$ & $+$2.8$^{\ast}$ & 80.0 & 79.5 & 82.3 & $+$2.3$^{\ast}$ & $+$2.8$^{\ast}$ & 82.1 & 82.3 & 83.4 & $+$1.3 & $+$1.1 \\
 & Pre$\leftrightarrow$PV & 84.5 & 84.7 & 85.6 & $+$1.1 & $+$0.9 & 84.6 & 84.4 & 85.4 & $+$0.8 & $+$1.0 & 85.5 & 86.0 & 87.2 & $+$1.7$^{\ast}$ & $+$1.2$^{\ast}$ \\
 & IP$\leftrightarrow$OP & 73.3 & 72.4 & 74.0 & $+$0.7 & $+$1.6 & 72.9 & 72.9 & 73.5 & $+$0.6 & $+$0.6 & 72.8 & 76.5 & 78.9 & $+$6.1$^{\ast}$ & $+$2.4$^{\ast}$ \\
 & IP$\leftrightarrow$PV & 69.2 & 77.1 & 74.3 & $+$5.1$^{\ast}$ & $-$2.8$^{\ast}$ & 69.5 & 73.2 & 72.5 & $+$3.0$^{\ast}$ & $-$0.7 & 69.8 & 79.8 & 81.6 & $+$11.8$^{\ast}$ & $+$1.8$^{\ast}$ \\
 & OP$\leftrightarrow$PV & 79.8 & 79.4 & 82.7 & $+$2.9$^{\ast}$ & $+$3.3$^{\ast}$ & 80.0 & 81.1 & 82.6 & $+$2.6$^{\ast}$ & $+$1.5$^{\ast}$ & 81.4 & 82.4 & 85.1 & $+$3.7$^{\ast}$ & $+$2.7$^{\ast}$ \\
\datasetseparator
\Block[l]{3-1}{IXI} & PD$\leftrightarrow$T1w & 75.6 & 75.3 & 80.3 & $+$4.7$^{\ast}$ & $+$5.0$^{\ast}$ & 75.6 & 75.3 & 77.7 & $+$2.1$^{\ast}$ & $+$2.4$^{\ast}$ & 75.8 & 75.5 & 84.3 & $+$8.5$^{\ast}$ & $+$8.8$^{\ast}$ \\
 & PD$\leftrightarrow$T2w & 72.1 & 70.2 & 79.7 & $+$7.6$^{\ast}$ & $+$9.5$^{\ast}$ & 72.1 & 70.6 & 76.6 & $+$4.5$^{\ast}$ & $+$6.0$^{\ast}$ & 72.3 & 70.9 & 83.9 & $+$11.6$^{\ast}$ & $+$13.0$^{\ast}$ \\
 & T1w$\leftrightarrow$T2w & 81.4 & 81.1 & 83.9 & $+$2.5$^{\ast}$ & $+$2.8$^{\ast}$ & 81.4 & 81.1 & 81.3 & $-$0.1 & $+$0.2$^{\ast}$ & 81.5 & 81.3 & 85.3 & $+$3.8$^{\ast}$ & $+$4.0$^{\ast}$ \\
\midrule
{Mean} &  & 78.6 & 79.8 & 79.1 & $+$0.5 & $-$0.7 & 78.8 & 80.1 & 79.7 & $+$0.9 & $-$0.4 & 79.2 & 81.1 & 85.0 & $+$5.8 & $+$3.9 \\
\bottomrule
\end{NiceTabular}
\end{adjustbox}
\end{table*}

\subsection{Atlas-to-Atlas Agreement}\label{app:agreement}

\begin{table*}[pos=!tp]
\centering
\caption{Agreement between the atlas segmentations of different modalities for separately and jointly built atlases, without atlas-to-atlas registration. Dice is in percent and HD in mm. Bold marks the better construction style within each variant. With segmentation guidance, the jointly built atlases agree with at least $95.1\%$ Dice.}
\label{tab:atlas_agreement_permod}
\fontsize{8}{9.5}\selectfont
\setlength{\tabcolsep}{2.4pt}
\renewcommand{\arraystretch}{1.18}
\begin{NiceTabular*}{\textwidth}{@{\extracolsep{\fill}}l@{\hspace{4pt}}l@{\hspace{7pt}}D{.}{.}{2.1}@{\hspace{2pt}}D{.}{.}{2.1}@{\hspace{4pt}}D{.}{.}{2.1}@{\hspace{2pt}}D{.}{.}{2.1}@{\hspace{7pt}}D{.}{.}{2.1}@{\hspace{2pt}}D{.}{.}{2.1}@{\hspace{4pt}}D{.}{.}{2.1}@{\hspace{2pt}}D{.}{.}{2.1}@{\hspace{7pt}}D{.}{.}{2.1}@{\hspace{2pt}}D{.}{.}{2.1}@{\hspace{4pt}}D{.}{.}{2.1}@{\hspace{2pt}}D{.}{.}{2.1}@{}}
\CodeBefore
\rowcolor{tableHeader}{1,2,3}
\rowcolor{black!3}{5,7,8,9,10,11,12}
\Body
\toprule
\Block{3-1}{Dataset} & \Block{3-1}{Pair} & \multicolumn{4}{c}{uniAtlas} & \multicolumn{4}{c}{uniAtlas\textsubscript{IO}} & \multicolumn{4}{c}{uniAtlas\textsubscript{IO,Seg}} \\
\cmidrule(lr){3-6}\cmidrule(lr){7-10}\cmidrule(lr){11-14}
 &  & \multicolumn{2}{c}{Sep.} & \multicolumn{2}{c}{Joint} & \multicolumn{2}{c}{Sep.} & \multicolumn{2}{c}{Joint} & \multicolumn{2}{c}{Sep.} & \multicolumn{2}{c}{Joint} \\
\cmidrule(lr){3-4}\cmidrule(lr){5-6}\cmidrule(lr){7-8}\cmidrule(lr){9-10}\cmidrule(lr){11-12}\cmidrule(lr){13-14}
 & & \multicolumn{1}{c}{\makecell{Dice\\(\%)}} & \multicolumn{1}{c}{\makecell{HD\\(mm)}} & \multicolumn{1}{c}{\makecell{Dice\\(\%)}} & \multicolumn{1}{c}{\makecell{HD\\(mm)}} & \multicolumn{1}{c}{\makecell{Dice\\(\%)}} & \multicolumn{1}{c}{\makecell{HD\\(mm)}} & \multicolumn{1}{c}{\makecell{Dice\\(\%)}} & \multicolumn{1}{c}{\makecell{HD\\(mm)}} & \multicolumn{1}{c}{\makecell{Dice\\(\%)}} & \multicolumn{1}{c}{\makecell{HD\\(mm)}} & \multicolumn{1}{c}{\makecell{Dice\\(\%)}} & \multicolumn{1}{c}{\makecell{HD\\(mm)}} \\
\midrule
\Block[l]{1-1}{Kidney\\MR-CT} & CT$\leftrightarrow$MRI & 75.3 & 16.2 & \mathbf{91}.\mathbf{0} & \mathbf{15}.\mathbf{1} & 74.1 & 16.5 & \mathbf{93}.\mathbf{0} & \mathbf{16}.\mathbf{4} & 74.6 & 16.6 & \mathbf{97}.\mathbf{4} & \mathbf{2}.\mathbf{0} \\
\datasetseparator
\Block[l]{1-1}{Liver\\MR-CT} & CT$\leftrightarrow$MRI & \mathbf{84}.\mathbf{5} & \mathbf{14}.\mathbf{6} & 80.6 & 23.6 & \mathbf{84}.\mathbf{6} & \mathbf{15}.\mathbf{7} & 82.3 & 18.5 & 83.8 & 15.2 & \mathbf{98}.\mathbf{3} & \mathbf{2}.\mathbf{0} \\
\datasetseparator
\Block[l]{1-1}{Spleen\\MR-CT} & CT$\leftrightarrow$MRI & 74.2 & 12.8 & \mathbf{82}.\mathbf{3} & \mathbf{9}.\mathbf{2} & 74.6 & 12.8 & \mathbf{88}.\mathbf{9} & \mathbf{4}.\mathbf{9} & 73.9 & 14.1 & \mathbf{98}.\mathbf{1} & \mathbf{2}.\mathbf{0} \\
\datasetseparator
\Block[l]{6-1}{Duke\\Liver} & Pre$\leftrightarrow$IP & \mathbf{86}.\mathbf{5} & \mathbf{10}.\mathbf{8} & 84.7 & 15.4 & \mathbf{85}.\mathbf{9} & \mathbf{11}.\mathbf{1} & 80.5 & 19.8 & 91.0 & 7.3 & \mathbf{98}.\mathbf{1} & \mathbf{1}.\mathbf{7} \\
 & Pre$\leftrightarrow$OP & 81.1 & 12.5 & \mathbf{90}.\mathbf{0} & \mathbf{10}.\mathbf{5} & 80.0 & 12.9 & \mathbf{89}.\mathbf{7} & \mathbf{11}.\mathbf{4} & 82.5 & 10.9 & \mathbf{98}.\mathbf{1} & \mathbf{1}.\mathbf{7} \\
 & Pre$\leftrightarrow$PV & 85.5 & 8.9 & \mathbf{94}.\mathbf{4} & \mathbf{4}.\mathbf{1} & 85.4 & 9.1 & \mathbf{94}.\mathbf{7} & \mathbf{4}.\mathbf{0} & 86.5 & 9.0 & \mathbf{98}.\mathbf{2} & \mathbf{1}.\mathbf{2} \\
 & IP$\leftrightarrow$OP & 78.9 & 12.3 & \mathbf{87}.\mathbf{3} & \mathbf{11}.\mathbf{1} & 77.1 & 13.9 & \mathbf{86}.\mathbf{0} & \mathbf{12}.\mathbf{6} & 78.9 & 13.5 & \mathbf{98}.\mathbf{0} & \mathbf{1}.\mathbf{7} \\
 & IP$\leftrightarrow$PV & 82.1 & \mathbf{11}.\mathbf{1} & \mathbf{84}.\mathbf{0} & 15.2 & \mathbf{81}.\mathbf{2} & \mathbf{11}.\mathbf{9} & 80.0 & 19.6 & 83.6 & 9.5 & \mathbf{98}.\mathbf{0} & \mathbf{1}.\mathbf{7} \\
 & OP$\leftrightarrow$PV & 87.5 & \mathbf{8}.\mathbf{0} & \mathbf{90}.\mathbf{8} & 8.9 & 85.4 & \mathbf{9}.\mathbf{1} & \mathbf{89}.\mathbf{6} & 11.4 & 90.4 & 6.3 & \mathbf{98}.\mathbf{1} & \mathbf{1}.\mathbf{2} \\
\datasetseparator
\Block[l]{3-1}{IXI} & PD$\leftrightarrow$T1w & \mathbf{89}.\mathbf{3} & \mathbf{1}.\mathbf{3} & 85.1 & 1.6 & \mathbf{89}.\mathbf{2} & \mathbf{1}.\mathbf{3} & 79.9 & 2.2 & 89.4 & 1.3 & \mathbf{95}.\mathbf{1} & \mathbf{0}.\mathbf{8} \\
 & PD$\leftrightarrow$T2w & \mathbf{91}.\mathbf{2} & \mathbf{1}.\mathbf{3} & 85.3 & 1.6 & \mathbf{91}.\mathbf{1} & \mathbf{1}.\mathbf{3} & 79.0 & 2.2 & 91.5 & 1.3 & \mathbf{95}.\mathbf{1} & \mathbf{0}.\mathbf{9} \\
 & T1w$\leftrightarrow$T2w & 90.2 & 1.3 & \mathbf{90}.\mathbf{9} & \mathbf{1}.\mathbf{2} & \mathbf{90}.\mathbf{1} & \mathbf{1}.\mathbf{3} & 85.8 & 2.3 & 90.2 & 1.3 & \mathbf{95}.\mathbf{9} & \mathbf{0}.\mathbf{7} \\
\midrule
\multicolumn{2}{l}{Mean} & 81.6 & \mathbf{11}.\mathbf{1} & \mathbf{85}.\mathbf{9} & 12.0 & 81.2 & 11.5 & \mathbf{86}.\mathbf{5} & \mathbf{11}.\mathbf{0} & 81.6 & 11.3 & \mathbf{97}.\mathbf{4} & \mathbf{1}.\mathbf{7} \\
\bottomrule
\end{NiceTabular*}
\end{table*}

Transfer scores measure alignment only indirectly through test-time registration. In this subsection, we also compare the atlas alignment directly. During atlas building, we warp the training segmentations with their transformations $\phi_i$ and take a plurality vote (Eq.~\eqref{eq:mono_seg}), which gives one atlas segmentation per modality. For uniAtlas and uniAtlas\textsubscript{IO}, the segmentations only follow the transformations from image registration and do not guide the atlas building, so their agreement reflects only image-based registration. If the atlases of different modalities are aligned, these segmentations should overlap without any atlas-to-atlas registration. Table~\ref{tab:atlas_agreement_permod} compares them across modalities with Dice and HD.

This comparison shows that joint building aligns the atlases as well as registration across modalities allows. With segmentation guidance, registration aligns structures accurately, and the jointly built atlases almost coincide. Their segmentations agree with a mean Dice of $97.4\%$, against $81.6\%$ for the separately built atlases, and with an HD of at most $2.0$~mm on every pair. Without segmentation guidance, the result depends on how well MultiGradICON aligns each anatomy across modalities. Joint building raises the mean Dice from $81.6\%$ to $85.9\%$ for uniAtlas and from $81.2\%$ to $86.5\%$ for uniAtlas\textsubscript{IO}. It aligns the kidney and spleen atlases much better than separate building, by $15.7$ and $8.1$ Dice points for uniAtlas, although the jointly built spleen atlases still agree with only $82.3\%$ Dice, against $98.1\%$ with segmentation guidance. However, on Liver MR-CT, Duke Liver Pre$\leftrightarrow$IP, and the IXI PD pairs, joint building lowers the agreement for uniAtlas. This shows that accurate multimodal registration is crucial for aligned atlases. Segmentation guidance closes this gap, which is why it matters most for anatomy that image-only registration cannot align across modalities.

\begin{figure*}[pos=t]
    \centering
    \includegraphics[width=0.85\textwidth]{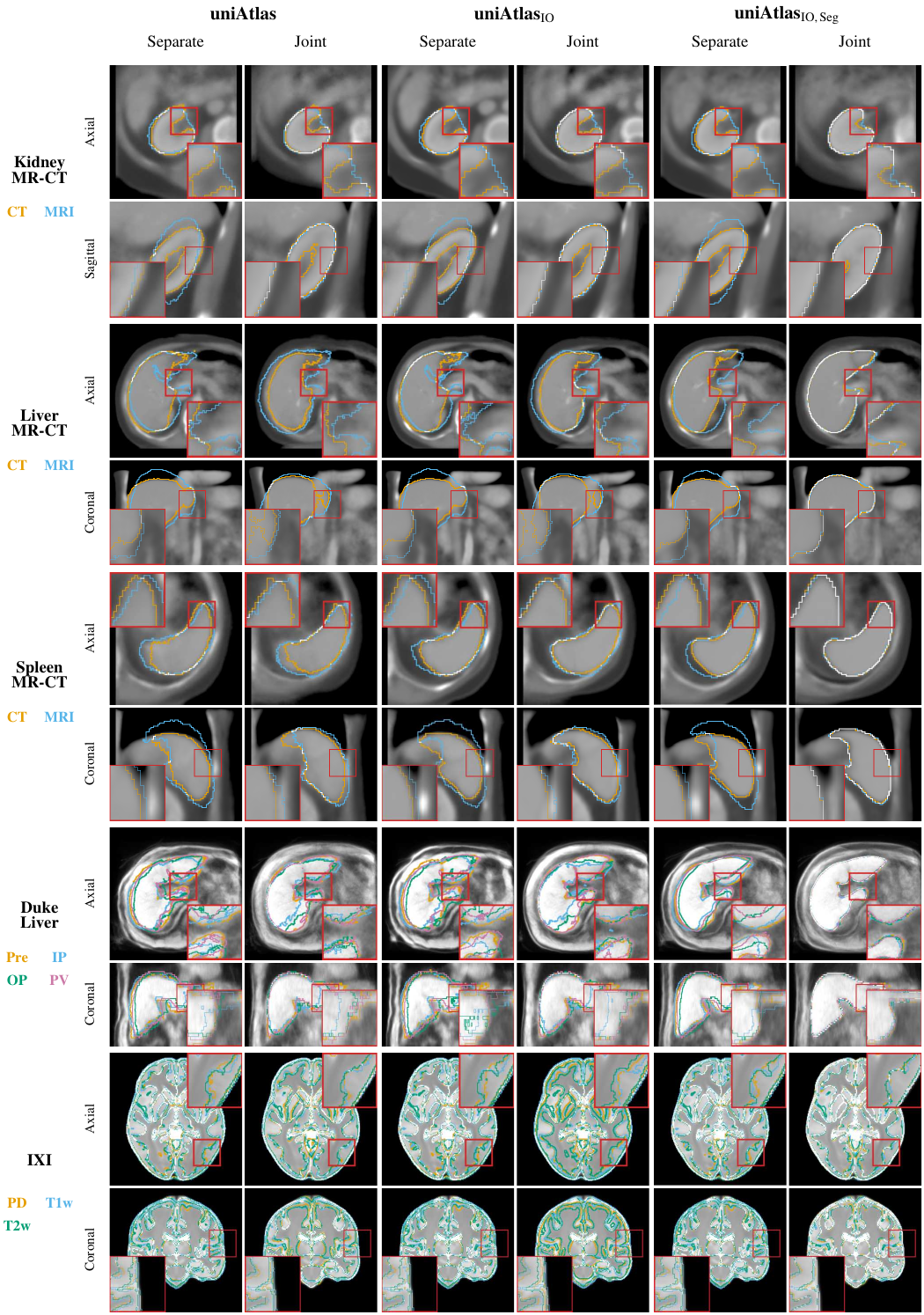}
    \caption{Separately and jointly built atlases for uniAtlas, uniAtlas\textsubscript{IO}, and uniAtlas\textsubscript{IO,Seg}, without any atlas-to-atlas registration. Two orthogonal views are shown for each dataset, cropped to focus on the anatomy. Colored contours show the atlas segmentation of each modality, and white marks where all contours agree. Insets enlarge the regions in the \textcolor{red}{red boxes}. Joint building improves the alignment of the image-only atlases on Kidney and Spleen MR-CT, while the contours remain partly misaligned on Liver MR-CT and Duke Liver. With segmentation guidance, the contours of the jointly built atlases almost coincide in the displayed views.}
    \label{fig:joint_vs_separate_all}
\end{figure*}

Figure~\ref{fig:joint_vs_separate_all} shows the same pattern in 2D, and Figure~\ref{fig:joint_vs_separate} shows it in 3D for uniAtlas\textsubscript{IO,Seg}. Without segmentation guidance, the separately built CT and MRI atlases of Kidney and Spleen MR-CT place the organ at different positions, and joint building aligns their contours. On Liver MR-CT and Duke Liver, the contours remain partly misaligned in both separately and jointly built image-only atlases. With segmentation guidance, the contours of the jointly built atlases overlap almost completely on all four abdominal datasets. On IXI, the contours largely overlap in all settings because the images are aligned to MNI space before atlas building. A registration model that aligns anatomy more accurately across modalities could thus also improve image-only joint atlas building, as Sec.~\ref{sec:limitations} discusses.
\section{Atlas Sharpening}\label{app:sharpening}

By default, ANTs applies Laplacian sharpening to its atlases after each iteration, which makes them look crisper. To test whether this crisper appearance also improves transfer, we add the same step to uniAtlas with the ITK Laplacian sharpening filter. After each iteration, we update every atlas as $\widetilde{A}_t^m=A_t^m-\lambda_t^m\Delta A_t^m$, where the filter sets the weight $\lambda_t^m$ automatically. Figures~\ref{fig:atlas_methods_appendix_brain}, \ref{fig:atlas_methods_appendix_body}, and~\ref{fig:atlas_methods_appendix_body2} show sharpened and unsharpened atlases for both methods. Table~\ref{tab:sharpening_wo_io} compares the within-modality transfer of the monomodal default uniAtlas and ANTs atlases.

\begin{table*}[pos=!t]
\centering
\caption{Sharpened and unsharpened monomodal atlases. uniAtlas uses IO$=$50 test-time registration, and ANTs uses ANTs registration. Scores average modalities within each dataset. Dice and $J_{<0}$ are in percent and HD in mm. $\Delta$Dice is sharpened minus unsharpened in percentage points. $p$ compares Dice using patient-paired $t$-tests, with Holm correction across datasets separately for each method. Sharpening changes the Dice of uniAtlas by at most 0.32 points.}
\label{tab:sharpening_wo_io}
\fontsize{8}{9.5}\selectfont
\setlength{\tabcolsep}{2pt}
\renewcommand{\arraystretch}{1.1}
\begin{NiceTabular*}{\textwidth}{@{\extracolsep{\fill}}l*{16}{c}@{}}
\CodeBefore
\rowcolor{tableHeader}{1,2,3}
\rowcolor{black!3}{5,7,9,11}
\Body
\toprule
\Block[l]{3-1}{Dataset} & \multicolumn{8}{c}{uniAtlas} & \multicolumn{8}{c}{ANTs} \\
\cmidrule(lr){2-9}\cmidrule(lr){10-17}
 & \multicolumn{3}{c}{Unsharpened} & \multicolumn{3}{c}{Sharpened} & \Block{2-1}{$\Delta$Dice} & \Block{2-1}{$p$} & \multicolumn{3}{c}{Unsharpened} & \multicolumn{3}{c}{Sharpened} & \Block{2-1}{$\Delta$Dice} & \Block{2-1}{$p$} \\
\cmidrule(lr){2-4}\cmidrule(lr){5-7}\cmidrule(lr){10-12}\cmidrule(lr){13-15}
 & Dice & HD & $J_{<0}$ & Dice & HD & $J_{<0}$ & & & Dice & HD & $J_{<0}$ & Dice & HD & $J_{<0}$ & & \\
\midrule
Kidney MR-CT & 88.4 & 5.4 & 0.19 & 88.1 & 5.6 & 0.28 & $-$0.28 & 0.089 & 77.4 & 11.9 & 0 & 75.0 & 13.6 & 0 & $-$2.47 & 0.389 \\
\datasetseparator
Liver MR-CT & 88.0 & 23.2 & 0.54 & 87.8 & 23.6 & 0.58 & $-$0.18 & 0.241 & 77.4 & 35.8 & 0 & 77.1 & 36.1 & 0 & $-$0.27 & 0.747 \\
\datasetseparator
Spleen MR-CT & 83.6 & 22.5 & 0.77 & 83.3 & 22.3 & 0.82 & $-$0.32 & 0.126 & 65.6 & 31.2 & 0 & 66.3 & 31.1 & 1.67 & +0.71 & 1.000 \\
\datasetseparator
Duke Liver & 81.4 & 27.0 & 0.28 & 81.5 & 26.9 & 0.29 & +0.04 & 1.000 & 70.3 & 36.7 & 0 & 69.7 & 37.6 & 0 & $-$0.67 & 0.149 \\
\datasetseparator
IXI & 85.8 & 1.8 & $<$0.01 & 85.8 & 1.7 & $<$0.01 & $-$0.03 & 1.000 & 85.0 & 1.9 & 0 & 85.0 & 1.9 & 0 & $-$0.03 & 0.747 \\
\datasetseparator
NLST & 97.6 & 2.6 & 0.05 & 97.3 & 2.9 & 0.06 & $-$0.30 & $<$0.001 & 95.8 & 8.6 & 0 & 95.7 & 8.7 & 0 & $-$0.04 & 0.962 \\
\datasetseparator
SKI10 & 79.1 & 3.6 & 0.10 & 79.2 & 3.5 & 0.10 & +0.11 & 0.241 & 72.1 & 6.7 & 0 & 71.9 & 6.7 & 0 & $-$0.11 & 1.000 \\
\datasetseparator
Pancreas CT & 63.3 & 11.2 & 0.09 & 63.4 & 11.4 & 0.08 & +0.14 & 1.000 & 32.2 & 20.2 & 0 & 36.2 & 20.9 & 0 & +4.06 & 0.111 \\
\bottomrule
\end{NiceTabular*}
\end{table*}

Sharpening has little effect on uniAtlas. It changes Dice by at most $0.32$ points and HD by at most $0.4$~mm, and the only significant change is a drop of $0.30$ points on NLST. For ANTs, the effect is larger but inconsistent. Sharpening raises Dice by $4.06$ points on Pancreas CT and lowers it by $2.47$ points on Kidney MR-CT, and none of the changes for ANTs is significant. In conclusion, sharpening makes the atlases look crisper but does not consistently improve transfer, so we disable it for both methods.
\FloatBarrier
\section{Additional Qualitative Results}\label{app:qualitative}
\begin{figure*}[pos=p]
\centering
\includegraphics[width=0.98\textwidth,height=0.89\textheight,keepaspectratio]{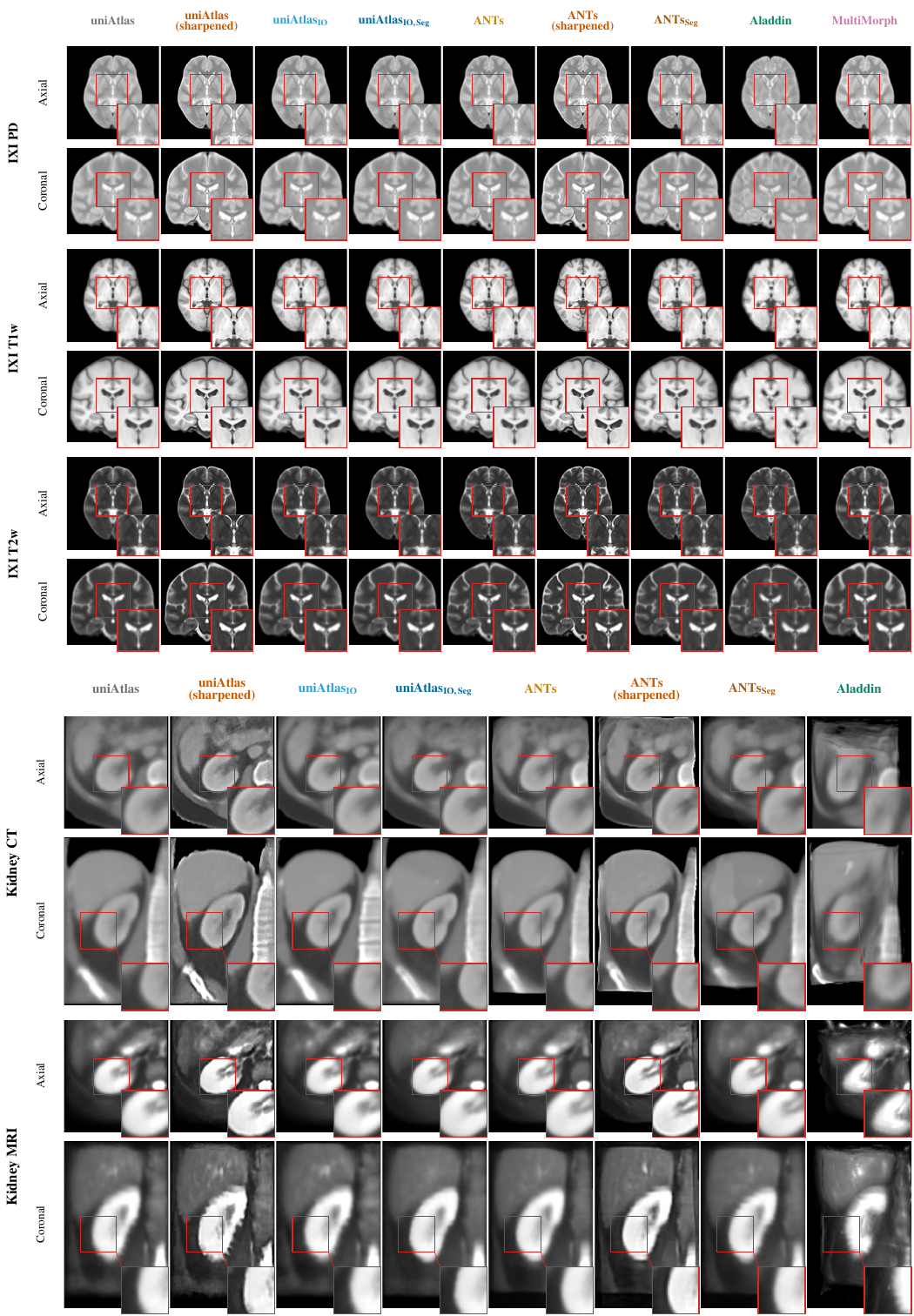}
\caption{Monomodal atlases for IXI (PD, T1w, and T2w) and Kidney MR-CT (CT and MRI), shown in two orthogonal views for each modality. MultiMorph is included for IXI. Insets enlarge the regions in the \textcolor{red}{red boxes}. All methods produce similar brain atlases.}
\label{fig:atlas_methods_appendix_brain}
\end{figure*}

\begin{figure*}[pos=p]
\centering
\includegraphics[width=0.98\textwidth,height=0.89\textheight,keepaspectratio]{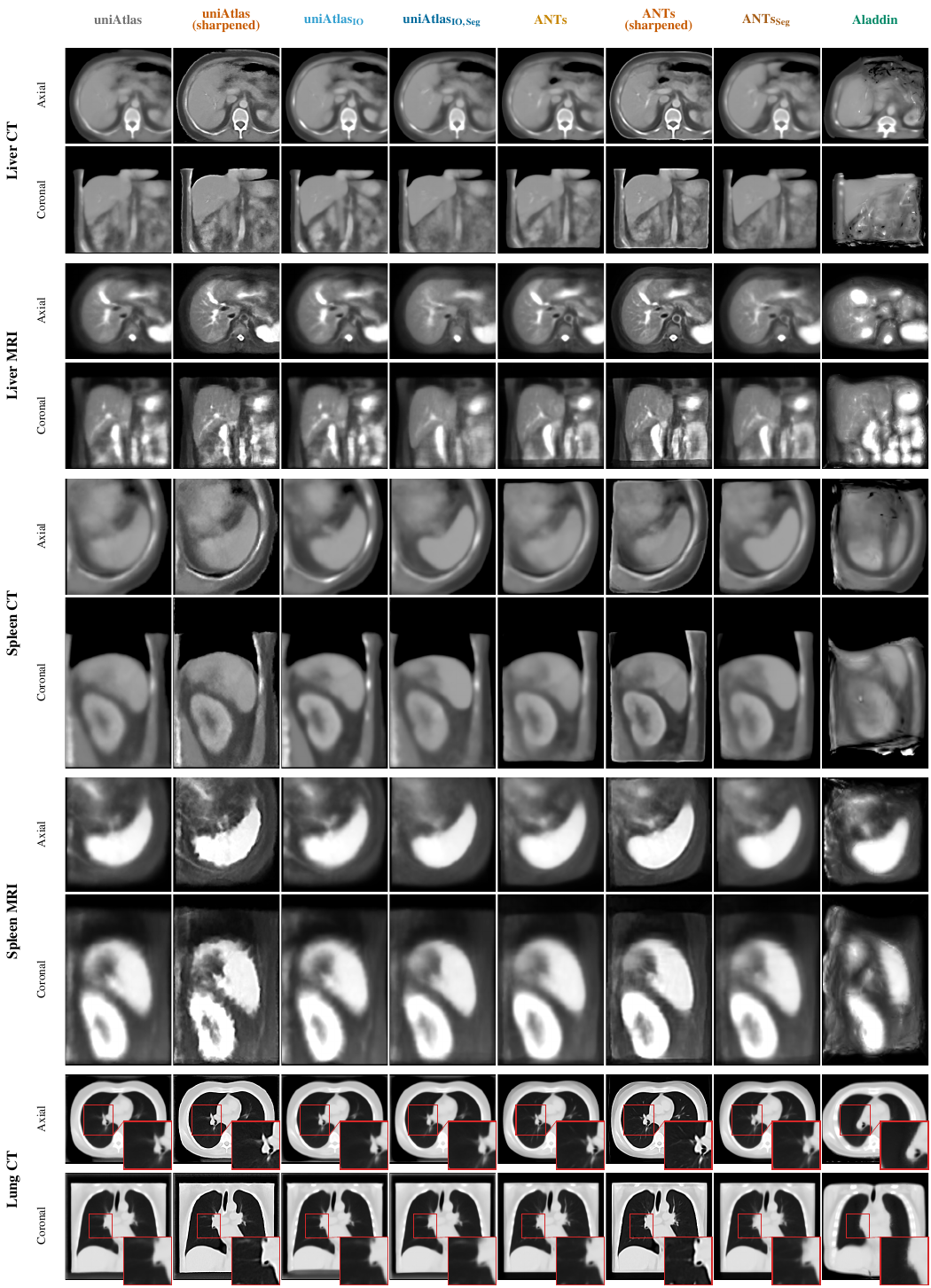}
\caption{Monomodal atlases for Liver and Spleen MR-CT (CT and MRI) and NLST, shown in two orthogonal views for each modality. Insets enlarge the regions in the \textcolor{red}{red boxes}.}
\label{fig:atlas_methods_appendix_body}
\label{fig:atlas_methods_appendix_body_mri}
\end{figure*}

\begin{figure*}[pos=p]
\centering
\includegraphics[width=0.98\textwidth,height=0.89\textheight,keepaspectratio]{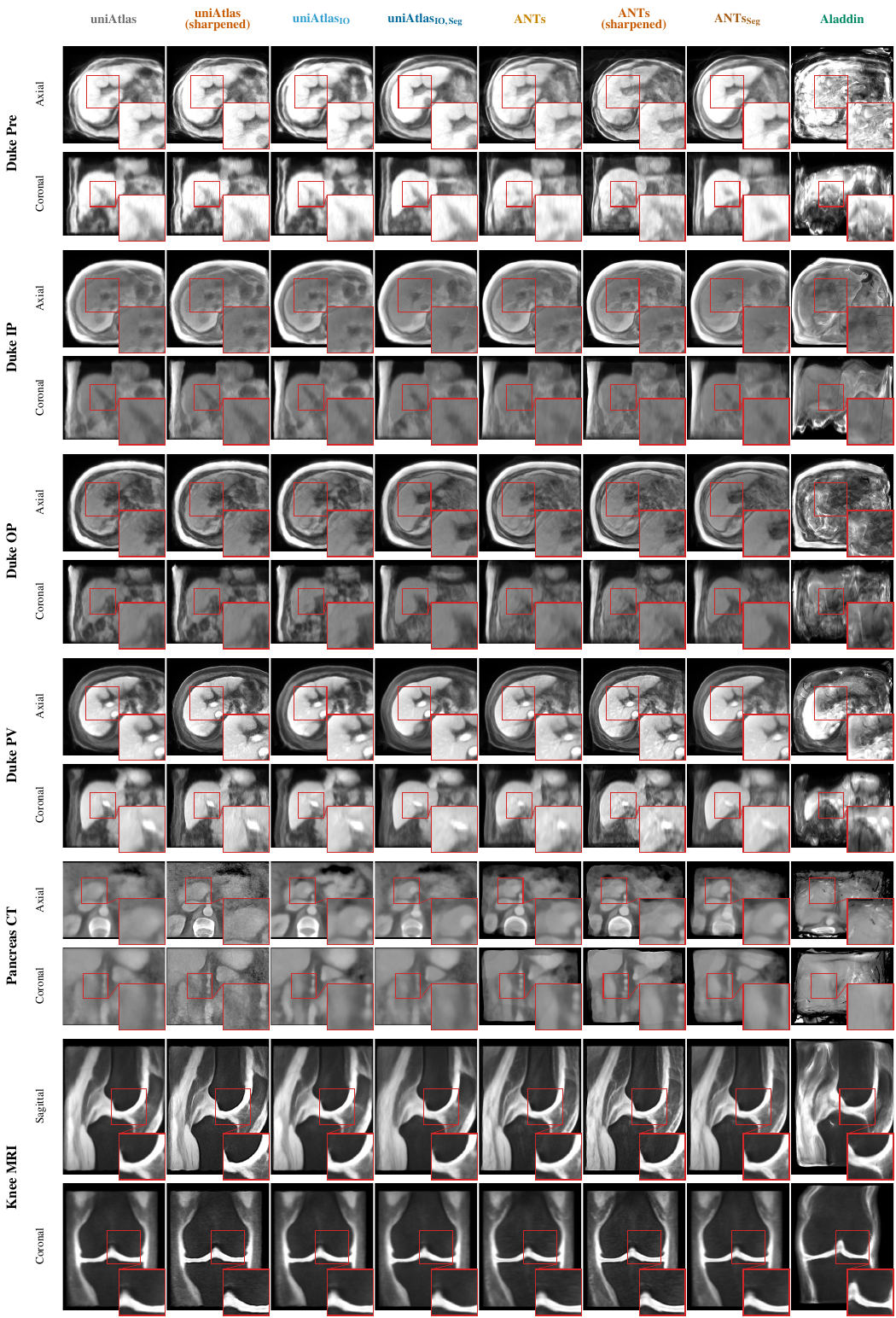}
\caption{Monomodal atlases for the four Duke Liver sequences, Pancreas CT, and SKI10, shown in two orthogonal views for each modality. Insets enlarge the regions in the \textcolor{red}{red boxes}.}
\label{fig:atlas_methods_appendix_body2}
\label{fig:atlas_methods_appendix_body3}
\end{figure*}

\begin{figure*}[pos=tp]
\centering
\includegraphics[width=0.98\textwidth]{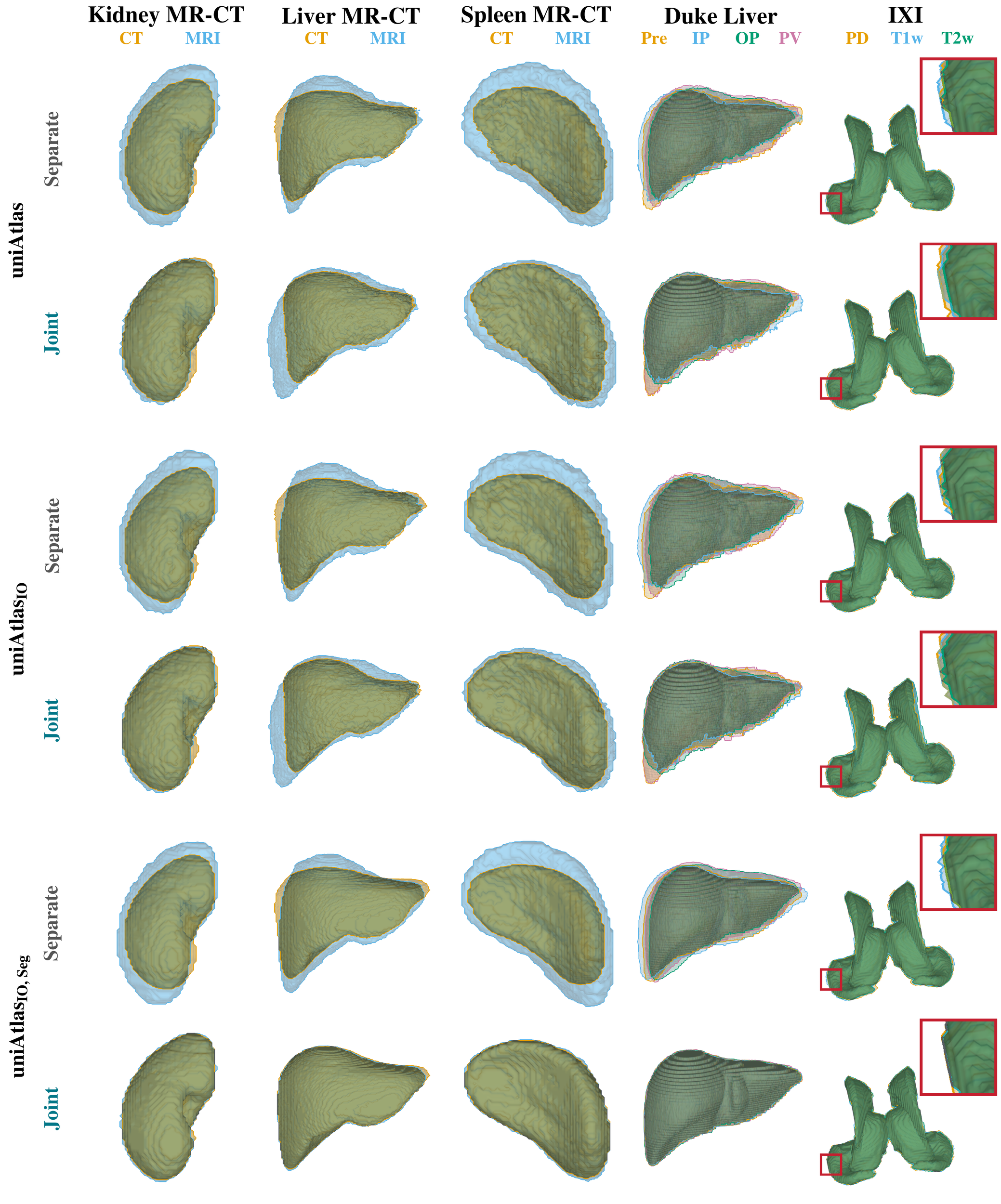}
\caption{3D segmentations of separately and jointly built atlases for uniAtlas, uniAtlas\textsubscript{IO}, and uniAtlas\textsubscript{IO,Seg}, without atlas-to-atlas registration. Colored surfaces show the atlas segmentation of each modality. Views and scales are fixed within each dataset across all variants. For IXI, we show the bilateral thalami, caudate nuclei, and hippocampi, and insets enlarge the same region of the left hippocampus. Without segmentation guidance, joint building aligns the kidney and spleen surfaces of CT and MRI, while the liver surfaces of Liver MR-CT and Duke Liver remain partly misaligned. With segmentation guidance, the surfaces of all modalities nearly coincide.}
\label{fig:agreement_3d}
\end{figure*}

Figures~\ref{fig:atlas_methods_appendix_brain}--\ref{fig:atlas_methods_appendix_body3} extend Figure~\ref{fig:atlas_qualitative} to all datasets and modalities in two orthogonal views and include sharpened variants. Figure~\ref{fig:agreement_3d} shows 3D visualizations extending Figure~\ref{fig:joint_vs_separate} to all three uniAtlas variants, complementing the quantitative atlas agreement results in Appendix~\ref{app:agreement}.

\clearpage\addtocounter{page}{-1}
\end{document}